%% file: main.tex
\pdfoutput=1
\documentclass{article}
\usepackage{iclr2027_conference,times}

\input{math_commands.tex}

\usepackage{graphicx}
\usepackage{booktabs}
\usepackage{siunitx}
\PassOptionsToPackage{hyphens}{url}
\usepackage{hyperref}
\usepackage{url}
\usepackage{algorithm}
\usepackage{algpseudocode}

\usepackage{xcolor}
\usepackage{tikz}
\usepackage{pgfplots}
\pgfplotsset{compat=1.18}
\usepgfplotslibrary{groupplots, fillbetween}
\usetikzlibrary{calc, positioning, fit, arrows.meta, backgrounds, patterns}
\input{figures/styles}
\input{figures/timing_macros}

\title{HE-FastSAC: Heterogeneous Training\\Objectives for Massively Parallel\\Off-Policy Reinforcement Learning}

\author{Thomas Bi \\
Institute for Dynamic Systems \\
and Control, ETH Zürich \\
\And
Carmelo Sferrazza \\
Amazon FAR \\
(Frontier AI \& Robotics) \\
\And
Raffaello D'Andrea \\
Institute for Dynamic Systems \\
and Control, ETH Zürich
}

\iclrfinalcopy
\begin{document}

\maketitle
\lhead{}\renewcommand{\headrulewidth}{0pt}
\begingroup\renewcommand{\thefootnote}{}\footnotetext{Correspondence to: Thomas Bi, \texttt{bit@ethz.ch}}\endgroup

\begin{abstract}
Off-policy reinforcement learning has recently emerged as an alternative to on-policy methods on massively parallel simulators, since reusing replay-buffer data improves sample efficiency.
Current recipes in this regime optimize actor and critic under a single training objective, whose hyperparameters are tuned per task or per benchmark suite.
In this paper, we present HE-FastSAC, which instead trains a population of policies under heterogeneous training objectives in a single run, with minimal overhead.
To this end, we partition the parallel environments into groups, each with its own target entropy and discount factor.
The groups share a single actor and critic conditioned on the two values, and each group is trained on the data collected by all groups.
When evaluated on 56 continuous-control tasks from four benchmark suites, HE-FastSAC outperforms strong off-policy baselines in sample efficiency and final score, with one fixed hyperparameter set and the same group's policy deployed on every task.
Ablations show that a group benefits both from the data collected by groups with other training objectives and from sharing the networks with them.
Project page: \url{https://thomasbi.me/hefastsac}
\end{abstract}

\input{sections/introduction}
\input{sections/preliminaries}
\input{sections/method}
\setcounter{topnumber}{2}
\input{sections/results}

\setcounter{topnumber}{1}
\input{sections/analysis}
\input{sections/related_work}
\input{sections/conclusion}

\input{sections/statements}

\bibliography{iclr2027_conference}
\bibliographystyle{iclr2027_conference}

\setcounter{topnumber}{3}
\makeatletter
\setlength{\@fptop}{0pt}
\setlength{\@fpsep}{20pt plus 6pt}
\setlength{\@fpbot}{0pt plus 1fil}
\makeatother
\clearpage
\appendix
\input{sections/appendix}

\end{document}

%% file: math_commands.tex
\usepackage{amsmath,amsfonts,bm}

\def\eqref#1{equation~\ref{#1}}

\def\1{\bm{1}}

\DeclareMathAlphabet{\mathsfit}{\encodingdefault}{\sfdefault}{m}{sl}
\SetMathAlphabet{\mathsfit}{bold}{\encodingdefault}{\sfdefault}{bx}{n}

\def\gA{{\mathcal{A}}}

\def\gD{{\mathcal{D}}}

\def\gS{{\mathcal{S}}}

\newcommand{\E}{\mathbb{E}}

%% file: figures/styles.tex
\providecommand{\hefTint}{100}
\definecolor{cOursBase}{HTML}{E69F00}
\definecolor{cRNNRBase}{HTML}{0072B2}
\definecolor{cFlashSACBase}{HTML}{009E73}
\definecolor{cFastTD3Base}{HTML}{CC79A7}
\colorlet{cOurs}{cOursBase!\hefTint!white}
\colorlet{cRNNR}{cRNNRBase!\hefTint!white}
\colorlet{cFlashSAC}{cFlashSACBase!\hefTint!white}
\colorlet{cFastTD3}{cFastTD3Base!\hefTint!white}
\colorlet{cFastSAC}{cRNNR!45!white}
\colorlet{cFastSACRN}{cRNNR!70!white}
\colorlet{cOursKthree}{cOurs!60!white}
\colorlet{cCMROff}{cOurs!45!white}
\colorlet{cHomog}{cOurs!72!white}
\colorlet{cIndep}{cOurs!70!black}
\colorlet{cGroupExplore}{cOurs!55!white}
\colorlet{cGroupDefault}{cOurs}
\colorlet{cGroupExploit}{cOurs!65!black}
\colorlet{cText}{black}
\colorlet{cAxis}{black!55}
\colorlet{cTick}{black!70}
\colorlet{cGrid}{black!10}
\colorlet{cInk}{black!70}
\colorlet{cInkLight}{black!40}

\tikzset{
  ours/.style={color=cOurs, solid},
  rnnr/.style={color=cRNNR, solid},
  flashsac/.style={color=cFlashSAC, solid},
  fasttd3/.style={color=cFastTD3, solid},
  fastsac/.style={color=cFastSAC, solid},
  fastsacrn/.style={color=cFastSACRN, solid},
  oursk3/.style={color=cOursKthree, solid},
  selection/.style={color=cOurs, solid, pattern=north east lines, pattern color=cOurs},
  bound/.style={color=cOurs, fill=white, draw=cOurs, line width=0.5pt, densely dashed},
  sweepselect/.style={color=cRNNR, solid, pattern=north east lines, pattern color=cRNNR},
  sweepbound/.style={color=cRNNR, fill=white, draw=cRNNR, line width=0.5pt, densely dashed},
  cmroff/.style={color=cCMROff, solid},
  homog/.style={color=cHomog, solid},
  indep/.style={color=cIndep, solid},
  group explore/.style={color=cGroupExplore},
  group default/.style={color=cGroupDefault},
  group exploit/.style={color=cGroupExploit},
  gamma low/.style={densely dotted},
  gamma mid/.style={solid},
  gamma high/.style={densely dashed},
}

\newcommand{\heffont}{\fontsize{8}{9.5}\selectfont}
\newcommand{\heftickfont}{\fontsize{7}{8}\selectfont}
\pgfplotsset{
  hef fonts/.style={
    tick label style={font=\heftickfont, text=cTick,
      /pgf/number format/assume math mode=true,
      /pgf/number format/1000 sep={}},
    label style={font=\heffont, text=cText},
    title style={font=\heffont, text=cText, yshift=-2pt, text depth=0pt},
    legend style={font=\heffont},
  },
}

\pgfplotsset{
  hef k ticks/.style={
    scaled y ticks=false,
    yticklabel={%
      \pgfkeys{/pgf/fpu=true, /pgf/fpu/output format=fixed}%
      \pgfmathparse{abs(\tick)<1000}%
      \pgfkeys{/pgf/fpu=false}%
      \ifdim\pgfmathresult pt>0pt
        \pgfmathprintnumber[assume math mode=true]{\tick}%
      \else
        \pgfkeys{/pgf/fpu=true, /pgf/fpu/output format=fixed}%
        \pgfmathparse{\tick/1000}%
        \pgfkeys{/pgf/fpu=false}%
        \pgfmathprintnumber[precision=1, fixed, fixed zerofill=false, assume math mode=true]{\pgfmathresult}k%
      \fi
    },
  },
}
\pgfplotsset{
  colormap={hefcividis}{rgb255(0cm)=(0,34,78) rgb255(1cm)=(65,77,107)
    rgb255(2cm)=(124,123,120) rgb255(3cm)=(188,175,111) rgb255(4cm)=(254,232,56)},
}
\pgfplotsset{
  hef axis/.style={
    hef fonts,
    scale only axis,
    axis lines*=left,
    axis line style={cAxis, line width=0.4pt},
    tick style={cAxis, line width=0.4pt},
    tick align=outside, tick pos=left,
    major tick length=2pt, minor tick length=0pt,
    ymajorgrids, grid style={cGrid, line width=0.3pt, solid},
    axis on top=false,
    clip=false,
    enlarge x limits=false,
    unbounded coords=jump,
    every axis plot/.append style={line width=0.9pt},
  },
  hef curve/.style={
    hef axis,
    xmin=0, ymin=0,
    enlarge y limits={upper, value=0.05},
    no marks,
    clip=true,
    hef k ticks,
  },
  hef curve main/.style={hef curve, width=3.6cm, height=2.6cm},
  hef curve wide/.style={hef curve, width=5.6cm, height=3.2cm},
  hef curve appendix/.style={hef curve, width=2.6cm, height=1.7cm},
  hef bars/.style={
    hef axis,
    ymin=0,
    enlarge y limits={upper, value=0.12},
    xtick=\empty,
    xmin=0.4, xmax=3.6,
  },
  hef bars main/.style={hef bars, width=4.2cm, height=2.6cm},
  hef bars small/.style={hef bars, width=2.4cm, height=2.0cm},
  hef grid/.style={
    hef fonts,
    scale only axis,
    axis line style={draw=none},
    enlarge x limits={abs=0.5}, enlarge y limits={abs=0.5},
    tick style={draw=none},
    tick label style={text=cText},
    ymajorgrids=false,
    colormap name=hefcividis,
    colorbar style={hef fonts, width=3pt, ytick style={draw=none}},
  },
}

\pgfplotsset{
  hef x column/.initial=env_step_M,
  hef center/.initial=mean,
}
\newcounter{hefband}
\newcommand{\hefcurve}[3][]{%
  \stepcounter{hefband}%
  \edef\hefcurvedo{%
    \noexpand\addplot[draw=none, name path=\thehefband hefbandlo, forget plot]
      table[x=\pgfkeysvalueof{/pgfplots/hef x column}, y=#3_lo, col sep=comma] {#2};
    \noexpand\addplot[draw=none, name path=\thehefband hefbandhi, forget plot]
      table[x=\pgfkeysvalueof{/pgfplots/hef x column}, y=#3_hi, col sep=comma] {#2};
    \noexpand\addplot[hef band, #1, forget plot]
      fill between[of=\thehefband hefbandlo and \thehefband hefbandhi];
    \noexpand\addplot[#1, hef line]
      table[x=\pgfkeysvalueof{/pgfplots/hef x column}, y=#3_\pgfkeysvalueof{/pgfplots/hef center}, col sep=comma] {#2};}%
  \hefcurvedo%
}
\tikzset{
  hef band/.style={draw=none, fill, fill opacity=0.3},
  hef line/.style={line width=0.9pt, fill=none},
  hef reference/.style={draw=cInkLight, densely dashed, line width=0.5pt, fill=none},
}

\pgfplotsset{
  hef bar/.style={
    ybar, bar width=0.72, bar shift=0pt, draw=none, fill,
    error bars/y dir=both, error bars/y explicit,
    error bars/error bar style={cInk, line width=0.5pt, solid},
    error bars/error mark options={rotate=90, cInk, mark size=1.4pt, line width=0.5pt},
  },
}
\tikzset{
  hef bar label/.style={font=\heftickfont, text=cText, anchor=south, yshift=1.5pt},
}
\makeatletter
\pgfplotsset{
  hef bar row/.style={x filter/.append code={%
    \ifnum\coordindex=#1\relax\else\let\pgfmathresult=\pgfutil@empty\fi}},
}
\makeatother
\newcommand{\hefbar}[3][]{%
  \addplot[hef bar, #1, hef bar row=#3]
    table[x=x, y=point,
      y error plus expr=\thisrow{hi}-\thisrow{point},
      y error minus expr=\thisrow{point}-\thisrow{lo},
      col sep=comma] {#2};%
}
\newcommand{\hefbarlabels}[2][]{%
  \addplot[only marks, mark=none, forget plot,
    nodes near coords, point meta=explicit symbolic,
    every node near coord/.append style={hef bar label}, #1]
    table[x=x, y=hi, meta=label, col sep=comma] {#2};%
}
\pgfplotsset{hef bar plain/.style={error bars/y dir=none}}
\tikzset{hef bar note/.style={font=\heftickfont, text=cTick, rotate=90, anchor=west,
  inner sep=0.5pt, xshift=0pt}}
\newcommand{\hefbarnotes}[1]{%
  \addplot[only marks, mark=none, forget plot,
    nodes near coords, point meta=explicit symbolic,
    every node near coord/.append style={hef bar note}]
    table[x=x, y expr=0, meta=note, col sep=comma] {#1};%
}
\tikzset{hef na label/.style={font=\heftickfont, text=cInkLight, anchor=south}}
\newcommand{\hefbarna}[1]{%
  \addplot[only marks, mark=none, forget plot,
    nodes near coords, point meta=explicit symbolic,
    every node near coord/.append style={hef na label}]
    table[x=x, y=na_y, meta=na_label, col sep=comma] {#1};%
}

\pgfplotsset{
  hef dot/.style={
    only marks, mark=|, mark size=2.6pt, mark options={cInk, line width=0.6pt},
    error bars/x dir=both, error bars/x explicit,
    error bars/error bar style={line width=3.6pt, solid, opacity=0.75, line cap=butt},
    error bars/error mark=none,
  },
  hef thin/.style={mark size=1.6pt,
    error bars/error bar style={line width=1.6pt, solid, opacity=0.75, line cap=butt}},
  hef upper/.style={y filter/.expression={y-0.17}},
  hef lower/.style={y filter/.expression={y+0.17}},
  hef dots/.style={
    hef axis,
    ymajorgrids=false, xmajorgrids=true,
    y dir=reverse,
  },
}
\tikzset{hef open/.style={mark options={fill=white, line width=0.6pt}}}
\newcommand{\hefdot}[4][]{%
  \addplot[hef dot, #1, hef bar row=#3]
    table[x=#4, y=y,
      x error plus expr=\thisrow{#4_hi}-\thisrow{#4},
      x error minus expr=\thisrow{#4}-\thisrow{#4_lo},
      col sep=comma] {#2};%
}

\newcommand{\hefswatch}[1]{%
  \tikz[baseline=-0.55ex]{\path[fill, draw=none, #1] (0,-0.09) rectangle (0.32,0.09);}}
\newcommand{\heflegend}[2]{\hefswatch{#1}\,#2}
\tikzset{
  hef legend/.style={font=\heffont, text=cText, inner sep=2pt, anchor=north},
  hef axis label/.style={font=\heffont, text=cText, inner sep=1pt},
}

\tikzset{
  hef stage/.style={rounded corners=8pt, draw=none, fill=#1!7, inner sep=8pt},
  hef stage label/.style={font=\heffont\bfseries, text=cText, inner sep=6pt},
  hef block/.style={rounded corners=5pt, draw=none, fill=#1!30, inner sep=5pt,
    align=center, font=\heffont, text=cText},
  hef subblock/.style={rounded corners=4pt, draw=none, fill=#1!15, inner sep=3pt,
    align=center, font=\heftickfont, text=cText},
  hef flow/.style={-{Latex[round, length=5pt, width=4pt]}, line width=1pt,
    cInk, rounded corners=5pt},
  hef flow secondary/.style={hef flow, cInkLight},
  hef flow line/.style={line width=1pt, cInk, rounded corners=5pt},
  hef tile/.style={draw=none, minimum size=9pt, inner sep=0pt},
}

%% file: figures/timing_macros.tex
\newcommand{\heftimingoverhead}{2 to 11}

\newcommand{\heftimingimplratio}{1.7 to 2.4}

%% file: sections/introduction.tex
\newcommand{\hefheadlinesuffix}{_mean}
\newcommand{\hefheadlinecenter}{mean}
\newcommand{\hefheadlinestat}{Mean}
\begin{figure}[!h]
  \centering
  \input{figures/headline}
  \caption{Benchmark summary. With one fixed hyperparameter set and the same group
  deployed on 56 tasks from four suites, HE-FastSAC outperforms FastSAC, FlashSAC, and FastTD3 in
  area under the learning curve (AUC) and in final score. Bars and curve show
  the mean of normalized scores over 5 seeds with 95\% stratified bootstrap
  confidence intervals.
  The throughput panel shows steps per second on MuJoCo Playground's G1JoystickFlatTerrain
  at 4096 environments, with FastSAC in its reference implementation and in our
  optimized one.}
  \label{fig:benchmark-summary}
\end{figure}
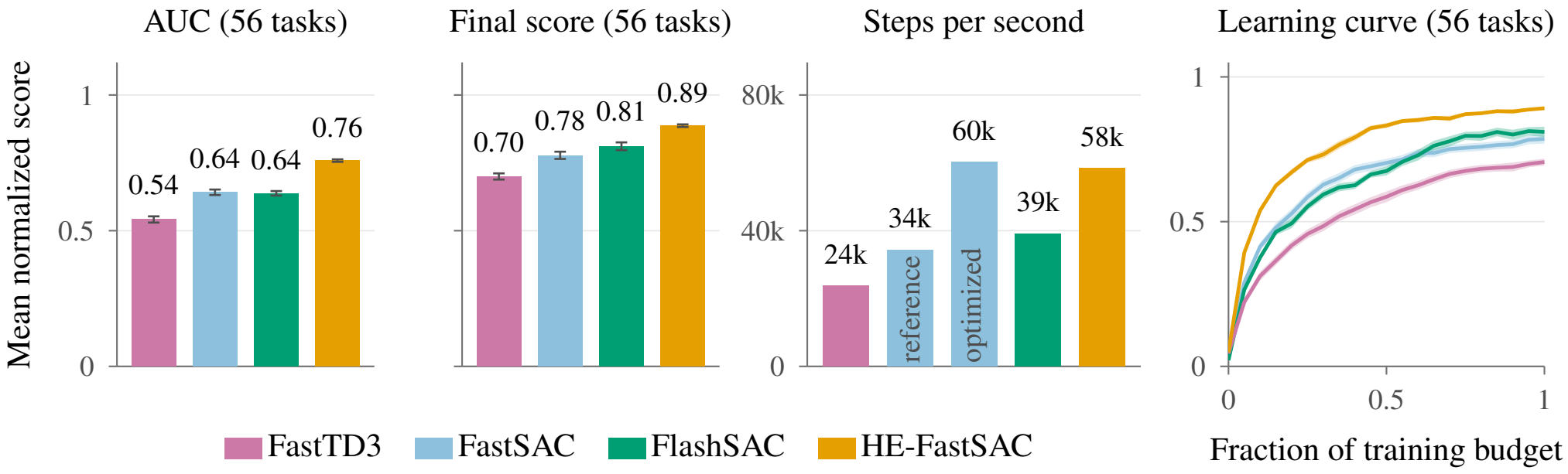

\section{Introduction}
\label{sec:intro}

On massively parallel GPU simulators, which step thousands of environments at once, on-policy methods such as PPO~\citep{schulman2017ppo} have become the standard, training locomotion controllers in minutes that transfer to physical hardware~\citep{rudin2022walkinminutes}.
More recently, off-policy methods including PQL~\citep{li2023pql}, FastTD3~\citep{seo2025fasttd3}, FastSAC~\citep{seo2025fastsac}, and FlashSAC~\citep{kim2026flashsac} have been adapted to this setting, where data reuse from a replay buffer further improves sample efficiency.
These recipes optimize a single actor and critic under a single training objective, so all parallel environments are stepped by the same policy and collect similar experience~\citep{singla2024sapg}.
The hyperparameters of this objective, such as the discount factor or the target entropy, are set per task or benchmark suite~\citep{seo2025fastsac,kim2026flashsac}.
Typically, no principled rule exists for choosing them in advance~\citep{hansen2024tdmpc2}.

One run could instead train several policies, each under a different training objective.
It would then cover several values of these hyperparameters and collect more diverse experience.
A more exploratory policy, for instance, reaches states that a less exploratory one rarely visits, and a policy with a longer horizon pursues rewards that a shorter one discounts away.
We posit that each policy can benefit both from the experience of the others and from sharing one network trained on all training objectives.

Based on this idea, we present HE-FastSAC, an extension of FastSAC that trains a population of policies~\citep{badia2020ngu,badia2020agent57,kapturowski2023meme,singla2024sapg} under different training objectives in a single run.
We split the parallel environments into groups and train one policy per group, each with its own target entropy and discount factor.
All groups share one actor and one critic, which take these two values as input so that each group keeps its own policy and value function.
Since FastSAC is off-policy, we train every policy on the experience that all groups collect.
Training the population takes only \heftimingoverhead\% longer per iteration than training a single policy, since the number of environments, the networks, and the batch size stay the same.

We find that the policy of each group learns faster and reaches a higher final score than when it is trained alone.
As a result, one run yields a good policy for each training objective.
Further, the gain comes about equally from the more diverse experience and from training one network on all training objectives.
Our interpretation is that the groups collect experience that a single training objective would not, and that the training objectives act as auxiliary tasks for one another in the shared networks~\citep{badia2020ngu,badia2020agent57}.

We evaluate HE-FastSAC on 56 tasks from four benchmark suites, MuJoCo Playground~\citep{zakka2025mjxplayground}, IsaacLab~\citep{mittal2025isaaclab}, HumanoidBench~\citep{sferrazza2024humanoidbench}, and ManiSkill~\citep{tao2024maniskill3}.
With one set of hyperparameters and the same group's policy deployed on every task, it outperforms FastSAC, FlashSAC, and FastTD3 in sample efficiency and final score (Figure~\ref{fig:benchmark-summary}).
It also matches a policy trained alone with target entropy and discount factor tuned per task, while requiring only one run.
As the best group differs between tasks, selecting the group to deploy per task from the same run yields an additional gain.

%% file: figures/headline.tex
\providecommand{\hefheadlinesuffix}{}
\providecommand{\hefheadlinecenter}{iqm}
\providecommand{\hefheadlinestat}{IQM}
\edef\hefheadfileauc{figures/data/headline_pooled_auc\hefheadlinesuffix.csv}
\edef\hefheadfilefinal{figures/data/headline_pooled_final\hefheadlinesuffix.csv}
\edef\hefheadfilecurve{figures/data/aggcurve_pooled\hefheadlinesuffix.csv}
\newcommand{\hefheadlinepanel}[1]{%
  \hefbar[fasttd3]{#1}{0}%
  \hefbar[fastsac]{#1}{1}%
  \hefbar[flashsac]{#1}{2}%
  \hefbar[ours]{#1}{3}%
  \hefbarlabels{#1}%
  \hefbarna{#1}}
\pgfplotsset{hef headline bars/.style={hef bars, width=2.2cm, height=2.6cm,
    xmin=0.4, xmax=4.6, ymax=1, ytick={0,0.5,1}}}
\newcommand{\hefspspanel}[1]{%
  \hefbar[fasttd3, hef bar plain]{#1}{0}%
  \hefbar[fastsac, hef bar plain]{#1}{1}%
  \hefbar[fastsac, hef bar plain]{#1}{2}%
  \hefbar[flashsac, hef bar plain]{#1}{3}%
  \hefbar[ours, hef bar plain]{#1}{4}%
  \hefbarlabels{#1}%
  \hefbarnotes{#1}}
\begin{tikzpicture}
  \begin{groupplot}[group style={group name=head, group size=4 by 1, horizontal sep=0.75cm}]
    \nextgroupplot[hef headline bars, title={AUC (56 tasks)}, ylabel={\hefheadlinestat{} normalized score}]
      \hefheadlinepanel{\hefheadfileauc}
    \nextgroupplot[hef headline bars, title={Final score (56 tasks)}, yticklabels={}]
      \hefheadlinepanel{\hefheadfilefinal}
    \nextgroupplot[hef headline bars, width=2.85cm, xmax=5.6, hef k ticks, ymax=80000, ytick={0,40000,80000}, title={Steps per second}]
      \hefspspanel{figures/data/headline_sps.csv}
    \nextgroupplot[hef curve, width=2.7cm, height=2.6cm,
        title={Learning curve (56 tasks)}, xlabel={Fraction of training budget},
        xmax=1, xtick={0,0.5,1}, ymax=1, ytick={0,0.5,1},
        hef x column=progress, hef center=\hefheadlinecenter]
      \hefcurve[fastsac]{\hefheadfilecurve}{fastsac}
      \hefcurve[flashsac]{\hefheadfilecurve}{flashsac}
      \hefcurve[fasttd3]{\hefheadfilecurve}{fasttd3}
      \hefcurve[ours]{\hefheadfilecurve}{ours}
  \end{groupplot}
  \node[hef legend] at ($(head c1r1.south west)!0.5!(head c3r1.south east) + (0,-0.5cm)$) {%
    \heflegend{fasttd3}{FastTD3}\quad
    \heflegend{fastsac}{FastSAC}\quad
    \heflegend{flashsac}{FlashSAC}\quad
    \heflegend{ours}{HE-FastSAC}};
\end{tikzpicture}%

%% file: sections/preliminaries.tex
\section{Preliminaries}
\label{sec:prelim}

\paragraph{Maximum-entropy reinforcement learning.}
We consider a Markov decision process with state $s \in \gS$, action $a \in \gA$, transition kernel $P$, reward $r$, and discount factor $\gamma \in [0, 1)$.
A stochastic policy $\pi_\theta(\cdot \mid s)$ acts in the environment, and transitions $(s, a, r, s')$ are stored in a replay buffer $\gD$.
SAC~\citep{haarnoja2018sac} optimizes the maximum-entropy objective
\[
J(\pi) \;=\; \E_{\pi}\!\left[ \sum_{t} \gamma^{t}\!\left( r_t + \alpha\, \mathcal{H}\big(\pi(\cdot \mid s_t)\big) \right) \right],
\]
where $\alpha \geq 0$ is the entropy temperature.
Twin critics $Q_{\phi_1}, Q_{\phi_2}$ are regressed to a soft Bellman target computed with slowly updated target networks, and the actor is updated by the reparameterization gradient.
The temperature is adjusted automatically with the constrained formulation of \citet{haarnoja2018sacapps}: $\alpha$ is learned to enforce $\E_{(s,a)\sim\pi}[-\log \pi(a \mid s)] \ge \bar{\mathcal{H}}$ for a fixed target entropy $\bar{\mathcal{H}}$, through the dual loss
\[
\mathcal{L}_\alpha \;=\; -\alpha\,\big(\log \pi(a \mid s) + \bar{\mathcal{H}}\big).
\]
The target entropy controls how much the policy explores, since a higher value keeps it more random.
The standard heuristic sets $\bar{\mathcal{H}} = -|\gA|$, where $|\gA|$ is the action dimension, and we state target entropies in units of $|\gA|$ throughout.
The discount factor controls how far into the future rewards count, with an effective horizon of $1/(1-\gamma)$ steps.
Together with the reward, $\bar{\mathcal{H}}$ and $\gamma$ specify the training objective.

\paragraph{FastSAC.}
We build on FastSAC~\citep{seo2025fastsac}, which adapts SAC to massively parallel simulation.
$N$ environments are stepped synchronously on one GPU, the actor is evaluated once per step over the batch of $N$ states, and one replay buffer $\gD$ collects the transitions of all environments.
Each environment step is followed by a fixed number of gradient updates on mini-batches of size $B$.
On top of SAC, FastSAC trains with large mini-batches, replaces the scalar critic with a categorical distributional critic~\citep{bellemare2017distributional}, and applies observation and layer normalization.
FastSAC was not evaluated on the benchmark suites we use, and its authors tune hyperparameters such as the target entropy and the discount factor per task.
We therefore use our own hyperparameters, the same for every task except the critic support (Section~\ref{sec:method}).

%% file: sections/method.tex
\section{HE-FastSAC}
\label{sec:method}

\begin{figure}[t]
  \centering
  \input{figures/overview}
  \caption{Overview of HE-FastSAC. The parallel environments (squares) are split into nine groups, each with its own target entropy and
  discount factor. The groups share the replay buffer, the actor, and the critic. Every sampled transition (bar) is relabeled to a
  random group, so each group learns from the experience of all groups. Colors mark the target entropy.}
  \label{fig:overview}
\end{figure}
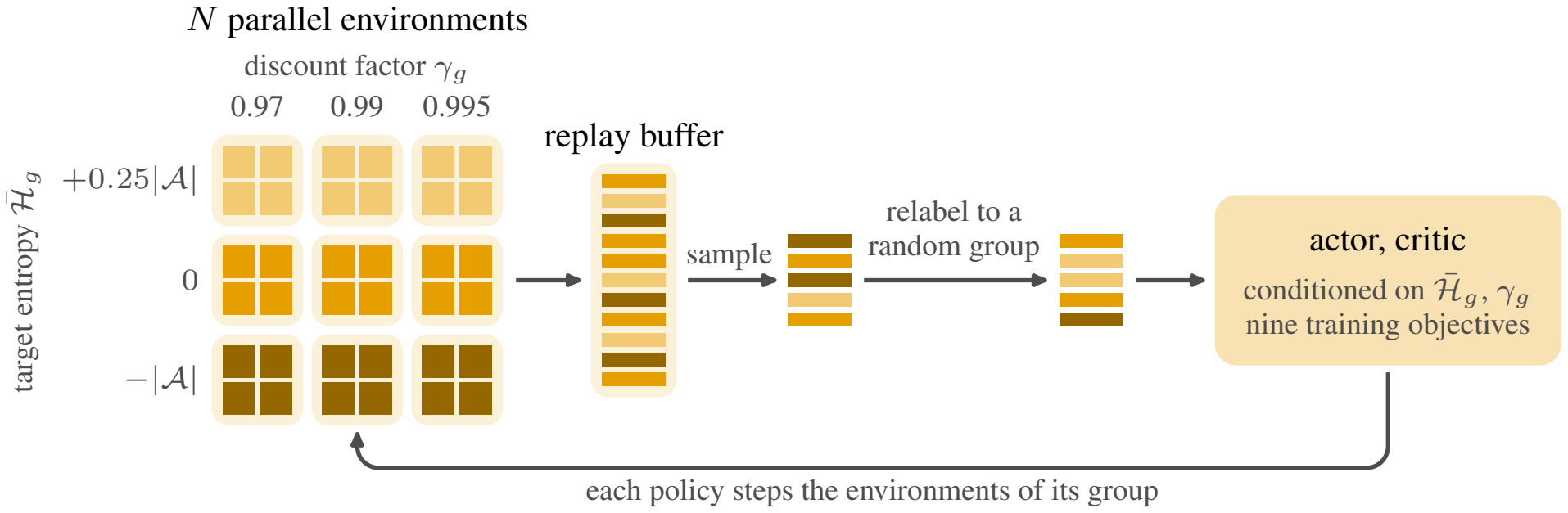

HE-FastSAC extends FastSAC to a population of policies.
We first add two components adopted from FlashSAC~\citep{kim2026flashsac} to FastSAC, reward normalization with a fixed critic support (RN) and noise repeat (NR).
We call the result FastSAC+RN+NR and use it as the baseline whenever we measure the effect of the population.
HE-FastSAC then splits the environments into groups with their own target entropy and discount factor, conditions one actor and one critic on these two values, and trains every group on the experience of all groups through cross-mixture relabeling (Figure~\ref{fig:overview}).
With a single group, it reduces to FastSAC+RN+NR.

\paragraph{Base recipe.}
The base recipe is FastSAC (Section~\ref{sec:prelim}) with two changes adopted from FlashSAC, reward normalization for the critic and noise repeat for exploration.
FastSAC's categorical critic represents only returns inside its support, which must match the task's return scale.
Reward normalization instead fixes the support to $[-5, 5]$ and normalizes rewards online with the running normalizer of SimbaV2~\citep{lee2025simbav2}, so that returns fall inside it.
Each environment tracks its discounted return $G_t$, and the normalized reward $\tilde{r}_t$ is $r_t$ divided by the larger of two terms.
The first term is the running standard deviation of $G_t$, which brings the returns to a similar scale on every task.
The second term is the running maximum of $G_t$ divided by the support bound, which keeps the largest return seen so far inside the support.
For exploration, FastSAC samples new noise for its reparameterized action at every step.
Noise repeat holds this noise for $k$ consecutive steps before resampling it, which makes exploration temporally correlated, as in gSDE~\citep{raffin2022gsde,raffin2025isaactune}.
The length $k$ is drawn from a Zeta distribution, which favors short repeats and occasionally gives long ones~\citep{dabney2021temporally}.
All other parts follow FastSAC, with one set of hyperparameters that we use unchanged on every task and suite (Appendix~\ref{app:hyperparameters}).

\paragraph{Groups.}
We split the $N$ parallel environments evenly into $K$ groups by interleaving them, i.e., environment $i$ belongs to group $i \bmod K$ for the whole run.
A group $g$ is defined by its target entropy $\bar{\mathcal{H}}_g$ and its discount factor $\gamma_g$, the two values that FastSAC tunes per task.
We use $K = 9$ groups on the grid $\bar{\mathcal{H}}_g \in \{0.25, 0, -1\} \cdot |\gA|$, $\gamma_g \in \{0.97, 0.99, 0.995\}$, which combines values common in prior recipes~\citep{haarnoja2018sacapps,seo2025fastsac,kim2026flashsac,hansen2024tdmpc2} with a more exploratory target entropy of $0.25 \cdot |\gA|$.
Each group has its own temperature $\alpha_g$, adjusted to $\bar{\mathcal{H}}_g$ by the dual loss of Section~\ref{sec:prelim}, and one reward normalizer per discount factor tracks the returns of all environments, since the scale of $G_t$ depends on $\gamma$.

\paragraph{One actor and one critic.}
We use one actor and one critic for all groups, so that both are trained on all training objectives and do not grow with $K$.
To represent a different policy and value per group, we append the group's target entropy and its log horizon $\log\frac{1}{1-\gamma_g}$ to the input, standardize them over the grid, and denote this vector by $c_g$.
Unlike a one-hot group index, $c_g$ has two dimensions for any $K$, gives groups with similar values similar inputs, and could in principle take values between the grid points, which we do not evaluate.
The log horizon separates the discount factors, which lie close together as values ($0.97$, $0.99$, and $0.995$) but imply horizons of about 33, 100, and 200 steps.
Unless noted otherwise, we evaluate HE-FastSAC with the actor conditioned on the default group, $\bar{\mathcal{H}} = 0$ and $\gamma = 0.99$, which are the values we use for FastSAC.

\paragraph{Cross-mixture relabeling.}
If each group were trained only on its own transitions, an exploitative group would rarely see the rewards found by the exploratory ones.
We therefore train every group on the experience of all groups, as in the cross-mixture training of MEME~\citep{kapturowski2023meme}.
At every gradient update, each sampled transition is assigned a group $g'$ drawn uniformly at random, independent of the group that collected it.
The transition then updates the actor, the critic, and the temperature of $g'$ only, whereas in MEME each sample updates every member.

For a one-step target, a transition $(s, a, r, s')$ relabeled to $g'$ has the critic target
\begin{equation}
  y = \tilde{r} + \gamma_{g'} \Bigl( Q_{\bar{\phi}}(s', a', c_{g'}) - \alpha_{g'} \log \pi_\theta(a' \mid s', c_{g'}) \Bigr), \qquad a' \sim \pi_\theta(\cdot \mid s', c_{g'}),
  \label{eq:cmr-target}
\end{equation}
where $Q_{\bar{\phi}}$ is the target critic and $\tilde{r}$ is normalized with the normalizer of $\gamma_{g'}$.
Every group-dependent quantity of the target is that of $g'$: the discount factor, the temperature, the reward normalizer, and the conditioning of the actor and the critic.
Because the next action $a'$ is also sampled from the policy of $g'$, the target estimates the value of $g'$'s own policy, no matter which group collected the transition.
The $n$-step categorical target and the actor loss use $g'$ in the same way (Algorithm~\ref{alg:hefastsac}).
The rewards of the $n$-step target, however, still follow the actions of the policy that collected the transition, which biases the target slightly (Appendix~\ref{app:nstep}).

%% file: figures/overview.tex
\begin{tikzpicture}[x=1.12cm, y=1.12cm,
  ov note/.style={font=\heftickfont, text=cTick, inner sep=0pt},
  ov label/.style={hef axis label, inner sep=0pt}]
  \newcommand{\ovpanel}[4]{\path[hef subblock=cOurs] (#1,#2) rectangle (#3,#4);}
  \newcommand{\ovtile}[3]{\node[hef tile, fill=#3, minimum size=0.258cm] at (#1,#2) {};}
  \newcommand{\ovstripe}[3]{\fill[#3] (#1,#2) rectangle ++(0.46,0.1);}

  \node[ov label] at (1.885,2.98) {$N$ parallel environments};
  \node[ov note] at (1.885,2.64) {discount factor $\gamma_g$};
  \foreach \v/\x in {0.97/1.165, 0.99/1.885, 0.995/2.605} {\node[ov note] at (\x,2.37) {\v};}
  \node[ov note, rotate=90] at (-0.52,1.115) {target entropy $\bar{\mathcal{H}}_g$};
  \foreach \v/\y in {$+0.25|\gA|$/1.835, $0$/1.115, $-|\gA|$/0.395} {\node[ov note, anchor=east] at (0.75,\y) {\v};}
  \foreach \r/\c in {0/cGroupExploit, 1/cGroupDefault, 2/cGroupExplore} \foreach \q in {0,1,2} {
    \ovpanel{0.835+0.72*\q}{0.065+0.72*\r}{1.495+0.72*\q}{0.725+0.72*\r}
    \foreach \i in {0,1} \foreach \j in {0,1} {\ovtile{1.03+0.72*\q+0.27*\i}{0.26+0.72*\r+0.27*\j}{\c}}}
  \draw[hef flow] (3.03,1.115) -- (3.5,1.115);
  \ovpanel{3.57}{0.27}{4.19}{1.96}
  \foreach \k/\c in {0/cGroupDefault, 1/cGroupExploit, 2/cGroupExplore, 3/cGroupDefault, 4/cGroupExploit, 5/cGroupExplore,
    6/cGroupDefault, 7/cGroupDefault, 8/cGroupExploit, 9/cGroupExplore, 10/cGroupDefault} {\ovstripe{3.65}{0.35+0.143*\k}{\c}}
  \node[ov label] at (3.88,2.14) {replay buffer};
  \draw[hef flow] (4.27,1.115) -- (4.91,1.115);
  \node[ov note] at (4.57,1.29) {sample};
  \foreach \k/\c/\d in {0/cGroupDefault/cGroupExploit, 1/cGroupExplore/cGroupDefault, 2/cGroupExploit/cGroupExplore,
    3/cGroupDefault/cGroupExplore, 4/cGroupExploit/cGroupDefault} {
    \ovstripe{4.99}{0.779+0.143*\k}{\c}
    \ovstripe{6.95}{0.779+0.143*\k}{\d}}
  \draw[hef flow] (5.54,1.115) -- (6.86,1.115);
  \node[ov note, align=center] at (6.19,1.47) {relabel to a\\random group};
  \draw[hef flow] (7.5,1.115) -- (8.0,1.115);
  \path[hef block=cOurs] (8.07,0.5) rectangle (10.57,1.73);
  \node[ov label] at (9.32,1.4) {actor, critic};
  \node[ov note, align=center] at (9.32,0.92) {conditioned on $\bar{\mathcal{H}}_g$, $\gamma_g$\\nine training objectives};
  \draw[hef flow] (9.32,0.45) -- (9.32,-0.24) -- (1.885,-0.24) -- (1.885,0.02);
  \node[ov note] at (5.6,-0.42) {each policy steps the environments of its group};
\end{tikzpicture}

%% file: sections/results.tex
\section{Experiments}
\label{sec:results}

We first compare HE-FastSAC with other off-policy methods (Section~\ref{sec:results-main}).
We then measure what a policy gains from the population (Section~\ref{sec:results-population}), what selecting the deploy group per task adds (Section~\ref{sec:results-selection}), and how much more time the population takes to train (Section~\ref{sec:results-cost}).
Section~\ref{sec:analysis} then analyzes the gain from the population in more detail.

\paragraph{Setup.}
We evaluate on 56 tasks from four benchmark suites, MuJoCo Playground~\citep{zakka2025mjxplayground}, IsaacLab~\citep{mittal2025isaaclab}, HumanoidBench~\citep{sferrazza2024humanoidbench}, and ManiSkill~\citep{tao2024maniskill3}, which range from classic control to humanoid locomotion and manipulation (Appendix~\ref{app:environments}).
We report Playground as two suites, DMC for its port of the DeepMind Control Suite~\citep{tassa2018dmcontrol} and joystick for its humanoid locomotion tasks.
On each suite, all methods use the same number of parallel environments and gradient updates (Appendix~\ref{app:hyperparameters}).
We normalize the returns of each task by a published reference score.
We report the final score, i.e., the mean over the last three evaluations, and the area under the learning curve (AUC), which also reflects how fast a method learns.
Both are aggregated over the tasks and five seeds as the mean and the interquartile mean (IQM) with 95\% stratified bootstrap confidence intervals~\citep{agarwal2021rliable}.

\paragraph{Baselines.}
We compare against FastSAC~\citep{seo2025fastsac}, FlashSAC~\citep{kim2026flashsac}, and FastTD3~\citep{seo2025fasttd3}.
FastSAC runs in our implementation with our hyperparameters, while FlashSAC and FastTD3 use their published configurations, which are set per suite and per task, respectively (Appendix~\ref{app:hyperparameters}).
In order to isolate the effect of the population, we also compare against FastSAC+RN+NR, which is HE-FastSAC with a single group at the default target entropy and discount factor.

\subsection{Comparison with the baselines}
\label{sec:results-main}

\newcommand{\hefcmpmetric}{final_mean}
\newcommand{\hefcmplabel}{Mean final score}
\newcommand{\hefcmpymax}{1.2}
\begin{figure}[t]
  \centering
  \input{figures/comparison}
  \caption{Comparison with the baselines. HE-FastSAC has the highest AUC and final score
  pooled over the 56 tasks and the highest final score on every suite except
  joystick. Top: mean and IQM of AUC and final score, and the probability that HE-FastSAC improves on
  each baseline (thick bar AUC, thin bar final score). Bottom: mean final score per
  suite. Values in Table~\ref{tab:pooled}, per-suite AUC in Figure~\ref{fig:persuite-final}, per task in Appendix~\ref{app:per-task}.}
  \label{fig:comparison}
\end{figure}
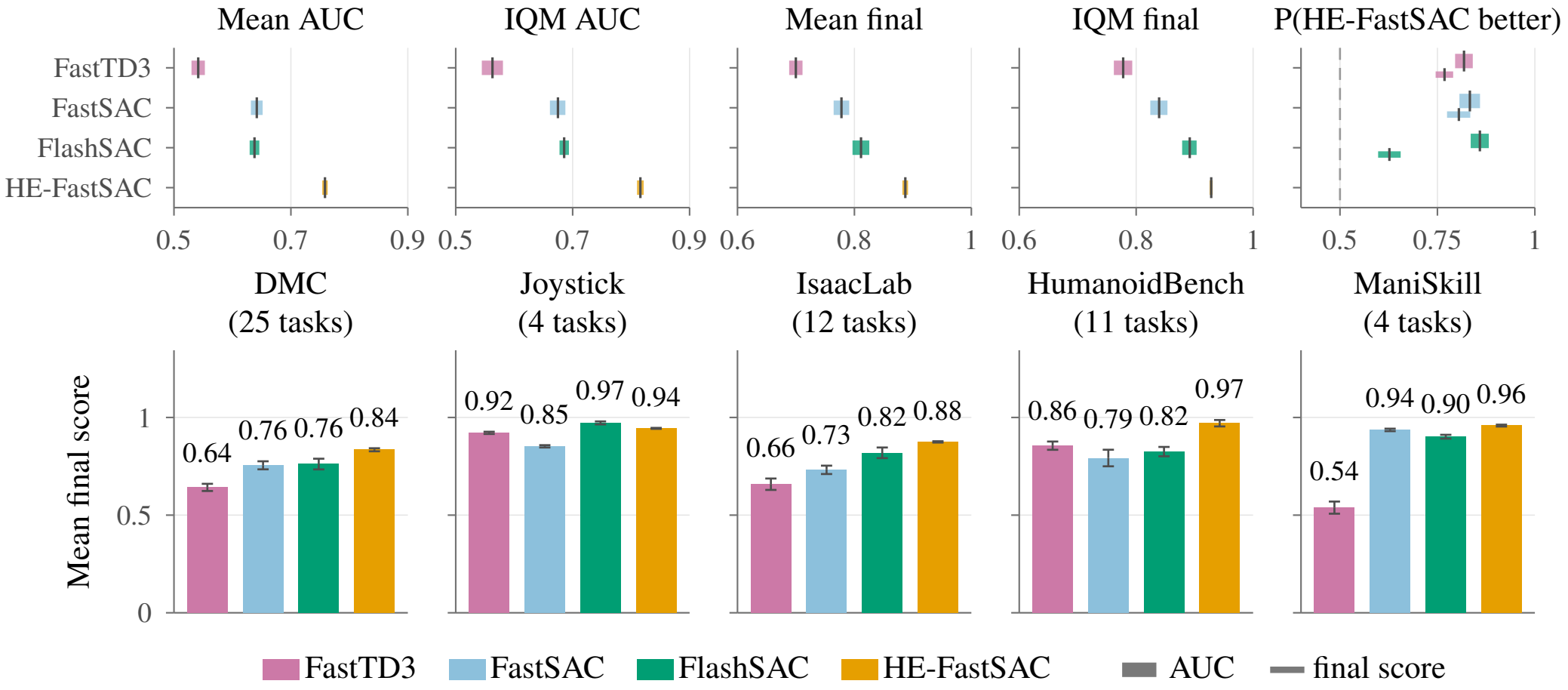
Pooled over the 56 tasks, HE-FastSAC learns faster and reaches a higher final score than every baseline (Figure~\ref{fig:comparison}, top).
Its mean final score is 0.89, compared to 0.81 for FlashSAC, the best of the three published methods.
HE-FastSAC reaches this with one set of hyperparameters and the same group deployed on every task, whereas FlashSAC sets its hyperparameters per suite and FastTD3 per task.
It also has the highest AUC on every suite and the highest final score on every suite except joystick, where FlashSAC ends higher (Figure~\ref{fig:comparison}, bottom; Figure~\ref{fig:persuite-final}).

\subsection{Ablation ladder}
\label{sec:results-population}

\begin{figure}[t]
  \centering
  \input{figures/ladder}
  \caption{Ablation ladder. Each row adds one component to FastSAC: the entropy groups are three groups
  that differ only in target entropy, and the discount groups extend them to all nine. A policy with the
  baseline's target entropy and discount factor trains better inside the population
  than alone, and selecting the deploy group per task adds a further gain. Pooled
  mean and IQM, and the probability of improvement over FastSAC+RN+NR and, for selection, over the default group
  (thick bar AUC, thin bar final score). Values in Table~\ref{tab:pooled}, per-suite
  scores in Figure~\ref{fig:persuite-final}.}
  \label{fig:ladder}
\end{figure}
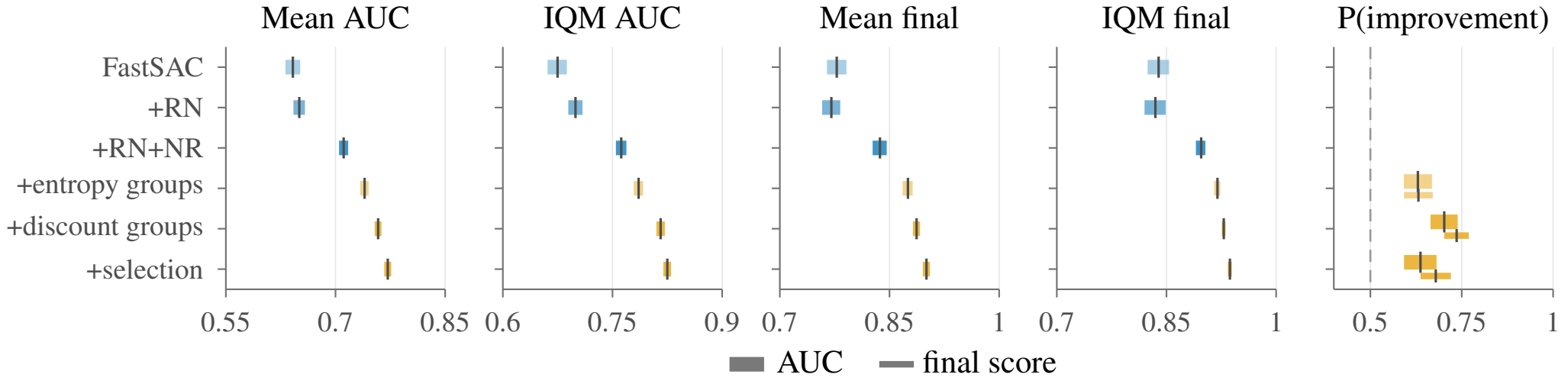
A policy learns faster and reaches a higher final score inside the population than when it is trained alone with the same target entropy and discount factor.
Figure~\ref{fig:ladder} shows this by adding one component at a time to FastSAC.
With reward normalization and noise repeat, FastSAC+RN+NR already outperforms FastSAC, FlashSAC, and FastTD3 (Table~\ref{tab:pooled}), and the population improves it further.

The target entropies and the discount factors both contribute to this gain, but on different suites (Figure~\ref{fig:persuite-final}).
In final score, the target entropies help most on HumanoidBench and ManiSkill, and the discount factors on joystick and IsaacLab, so we vary both.
The gain also depends on the task.
Tasks with sparse rewards, rough terrain, or in-hand manipulation gain more than the others on average, while the DMC tasks that FastSAC+RN+NR already solves gain almost nothing, and HumanoidBench stair and DMC HopperHop get worse (Appendix~\ref{app:per-task}).

\subsection{Selecting the deploy group per task}
\label{sec:results-selection}
Since one run yields nine trained policies, the group to deploy can also be chosen per task.
Picking the group that scored best in the evaluations before the one being scored (Appendix~\ref{app:selection}) gives a small additional gain over the default group (Figure~\ref{fig:ladder}).
Which group is best differs between tasks.
We attribute this to the training objective being only a proxy for what we evaluate, the undiscounted return of the policy's mean action.
Discounting~\citep{jiang2015horizon,amit2020discount} and entropy regularize this proxy, and how much regularization helps depends on the task.
Selecting is optional, however, as the default group already provides most of the gain, and a practitioner can also choose among the nine policies by any other criterion.

\subsection{Training cost}
\label{sec:results-cost}
HE-FastSAC trains nine policies in only \heftimingoverhead\% more time than FastSAC+RN+NR needs for one (Table~\ref{tab:timing}).
The overhead is small because the nine policies share one network and every update uses a batch of the same size.
HE-FastSAC also has a higher throughput than FlashSAC, FastTD3, and the reference implementation of FastSAC (Appendix~\ref{app:timing}).

%% file: figures/comparison.tex
\newcommand{\hefmainstrip}[2]{%
  \hefdot[fasttd3]{#2}{0}{#1}%
  \hefdot[fastsac]{#2}{1}{#1}%
  \hefdot[flashsac]{#2}{2}{#1}%
  \hefdot[ours]{#2}{3}{#1}}
\newcommand{\hefmainbars}[1]{%
  \hefbar[fasttd3]{#1}{0}%
  \hefbar[fastsac]{#1}{1}%
  \hefbar[flashsac]{#1}{2}%
  \hefbar[ours]{#1}{3}%
  \hefbarlabels{#1}%
  \hefbarna{#1}}
\providecommand{\hefcmpmetric}{auc}
\providecommand{\hefcmplabel}{IQM AUC}
\providecommand{\hefcmpymax}{1}
\pgfplotsset{
  hef main strip/.style={hef dots, width=2.05cm, height=1.4cm,
    ymin=0.5, ymax=4.5, ytick={1,2,3,4}, yticklabels={}, title style={yshift=-3pt}},
  hef main strip labels/.style={yticklabels={FastTD3, FastSAC, FlashSAC, HE-FastSAC}},
  hef main bars/.style={hef bars, title style={align=center}, width=2.05cm, height=2.3cm,
    xmin=0.4, xmax=4.6, ymax=\hefcmpymax, ytick={0,0.5,1}, title style={yshift=-3pt}},
}
\begin{tikzpicture}
  \begin{groupplot}[group style={group name=main, group size=5 by 2, horizontal sep=0.42cm,
      vertical sep=1.25cm, yticklabels at=edge left}]
    \nextgroupplot[hef main strip, hef main strip labels, title={Mean AUC}, xmin=0.5, xmax=0.9, xtick={0.5,0.7,0.9}]
      \hefmainstrip{mean_auc}{figures/data/main_pooled.csv}
    \nextgroupplot[hef main strip, title={IQM AUC}, xmin=0.5, xmax=0.9, xtick={0.5,0.7,0.9}]
      \hefmainstrip{iqm_auc}{figures/data/main_pooled.csv}
    \nextgroupplot[hef main strip, title={Mean final}, xmin=0.6, xmax=1, xtick={0.6,0.8,1}]
      \hefmainstrip{mean_final}{figures/data/main_pooled.csv}
    \nextgroupplot[hef main strip, title={IQM final}, xmin=0.6, xmax=1, xtick={0.6,0.8,1}]
      \hefmainstrip{iqm_final}{figures/data/main_pooled.csv}
    \nextgroupplot[hef main strip, title={P(HE-FastSAC better)}, xmin=0.4, xmax=1, xtick={0.5,0.75,1}]
      \addplot[hef reference] coordinates {(0.5,0.5) (0.5,4.5)};
      \hefdot[fasttd3, hef upper]{figures/data/main_pooled.csv}{0}{poi_auc}%
      \hefdot[fastsac, hef upper]{figures/data/main_pooled.csv}{1}{poi_auc}%
      \hefdot[flashsac, hef upper]{figures/data/main_pooled.csv}{2}{poi_auc}%
      \hefdot[fasttd3, hef thin, hef lower]{figures/data/main_pooled.csv}{0}{poi_final}%
      \hefdot[fastsac, hef thin, hef lower]{figures/data/main_pooled.csv}{1}{poi_final}%
      \hefdot[flashsac, hef thin, hef lower]{figures/data/main_pooled.csv}{2}{poi_final}%
    \nextgroupplot[hef main bars, title={DMC\\(25 tasks)}, ylabel={\hefcmplabel}]
      \hefmainbars{figures/data/headline_playground_dmc_\hefcmpmetric.csv}
    \nextgroupplot[hef main bars, title={Joystick\\(4 tasks)}]
      \hefmainbars{figures/data/headline_playground_locomotion_\hefcmpmetric.csv}
    \nextgroupplot[hef main bars, title={IsaacLab\\(12 tasks)}]
      \hefmainbars{figures/data/headline_isaaclab_\hefcmpmetric.csv}
    \nextgroupplot[hef main bars, title={HumanoidBench\\(11 tasks)}]
      \hefmainbars{figures/data/headline_humanoid_bench_\hefcmpmetric.csv}
    \nextgroupplot[hef main bars, title={ManiSkill\\(4 tasks)}]
      \hefmainbars{figures/data/headline_maniskill_\hefcmpmetric.csv}
  \end{groupplot}
  \node[hef legend] (lg) at ($(main c1r2.south west)!0.5!(main c5r2.south east) + (0,-0.3cm)$) {%
    \heflegend{fasttd3}{FastTD3}\quad
    \heflegend{fastsac}{FastSAC}\quad
    \heflegend{flashsac}{FlashSAC}\quad
    \heflegend{ours}{HE-FastSAC}\qquad
    \tikz[baseline=-0.55ex]{\draw[cInk, line width=3.6pt, opacity=0.75] (0,0) -- (0.3,0);}\,AUC\quad
    \tikz[baseline=-0.55ex]{\draw[cInk, line width=1.6pt, opacity=0.75] (0,0) -- (0.3,0);}\,final score};
\end{tikzpicture}%

%% file: figures/ladder.tex
\newcommand{\hefladderstrip}[2]{%
  \hefdot[fastsac]{#2}{0}{#1}%
  \hefdot[fastsacrn]{#2}{1}{#1}%
  \hefdot[rnnr]{#2}{2}{#1}%
  \hefdot[oursk3]{#2}{3}{#1}%
  \hefdot[ours]{#2}{4}{#1}%
  \hefdot[ours]{#2}{5}{#1}}
\pgfplotsset{
  hef ladder strip/.style={hef dots, width=1.9cm, height=2.1cm,
    ymin=0.5, ymax=6.5, ytick={1,2,3,4,5,6}, yticklabels={}, title style={yshift=-3pt}},
  hef ladder strip labels/.style={yticklabels={FastSAC, {+RN}, {+RN+NR}, {+entropy groups}, {+discount groups}, {+selection}}},
}
\begin{tikzpicture}
  \begin{groupplot}[group style={group name=lad, group size=5 by 1, horizontal sep=0.5cm, yticklabels at=edge left}]
    \nextgroupplot[hef ladder strip, hef ladder strip labels, title={Mean AUC}, xmin=0.55, xmax=0.85, xtick={0.55,0.7,0.85}]
      \hefladderstrip{mean_auc}{figures/data/ladder_pooled.csv}
    \nextgroupplot[hef ladder strip, title={IQM AUC}, xmin=0.6, xmax=0.9, xtick={0.6,0.75,0.9}]
      \hefladderstrip{iqm_auc}{figures/data/ladder_pooled.csv}
    \nextgroupplot[hef ladder strip, title={Mean final}, xmin=0.7, xmax=1, xtick={0.7,0.85,1}]
      \hefladderstrip{mean_final}{figures/data/ladder_pooled.csv}
    \nextgroupplot[hef ladder strip, title={IQM final}, xmin=0.7, xmax=1, xtick={0.7,0.85,1}]
      \hefladderstrip{iqm_final}{figures/data/ladder_pooled.csv}
    \nextgroupplot[hef ladder strip, title={P(improvement)}, xmin=0.4, xmax=1, xtick={0.5,0.75,1}]
      \addplot[hef reference] coordinates {(0.5,0.5) (0.5,6.5)};
      \hefdot[oursk3, hef upper]{figures/data/ladder_pooled.csv}{3}{poi_auc}%
      \hefdot[ours, hef upper]{figures/data/ladder_pooled.csv}{4}{poi_auc}%
      \hefdot[ours, hef upper]{figures/data/ladder_pooled.csv}{5}{poi_auc}%
      \hefdot[oursk3, hef thin, hef lower]{figures/data/ladder_pooled.csv}{3}{poi_final}%
      \hefdot[ours, hef thin, hef lower]{figures/data/ladder_pooled.csv}{4}{poi_final}%
      \hefdot[ours, hef thin, hef lower]{figures/data/ladder_pooled.csv}{5}{poi_final}%
  \end{groupplot}
  \node[hef legend] at ($(lad c1r1.south west)!0.5!(lad c5r1.south east) + (0,-0.45cm)$) {%
    \tikz[baseline=-0.55ex]{\draw[cInk, line width=3.6pt, opacity=0.75] (0,0) -- (0.3,0);}\,AUC\quad
    \tikz[baseline=-0.55ex]{\draw[cInk, line width=1.6pt, opacity=0.75] (0,0) -- (0.3,0);}\,final score};
\end{tikzpicture}%

%% file: sections/analysis.tex
\newcommand{\hefanametric}{final}
\newcommand{\hefanasuffix}{_mean}
\newcommand{\hefanalabel}{Mean final score (12 tasks)}
\newcommand{\hefanamax}{0.4}
\begin{figure}[t]
  \centering
  \input{figures/analysis}
  \caption{Sweep and population effect on the 12-task subset. The default group matches
  the per-task sweep, and the long-horizon configurations, the worst of the grid
  alone, reach the level of the rest inside the population. (a) Sweep of
  FastSAC+RN+NR, best configuration per task leave-one-seed-out (hatched) or
  in-sample (dashed, a bound). (b) Each configuration trained alone and (c) as a
  group inside the population, on one color scale, and (d) their difference. Mean final score;
  intervals in (a) and in Tables~\ref{tab:analysis} and~\ref{tab:analysis-groups}.}
  \label{fig:analysis}
\end{figure}
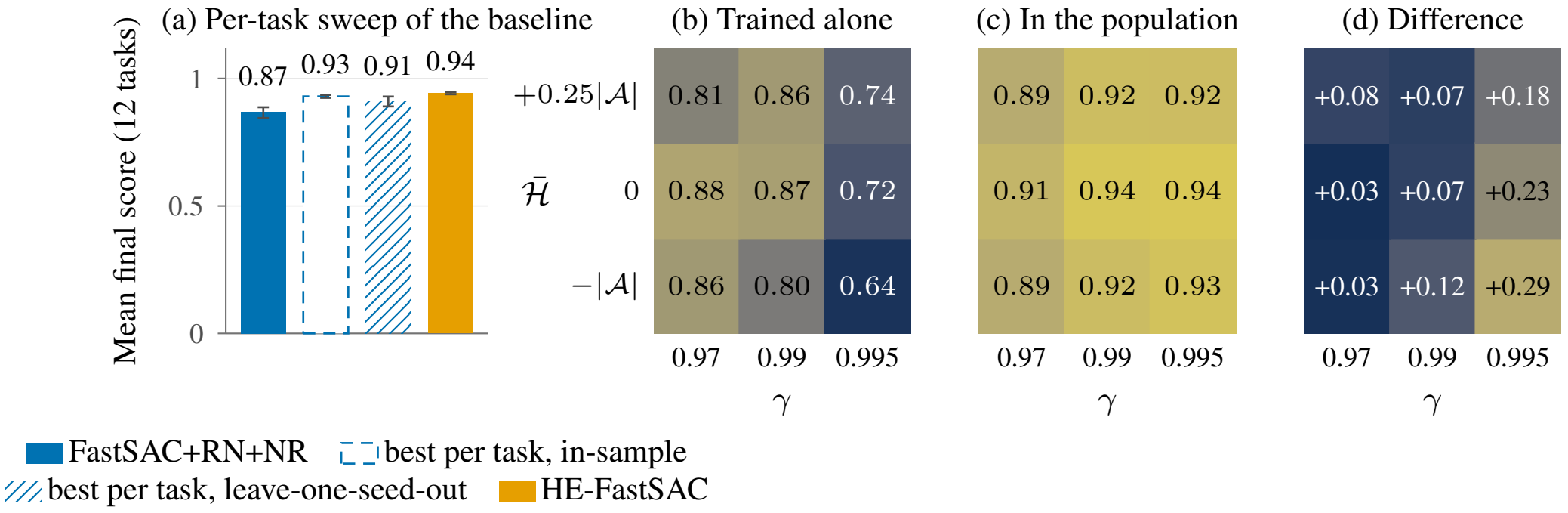

\section{Analysis}
\label{sec:analysis}

We analyze the gain from the population on 12 representative tasks, which span legged locomotion on flat and rough terrain, classic control with dense and sparse rewards, and in-hand manipulation (Appendix~\ref{app:sweep}).

\subsection{Comparison with a per-task sweep}
\label{sec:analysis-sweep}

A single training objective might perform as well as the population if its target entropy and discount factor were tuned for each task.
In order to test this, we train FastSAC+RN+NR with each of the nine configurations of our grid and pick the best one per task.
We pick it either on the same seeds it is scored on (in-sample), which favors the sweep, or on the other four seeds (leave-one-seed-out).
HE-FastSAC matches both with the same default group on every task (Figure~\ref{fig:analysis}a), and it needs one run per task instead of nine.

\subsection{Population effect per group}
\label{sec:analysis-popcell}
Every one of the nine groups reaches a higher final score inside the population than when it is trained alone (Figure~\ref{fig:analysis}b to~d).
The groups with the longest horizon gain the most, as they are the worst of the grid when trained alone but reach the level of the others inside the population.
We attribute this to the shared critic.
Values over a long horizon are slow to learn alone, but the shared critic learns them together with the values over shorter horizons.
The population thus turns nine configurations of unequal quality into nine policies of similar quality, which is why one fixed group can match per-task tuning.

\subsection{Heterogeneous collection versus joint training}
\label{sec:analysis-cmr}

\begin{figure}[t]
  \centering
  \input{figures/mechanism}
  \caption{Heterogeneous collection versus joint training on the 12-task subset. Each
  factor gives part of the gain over FastSAC+RN+NR and only both give all of it;
  relabeling off falls below the baseline. The columns give the number of policies
  collecting experience and of training objectives per network ($\dagger$: each
  group on its own data; $\ddagger$: three noise scales on one policy). Dashed rules mark
  FastSAC+RN+NR and HE-FastSAC.}
  \label{fig:mechanism}
\end{figure}
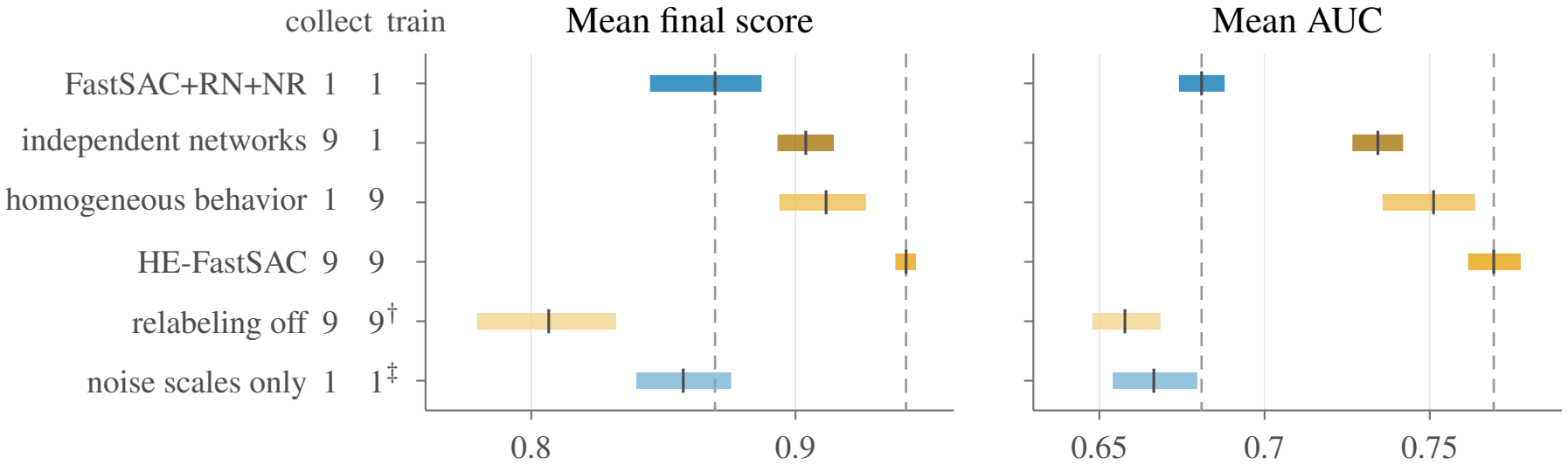

HE-FastSAC differs from FastSAC+RN+NR in two ways.
Nine policies collect the experience instead of one (heterogeneous collection), and one network is trained on nine training objectives instead of one (joint training).
In order to separate the two, we train one variant with each factor alone (Figure~\ref{fig:mechanism}).
The independent networks keep the heterogeneous collection but give every group its own actor and critic, trained on the shared replay buffer as in CERL~\citep{khadka2019cerl}, which takes nine times the parameters and update compute of HE-FastSAC.
The homogeneous-behavior variant keeps the joint training but lets the default group's policy step every environment.

Both factors matter, as each of them alone gives about half of the gain in final score.
We attribute the gain from heterogeneous collection to states and rewards that only some of the policies reach, and the gain from joint training to the training objectives acting as auxiliary tasks for one another, like the multi-horizon value functions of \citet{fedus2019hyperbolic}.
In line with this, the gradients of the groups in the shared networks point in partly different directions, but do not conflict on average (Appendix~\ref{app:gradients}).

The default group also needs the experience of the other groups.
When relabeling is off and each group is trained only on the transitions it collected itself, as in Agent57~\citep{badia2020agent57}, the default group falls below FastSAC+RN+NR on average, although both factors are still present (Figure~\ref{fig:mechanism}).
In NGU and in ensembles, in contrast, sharing experience can harm the individual members~\citep{badia2020ngu,lin2024curse}.

Varying the exploration noise does not replace the population.
A single policy that explores at three noise levels, matched to our three target entropies, performs no better than FastSAC+RN+NR (noise scales only in Figure~\ref{fig:mechanism}).
A likely reason is that noise only perturbs the actions of one policy, whereas a group with a higher target entropy is trained to value entropy along its trajectories and thus also visits different states.

\subsection{Sensitivity to the grid}
\label{sec:analysis-grid}

\begin{figure}[t]
  \centering
  \input{figures/grid}
  \caption{Sensitivity to the grid on the 12-task subset. The default group outperforms
  FastSAC+RN+NR on every grid, and its gain is smallest with doubled ranges. The columns give
  the number of groups $K$, the environments per group $N/K$ at $N = 4096$, and the grid,
  with log horizon to the right and target entropy up. Dashed rules mark FastSAC+RN+NR and
  HE-FastSAC.}
  \label{fig:grid}
\end{figure}
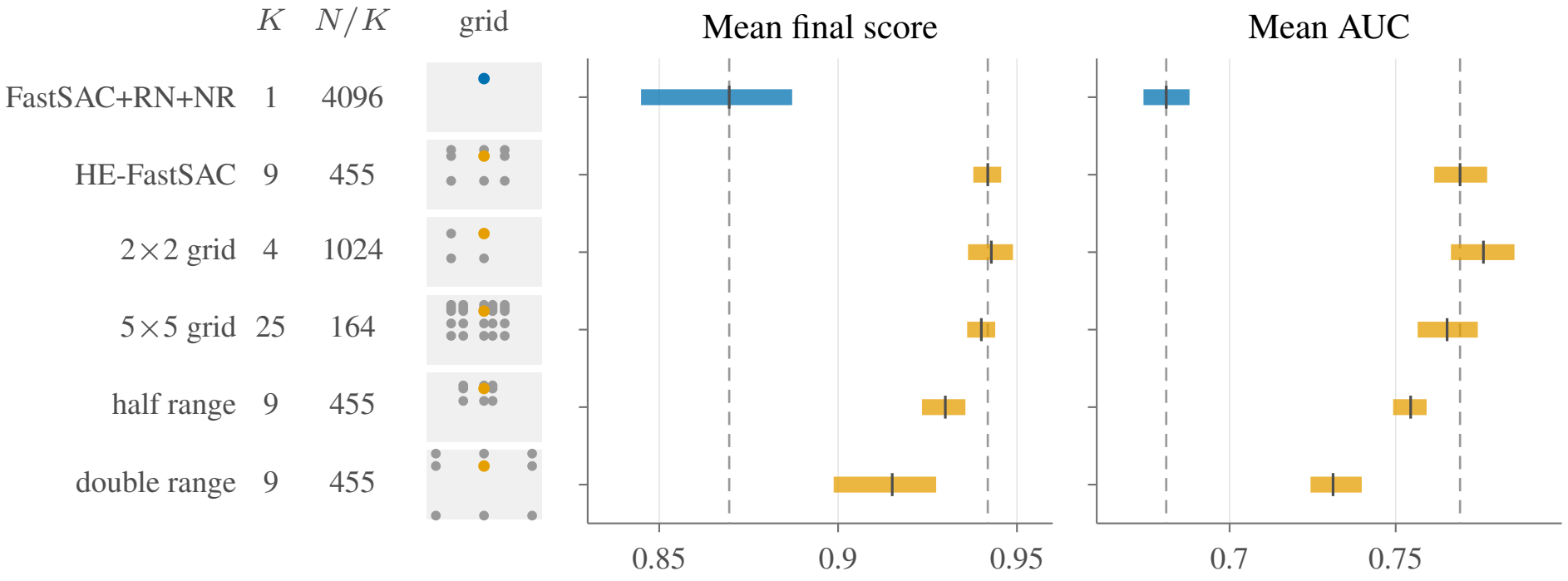

The gain holds across different choices of the grid.
We train HE-FastSAC on four other grids, two with fewer or more groups and two with halved or doubled ranges, and the default group outperforms FastSAC+RN+NR on all of them (Figure~\ref{fig:grid}; Appendix~\ref{app:sweep}).
The number of groups, and with it the number of environments per group, has little influence, as four and 25 groups perform on par with our nine.
The ranges have a larger effect, as the default group retains most of the gain with halved ranges and about 60\% of it with doubled ranges.
The choice of the ranges is an exercise in compromise.
We posit that groups with similar training objectives collect less diverse experience, while groups with very different ones benefit less from training together.

\subsection{Another base learner}
\label{sec:analysis-flashsac}
The gain is not specific to FastSAC, as adding a population of nine groups to FlashSAC~\citep{kim2026flashsac} also improves its AUC and final score (HE-FlashSAC in Table~\ref{tab:analysis}).
Its groups combine three target entropies around FlashSAC's default with our three discount factors (Appendix~\ref{app:sweep}).
As before, the grid and the deployed group are the same on every task, whereas FlashSAC sets its discount factor per suite.
On the two joystick tasks, however, FlashSAC with its own discount factor scores higher.

%% file: figures/analysis.tex
\providecommand{\hefanametric}{final}
\providecommand{\hefanasuffix}{_mean}
\providecommand{\hefanalabel}{Mean final score (12 tasks)}
\providecommand{\hefanamax}{0.4}
\providecommand{\hefanaabsmin}{0.6}
\providecommand{\hefanaabsmax}{1.0}
\providecommand{\hefanaabssplit}{0.78}
\edef\hefanasweep{figures/data/sweep_pooled_\hefanametric\hefanasuffix.csv}
\pgfplotsset{
  hef ana bars/.style={hef bars, width=2.3cm, height=2.5cm, ymin=0, ymax=1, ytick={0,0.5,1},
    xmin=0.4, xmax=4.6, title style={yshift=-3pt}},
  hef ana map/.style={hef grid, width=2.25cm, height=2.5cm, title style={yshift=-3pt},
    xmin=1, xmax=3, ymin=1, ymax=3, xtick={1,2,3}, ytick={1,2,3},
    xticklabels={0.97, 0.99, 0.995}, yticklabels={},
    xlabel={$\gamma$}, xlabel near ticks, label style={font=\heffont}},
  hef ana map labels/.style={yticklabels={$-|\mathcal{A}|$, $0$, $+0.25|\mathcal{A}|$},
    ylabel={\heffont$\bar{\mathcal{H}}$}, ylabel near ticks,
    ylabel style={rotate=-90, inner xsep=1pt}, ylabel shift=-14pt},
}
\newcommand{\hefcelllabels}[4]{%
  \addplot[only marks, mark=none, forget plot,
      nodes near coords={\pgfmathprintnumber[fixed, fixed zerofill, precision=2]{\pgfplotspointmeta}},
      point meta=explicit, restrict expr to domain={\thisrow{#2}}{#3:#4},
      every node near coord/.style={font=\heftickfont, text=#1, anchor=center}]
    table[x=x, y=y, meta=#2, col sep=comma] {figures/data/popcell.csv};}
\newcommand{\hefanamap}[1]{%
  \addplot[matrix plot*, mesh/cols=3, point meta=explicit]
    table[x=x, y=y, meta=#1, col sep=comma] {figures/data/popcell.csv};
  \hefcelllabels{white}{#1}{0}{\hefanaabssplit}
  \hefcelllabels{cText}{#1}{\hefanaabssplit}{2}}
\begin{tikzpicture}
  \begin{groupplot}[group style={group name=ana, group size=3 by 1, horizontal sep=0.6cm}]
    \nextgroupplot[hef ana map, hef ana map labels, title={(b) Trained alone},
        point meta min=\hefanaabsmin, point meta max=\hefanaabsmax]
      \hefanamap{solo_mean_final}
    \nextgroupplot[hef ana map, title={(c) In the population},
        point meta min=\hefanaabsmin, point meta max=\hefanaabsmax]
      \hefanamap{he_mean_final}
    \nextgroupplot[hef ana map, title={(d) Difference},
        point meta min=0, point meta max=\hefanamax]
      \addplot[matrix plot*, mesh/cols=3, point meta=explicit]
        table[x=x, y=y, meta=diff_mean_final, col sep=comma] {figures/data/popcell.csv};
      \addplot[only marks, mark=none, forget plot, nodes near coords, point meta=explicit symbolic,
          every node near coord/.style={font=\heftickfont, text=white, anchor=center}]
        table[x=x, y=y, meta=label_mf_light, col sep=comma] {figures/data/popcell.csv};
      \addplot[only marks, mark=none, forget plot, nodes near coords, point meta=explicit symbolic,
          every node near coord/.style={font=\heftickfont, text=cText, anchor=center}]
        table[x=x, y=y, meta=label_mf_dark, col sep=comma] {figures/data/popcell.csv};
  \end{groupplot}
  \begin{axis}[hef ana bars, name=anabars, anchor=south east,
      at={($(ana c1r1.south west) + (-1.45cm, 0)$)},
      ylabel={\hefanalabel}, title={(a) Per-task sweep of the baseline}, title style={xshift=5pt}]
    \hefbar[rnnr]{\hefanasweep}{0}
    \hefbar[sweepbound]{\hefanasweep}{1}
    \hefbar[sweepselect]{\hefanasweep}{2}
    \hefbar[ours]{\hefanasweep}{3}
    \hefbarlabels[restrict x to domain=0:4.5]{\hefanasweep}
  \end{axis}
  \node[hef legend, align=center] at ($(anabars.south) + (0,-0.85cm)$) {%
    \heflegend{rnnr}{FastSAC+RN+NR}\quad
    \heflegend{sweepbound}{best per task, in-sample}\\
    \heflegend{sweepselect}{best per task, leave-one-seed-out}\quad
    \heflegend{ours}{HE-FastSAC}};
\end{tikzpicture}%

%% file: figures/mechanism.tex
\pgfplotsset{envnoise/.style={color=cRNNR!55!white, solid}}
\pgfplotstableread[col sep=comma]{figures/data/ablation_mech_final_mean.csv}\hefmechfinal
\pgfplotstableread[col sep=comma]{figures/data/ablation_mech_auc_mean.csv}\hefmechauc
\newcommand{\hefmechdot}[4][]{%
  \addplot[hef dot, #1, hef bar row=#3]
    table[x=point, y expr=#4,
      x error plus expr=\thisrow{hi}-\thisrow{point},
      x error minus expr=\thisrow{point}-\thisrow{lo},
      col sep=comma] {figures/data/ablation_mech_#2_mean.csv};}
\newcommand{\hefmechrules}[1]{%
  \pgfplotstablegetelem{0}{point}\of#1 \edef\hefmechbase{\pgfplotsretval}%
  \pgfplotstablegetelem{6}{point}\of#1 \edef\hefmechours{\pgfplotsretval}%
  \addplot[hef reference] coordinates {(\hefmechbase,0.5) (\hefmechbase,6.5)};
  \addplot[hef reference] coordinates {(\hefmechours,0.5) (\hefmechours,6.5)};}
\newcommand{\hefmechstrip}[2]{%
  \hefmechrules{#2}%
  \hefmechdot[rnnr]{#1}{0}{1}%
  \hefmechdot[indep]{#1}{4}{2}%
  \hefmechdot[homog]{#1}{5}{3}%
  \hefmechdot[ours]{#1}{6}{4}%
  \hefmechdot[cmroff]{#1}{3}{5}%
  \hefmechdot[envnoise]{#1}{1}{6}}
\newcommand{\heffactors}[2]{\textcolor{cTick}{\makebox[0.35cm][c]{#1}\makebox[0.35cm][c]{#2}}}
\pgfplotsset{
  hef mech strip/.style={hef dots, width=4.0cm, height=2.7cm,
    ymin=0.5, ymax=6.5, ytick={1,2,3,4,5,6}, yticklabels={}, title style={yshift=-3pt}},
  hef mech labels/.style={yticklabels={
    {FastSAC+RN+NR\heffactors{1}{1}},
    {independent networks\heffactors{9}{1}},
    {homogeneous behavior\heffactors{1}{9}},
    {HE-FastSAC\heffactors{9}{9}},
    {relabeling off\heffactors{9}{9\rlap{$^\dagger$}}},
    {noise scales only\heffactors{1}{1\rlap{$^\ddagger$}}}}},
}
\begin{tikzpicture}
  \begin{groupplot}[group style={group name=mech, group size=2 by 1, horizontal sep=0.6cm}]
    \nextgroupplot[hef mech strip, hef mech labels, title={Mean final score},
        xmin=0.76, xmax=0.96, xtick={0.8,0.9}]
      \hefmechstrip{final}{\hefmechfinal}
    \nextgroupplot[hef mech strip, title={Mean AUC},
        xmin=0.63, xmax=0.79, xtick={0.65,0.7,0.75}]
      \hefmechstrip{auc}{\hefmechauc}
  \end{groupplot}
  \node[font=\heftickfont, text=cTick, anchor=south] at ($(mech c1r1.north west) + (-0.45cm, 0.04cm)$) {collect\;\,train};
\end{tikzpicture}%

%% file: figures/grid.tex
\pgfplotstableread[col sep=comma]{figures/data/grid_final_mean.csv}\hefgridfinal
\pgfplotstableread[col sep=comma]{figures/data/grid_auc_mean.csv}\hefgridauc
\newcommand{\hefgriddot}[3][]{%
  \addplot[hef dot, #1, hef bar row=#3]
    table[x=point, y expr=#3+1,
      x error plus expr=\thisrow{hi}-\thisrow{point},
      x error minus expr=\thisrow{point}-\thisrow{lo},
      col sep=comma] {figures/data/grid_#2_mean.csv};}
\newcommand{\hefgridrules}[1]{%
  \pgfplotstablegetelem{0}{point}\of#1 \edef\hefgridbase{\pgfplotsretval}%
  \pgfplotstablegetelem{1}{point}\of#1 \edef\hefgridours{\pgfplotsretval}%
  \addplot[hef reference] coordinates {(\hefgridbase,0.5) (\hefgridbase,6.5)};
  \addplot[hef reference] coordinates {(\hefgridours,0.5) (\hefgridours,6.5)};}
\newcommand{\hefgridstrip}[2]{%
  \hefgridrules{#2}%
  \hefgriddot[rnnr]{#1}{0}%
  \hefgriddot[ours]{#1}{1}\hefgriddot[ours]{#1}{2}\hefgriddot[ours]{#1}{3}%
  \hefgriddot[ours]{#1}{4}\hefgriddot[ours]{#1}{5}}
\newcommand{\hefgridglyphh}{0.8}
\newcommand{\hefgridcols}[2]{\textcolor{cTick}{\makebox[0.55cm][c]{#1}\makebox[0.75cm][c]{#2}}}
\pgfplotsset{
  hef grid strip/.style={hef dots, width=3.7cm, height=3.7cm,
    ymin=0.5, ymax=6.5, ytick={1,...,6}, yticklabels={}, title style={yshift=-3pt}},
  hef grid glyphs/.style={hef dots, width=0.95cm, height=3.7cm, xmajorgrids=false,
    xmin=-0.12, xmax=1.12, ymin=0.5, ymax=6.5, axis x line=none, axis y line*=left,
    y axis line style={draw=none}, ytick={1,...,6}, major y tick style={draw=none},
    yticklabels={
      {FastSAC+RN+NR\hefgridcols{1}{4096}},
      {HE-FastSAC\hefgridcols{9}{455}},
      {2$\times$2 grid\hefgridcols{4}{1024}},
      {5$\times$5 grid\hefgridcols{25}{164}},
      {half range\hefgridcols{9}{455}},
      {double range\hefgridcols{9}{455}}}},
}
\begin{tikzpicture}
  \begin{groupplot}[group style={group name=grid, group size=3 by 1, horizontal sep=0.35cm}]
    \nextgroupplot[hef grid glyphs]
      \foreach \r in {1,...,6} {
        \edef\hefgridpanel{\noexpand\fill[cGrid!60!white] (axis cs:-0.1,\r-0.5*\hefgridglyphh-0.05) rectangle (axis cs:1.1,\r+0.5*\hefgridglyphh+0.05);}
        \hefgridpanel}
      \addplot[only marks, mark=*, mark size=0.65pt, color=cInkLight]
        table[x=x, y expr={\thisrow{default}==1 ? nan : \thisrow{row}-\hefgridglyphh*(\thisrow{e}-0.5)}, col sep=comma]
        {figures/data/grid_glyph.csv};
      \addplot[only marks, mark=*, mark size=0.85pt, color=cRNNR]
        table[x=x, y expr={\thisrow{default}==1 && \thisrow{row}==1 ? \thisrow{row}-\hefgridglyphh*(\thisrow{e}-0.5) : nan}, col sep=comma]
        {figures/data/grid_glyph.csv};
      \addplot[only marks, mark=*, mark size=0.85pt, color=cOurs]
        table[x=x, y expr={\thisrow{default}==1 && \thisrow{row}>1 ? \thisrow{row}-\hefgridglyphh*(\thisrow{e}-0.5) : nan}, col sep=comma]
        {figures/data/grid_glyph.csv};
    \nextgroupplot[hef grid strip, title={Mean final score},
        xmin=0.83, xmax=0.96, xtick={0.85,0.9,0.95}]
      \hefgridstrip{final}{\hefgridfinal}
    \nextgroupplot[hef grid strip, title={Mean AUC},
        xmin=0.66, xmax=0.80, xtick={0.7,0.75}]
      \hefgridstrip{auc}{\hefgridauc}
  \end{groupplot}
  \node[font=\heftickfont, anchor=south east] at ($(grid c1r1.north west) + (-2pt, 0.04cm)$) {\hefgridcols{$K$}{$N/K$}};
  \node[font=\heftickfont, text=cTick, anchor=south] at ($(grid c1r1.north) + (0, 0.04cm)$) {grid};
\end{tikzpicture}%

%% file: sections/related_work.tex
\section{Related work}
\label{sec:related}

\paragraph{Reinforcement learning with massively parallel simulation.}
GPU-based simulators, and CPU-parallel pipelines paired with GPU learning, step thousands of environments alongside the learner~\citep{makoviychuk2021isaacgym,mittal2025isaaclab,zakka2025mjxplayground,tao2024maniskill3,jia2026unilab}.
PPO has been the standard algorithm in this regime~\citep{schulman2017ppo,rudin2022walkinminutes}, but recent work shows that off-policy methods scale to it as well~\citep{raffin2025isaacsim}, as do methods that learn from the parallel stream without a replay buffer~\citep{gallici2025pqn,voelcker2026reppo}.
PQL trains DDPG with asynchronous actor and learner processes, and FastTD3 and FastSAC keep PQL's large batches and distributional critic in synchronous TD3 and SAC~\citep{li2023pql,seo2025fasttd3,seo2025fastsac}.
FlashSAC and other recent work address the stability and exploration of SAC in this setting~\citep{kim2026flashsac,sabatini2026rslrlsac,xue2026fastdsac,wu2026warpsac}.
These recipes use one training objective, tuned per task or per suite~\citep{seo2025fastsac,kim2026flashsac}, whereas HE-FastSAC, which builds on FastSAC, trains several at once, one per group of environments.

\paragraph{Diverse behavior across parallel environments.}
Thousands of environments stepped by one policy collect similar trajectories, and the return of PPO saturates as environments are added~\citep{singla2024sapg,shitanda2026ensemble}.
One remedy varies the behavior of a single policy by giving each environment its own exploration noise~\citep{horgan2018apex,li2023pql,xue2026fastdsac}, with mixed results in massively parallel off-policy training~\citep{li2023pql,seo2025fasttd3}.
Another splits the environments among a population of policies.
\enlargethispage{-\baselineskip}Population-based training mutates the hyperparameters of independently trained agents~\citep{jaderberg2017pbt,petrenko2023dexpbt,shahid2025pbrlbench,flajolet2022fastpbrl}.
SAPG~\citep{singla2024sapg} and \citet{shitanda2026ensemble} pass the data of follower policies to a leader policy through importance sampling, and \citet{depaola2025diversity,depaola2026kmyriad} train the members to maximize the entropy of their collective state visitation.
HE-FastSAC also splits the environments into groups, whose policies differ in their training objective.
Unlike in the leader-follower populations, where only the leader trains on the experience of the other members, every group trains on the experience of all groups.

\paragraph{Policy families with shared parameters and experience.}
One network can represent several policies when it is conditioned on what distinguishes them, such as a goal, a task, or a loss function~\citep{schaul2015uvfa,yu2019metaworld,mclean2025multitask,dosovitskiy2020yoto}.
NGU and Agent57 use such networks for a family of policies with different intrinsic-reward weights and discount factors, conditioned on the member index, and train each member on its own episodes~\citep{badia2020ngu,badia2020agent57}.
MEME and SAC-X instead train every member on all collected data~\citep{kapturowski2023meme,riedmiller2018sacx}.
Training every member on all data tends to give efficiency gains on most games in MEME~\citep{kapturowski2023meme}, but slightly harms NGU on hard-exploration games in an ablation~\citep{badia2020ngu}.
SAPG found it worse than its leader-follower scheme~\citep{singla2024sapg}.
Separate learners can also share one replay buffer, such as the TD3 learners of CERL, which differ only in their discount factor~\citep{khadka2019cerl}, or the agents of a hyperparameter sweep~\citep{schmitt2020laser}.
In ensembles that share data in this way, each member can fall behind an agent trained alone~\citep{lin2024curse}.

Like NGU and Agent57, HE-FastSAC represents all its policies with one actor and one critic, conditioned on each group's target entropy and discount factor.
In HE-FastSAC, however, all groups share the task reward, whereas the members of NGU, Agent57, and MEME differ in the weight of an intrinsic reward.
Moreover, HE-FastSAC trains one randomly drawn group on each sampled transition, whereas MEME and SAC-X train every member on it.
Unlike in NGU and in data-sharing ensembles, sharing experience helps in HE-FastSAC.
Each of its groups trains better inside the population than when it is trained alone, and the default group needs the experience of the other groups (Sections~\ref{sec:analysis-popcell} and~\ref{sec:analysis-cmr}).

\paragraph{Target entropy and discount factor.}
A fixed target entropy does not suit every task, since it explores slowly under sparse rewards and converges to lower returns under dense rewards~\citep{hafner2023dreamerv3}.
SAC adjusts its temperature to meet a target entropy~\citep{haarnoja2018sacapps}, and the target itself can be annealed over training~\citep{xu2021tessac}.
For the discount factor, other work adapts it online~\citep{xu2018metagradient} or raises it on a schedule after each network reset~\citep{schwarzer2023bbf}.
Value functions for several discount factors have been learned as auxiliary tasks~\citep{fedus2019hyperbolic} or with the discount factor as an input~\citep{sherstan2020gammanets}.
These works change the target entropy or discount factor of a single policy over training, or predict returns under several discount factors while still training a single policy, whereas HE-FastSAC trains several policies at once, each with its own target entropy and discount factor.

%% file: sections/conclusion.tex
\section{Conclusion}
\label{sec:conclusion}

We presented HE-FastSAC, which splits the parallel environments of FastSAC into groups with different target entropies and discount factors and trains the policies of all groups in one actor and one critic on the experience of all groups.
Each policy trains better inside this population than when it is trained alone, from both the more diverse experience and the shared networks.
As a result, with one set of hyperparameters, HE-FastSAC outperforms strong off-policy baselines across 56 tasks and matches a policy whose target entropy and discount factor are tuned per task.
Our results suggest that, in massively parallel training, the parallel environments are better spent on several training objectives than on one.
Future work could learn which group to deploy, or adapt the training objectives of the groups during training.

%% file: sections/statements.tex
\clearpage
\subsection*{AI use statement}
In this work, we used generative AI tools (Claude Code) for the following tasks: providing feedback on the design of the ablation and control experiments, refining the hypotheses about the mechanism that these experiments test, implementing methods, interpreting results, and launching and monitoring long-running experiments. We have not used generative AI tools to conceive the method, to develop the conceptual framework of this work, to generate synthetic data sets, or to formulate or prove mathematical claims; translation, data cleaning, and qualitative or thematic analysis are not applicable to this work. Additionally, we used generative AI tools for tasks with recommended disclosure: drafting and editing the paper text from the authors' earlier manuscript and notes, writing the figure and table scripts, identifying and summarizing related literature, and formatting references. We have reviewed all AI-assisted work: every number in the tables and figures is produced by scripts from the logged results and cross-checked against an independent analysis pipeline, LLM-written code was tested by the authors, and every statement about cited work was checked against the cited paper by the authors. We take responsibility for the final content of this work, including text, claims, or artifacts produced with the aid of generative AI.

\subsection*{Reproducibility statement}
We provide our code, including the optimized implementation of FastSAC on which all FastSAC-based runs rely, on the project page.
Appendix~\ref{app:hyperparameters} lists hyperparameters and baseline configurations; Appendix~\ref{app:environments} lists the tasks, their normalizers, and training budgets; Section~\ref{sec:results} and Appendices~\ref{app:environments} and~\ref{app:per-task} present the evaluation protocol and statistics; and Appendix~\ref{app:timing} describes the timing protocol.

%% file: sections/appendix.tex
\input{figures/sensitivity_macros}
\input{figures/interference_macros}
\input{figures/nstep_macros}

\section{Hyperparameters and implementation details}
\label{app:hyperparameters}
FastSAC+RN+NR and HE-FastSAC use one hyperparameter set across all benchmarks (Table~\ref{tab:hyperparameters}), chosen for FastSAC and used unchanged for HE-FastSAC.
The set was fixed in preliminary experiments before the benchmark runs and was not tuned per task or per suite; most values are the defaults of FastSAC's reference implementation or values commonly used in this regime~\citep{seo2025fasttd3,kim2026flashsac}.

\begin{table}[htb]
  \caption{Hyperparameters of FastSAC, FastSAC+RN+NR, and HE-FastSAC. Values
  spanning the three columns are shared. Per-task critic supports of FastSAC are
  in Table~\ref{tab:envs}.}
  \label{tab:hyperparameters}
  \centering
  \scriptsize
  \begin{tabular}{@{}lccc@{}}
    \toprule
    Hyperparameter & FastSAC & FastSAC+RN+NR & HE-FastSAC \\
    \midrule
    \multicolumn{4}{@{}l}{\textbf{Training}} \\
    parallel environments $N$ & \multicolumn{3}{c}{4096 (HumanoidBench 128)} \\
    gradient updates per environment step & \multicolumn{3}{c}{8 (HumanoidBench 2)} \\
    discount factor $\gamma$ & 0.99 & 0.99 & $\{0.97, 0.99, 0.995\}$ per group \\
    $n$-step return & \multicolumn{3}{c}{3} \\
    target smoothing coefficient $\tau$ & \multicolumn{3}{c}{0.01} \\
    policy delay & \multicolumn{3}{c}{2} \\
    warm-up before the first update & \multicolumn{3}{c}{10 iterations} \\
    mixed precision & \multicolumn{3}{c}{bf16} \\
    \addlinespace[2pt]
    \multicolumn{4}{@{}l}{\textbf{Replay}} \\
    replay capacity, all environments & \multicolumn{3}{c}{\num{4194304}} \\
    batch size $B$ & \multicolumn{3}{c}{8192} \\
    \addlinespace[2pt]
    \multicolumn{4}{@{}l}{\textbf{Actor}} \\
    hidden layers & \multicolumn{3}{c}{$[512, 256, 128]$, SiLU, layer normalization} \\
    action squashing & \multicolumn{3}{c}{$\tanh$} \\
    log-standard-deviation bounds & \multicolumn{3}{c}{$[-5, 0]$} \\
    observation normalization & \multicolumn{3}{c}{yes} \\
    \addlinespace[2pt]
    \multicolumn{4}{@{}l}{\textbf{Critic}} \\
    hidden layers & \multicolumn{3}{c}{$[1024, 512, 256]$, SiLU, layer normalization} \\
    critic heads & \multicolumn{3}{c}{2, own target head each; actor takes the minimum} \\
    value distribution & \multicolumn{3}{c}{categorical, 101 atoms} \\
    critic support $[V_{\min}, V_{\max}]$ & per task & $[-5, 5]$ & $[-5, 5]$ \\
    reward normalization & none & SimbaV2 running & one tracker per $\gamma$ \\
    \addlinespace[2pt]
    \multicolumn{4}{@{}l}{\textbf{Exploration}} \\
    noise repeat & no & yes & yes \\
    \hspace{1em}Zeta exponent & -- & 2 & 2 \\
    \hspace{1em}maximum repeat length & -- & 16 & 16 \\
    \addlinespace[2pt]
    \multicolumn{4}{@{}l}{\textbf{Groups}} \\
    number of groups $K$ & 1 & 1 & 9 \\
    target entropy $\bar{\mathcal{H}}$ & $0$ & $0$ & $\{0.25, 0, -1\} \cdot |\gA|$ \\
    initial temperature $\alpha_{\text{init}}$ & \multicolumn{3}{c}{0.01} \\
    conditioning input $c_g$ & none & none & standardized $(\bar{\mathcal{H}}_g / |\gA|,\ \log\tfrac{1}{1-\gamma_g})$ \\
    cross-mixture relabeling & -- & -- & every sampled transition \\
    \addlinespace[2pt]
    \multicolumn{4}{@{}l}{\textbf{Optimizer}} \\
    optimizer & \multicolumn{3}{c}{AdamW} \\
    learning rate (actor, critic, $\alpha$) & \multicolumn{3}{c}{$3 \times 10^{-4}$} \\
    momentum $(\beta_1, \beta_2)$ & \multicolumn{3}{c}{$(0.9, 0.95)$} \\
    weight decay (actor, critic) & \multicolumn{3}{c}{$10^{-3}$} \\
    gradient clipping (actor, critic) & \multicolumn{3}{c}{norm 1.0} \\
    \bottomrule
  \end{tabular}
\end{table}

\paragraph{Baselines.}
FlashSAC and FastTD3 are trained from the authors' released code with their published configurations at the environment and update counts of each suite; Tables~\ref{tab:flashsac-config} and~\ref{tab:fasttd3-config} list all other changes.
Each keeps its own batch size.
FlashSAC's discount factor and $n$-step follow its released per-suite run scripts except on DMC (Table~\ref{tab:flashsac-config}).
FlashSAC's paper trains HumanoidBench in a single environment; we run it in the parallel regime of the suite.
We run FastSAC in our implementation, with our hyperparameter set and critic supports set per task (Table~\ref{tab:envs}).
Appendix~\ref{app:timing} checks our implementation against the reference implementation.

\begin{table}[htb]
  \caption{FlashSAC configuration per suite: the values of its released per-suite run
  scripts, at the environment and update counts of the suite (the paper's hyperparameter
  table lists $n = 1$ for every GPU simulator; the IsaacLab script sets $n = 3$). On DMC we
  use $\gamma = 0.99$ and $n = 3$, which scored higher in our runs than the Playground
  script's 0.97 and 1.}
  \label{tab:flashsac-config}
  \centering
  \footnotesize
  \begin{tabular}{@{}lccc@{}}
    \toprule
    Suite & $\gamma$ & $n$-step & Batch size \\
    \midrule
    Playground DMC      & 0.99 & 3 & 2048 \\
    Playground joystick & 0.97 & 1 & 2048 \\
    IsaacLab          & 0.99 & 3 & 2048 \\
    HumanoidBench     & 0.99 & 1 & 2048 \\
    ManiSkill         & 0.9  & 1 & 2048 \\
    \bottomrule
  \end{tabular}
\end{table}

\begin{table}[htb]
  \caption{FastTD3 configuration per suite. Author presets as run, at the environment
  and update counts of the suite, with batch size \num{32768} throughout; per-task
  critic supports in Table~\ref{tab:envs}. Replay slots per environment are rescaled
  so that the total equals the preset's total at its own environment count.}
  \label{tab:fasttd3-config}
  \centering
  \scriptsize
  \begin{tabular}{@{}lcccp{6.2cm}@{}}
    \toprule
    Suite & $\gamma$ & $n$-step & Atoms & Deviations from the presets \\
    \midrule
    DMC               & 0.97 & 3 & 101 & critic support $\pm 150$ (as for FastSAC) in place of $\pm 500$ \\
    Joystick          & 0.97 & 1 & 101 & none \\
    IsaacLab          & 0.99 & 8 / 1 & 251 & $n = 8$ on the velocity tasks, 1 otherwise; rough Anymal-C/D take $n = 8$ of the G1/H1 presets and 5120 replay slots \\
    HumanoidBench     & 0.99 & 1 & 101 & none \\
    ManiSkill         & 0.97 & 1 & 251 & no preset exists; IsaacLab defaults with FastSAC's support $\pm 100$ and $\gamma = 0.97$, our choice \\
    \bottomrule
  \end{tabular}
\end{table}

\paragraph{Implementation.}
HE-FastSAC reuses FastSAC's actor, critic, replay buffer, and update loop; Algorithm~\ref{alg:hefastsac} lists one training iteration.
At every update, the $n$-step return of a transition relabeled to $g'$ is recomputed from the stored per-step rewards with $\gamma_{g'}$ and the reward normalizer of $\gamma_{g'}$.
No off-policy correction is applied to the $n$-step return, as in the implementation of FastTD3 and in PQL~\citep{seo2025fasttd3,li2023pql}.
Uncorrected $n$-step returns from replay are not theoretically justified for off-policy data but are used for their convenience and empirical benefits~\citep{fedus2020replay}.
In Appendix~\ref{app:nstep}, we measure their bias in our setting and compare HE-FastSAC with FastSAC+RN+NR under 1-step returns.
Each critic head is regressed by cross-entropy to the projection of its own target head's distribution onto the support~\citep{bellemare2017distributional}.
Each reward normalizer tracks the discounted return $G_t = \gamma (1 - d_t) G_{t-1} + r_t$ of every environment, whichever group it belongs to, with $d_t = 1$ at a termination, and divides the reward by $\max(\sqrt{\sigma_G^2 + \epsilon},\ \max_t G_t / 5)$.
Noise repeat draws one repeat length for all environments at a time, and each environment keeps its own noise vector for that many steps.

\providecommand{\hemark}{\textcolor{cOursBase}{\raisebox{0.2ex}{\rule{0.55em}{0.55em}}}}
\begin{algorithm}[htb]
  \caption{One training iteration of HE-FastSAC in the form of FastSAC's Algorithm~1. As in that algorithm, the categorical critic is omitted for simplicity.
  The marked lines and the group subscripts are the changes against FastSAC+RN+NR; with $K = 1$, the changes vanish.
  $R_{g'}$ is the $n$-step return computed with $\gamma_{g'}$ and its reward normalizer, $m$ its length, $b = 0$ if it ends in a termination and $1$ otherwise, and $\bar{\ell}_g$ the mean of $\log \pi_\theta(a' \mid s_{t+m}, c_g)$ over the transitions with $g' = g$.
  $U$ is the number of gradient updates per environment step and $\lambda$ the learning rate.}
  \label{alg:hefastsac}
  \begin{algorithmic}[1]
    \Require groups $(\bar{\mathcal{H}}_g, \gamma_g)$ with conditioning vectors $c_g$; environment $i$ in group $g(i) = i \bmod K$; actor $\pi_\theta$; critic heads $Q_{\phi_1}, Q_{\phi_2}$ with targets $Q_{\bar{\phi}_1}, Q_{\bar{\phi}_2}$; temperatures $\alpha_0, \dots, \alpha_{K-1}$; replay buffer $\gD$
    \For{each environment step}
      \State $a_i \sim \pi_\theta(\cdot \mid s_i, c_{g(i)})$ for every environment $i$, with noise repeat
      \State step the environments; store the transitions in $\gD$; update the reward normalizer of each $\gamma_g$ \hfill \hemark
      \For{$u = 1, \dots, U$}
        \State sample $B$ $n$-step transitions from $\gD$
        \State draw $g' \sim \mathrm{Uniform}\{0, \dots, K-1\}$ for each transition \hfill \hemark
        \State $a' \sim \pi_\theta(\cdot \mid s_{t+m}, c_{g'})$ for each transition
        \State $y_j = R_{g'} + b\, \gamma_{g'}^{m} \bigl( Q_{\bar{\phi}_j}(s_{t+m}, a', c_{g'}) - \alpha_{g'} \log \pi_\theta(a' \mid s_{t+m}, c_{g'}) \bigr)$ for $j \in \{1, 2\}$
        \State $\phi_j \leftarrow \phi_j - \lambda \hat{\nabla}_{\phi_j} \mathcal{L}_Q(\phi_j; y_j)$ for $j \in \{1, 2\}$
        \State $\log \alpha_g \leftarrow \log \alpha_g - \lambda \hat{\nabla}_{\log \alpha_g} \bigl[ -\alpha_g \bigl( \bar{\ell}_g + \bar{\mathcal{H}}_g \bigr) \bigr]$ for each group $g$ \hfill \hemark
        \If{$u$ is even}
          \State $\theta \leftarrow \theta - \lambda \hat{\nabla}_{\theta}\, \E \bigl[ \alpha_{g'} \log \pi_\theta(a \mid s, c_{g'}) - \min_j Q_{\phi_j}(s, a, c_{g'}) \bigr]$, \quad $a \sim \pi_\theta(\cdot \mid s, c_{g'})$
        \EndIf
        \State $\bar{\phi}_j \leftarrow \tau \phi_j + (1 - \tau)\, \bar{\phi}_j$ for $j \in \{1, 2\}$
      \EndFor
    \EndFor
  \end{algorithmic}
\end{algorithm}

\section{Environment details}
\label{app:environments}
Table~\ref{tab:envs} lists every task with its normalizer, training budget, and critic support.
The 56 tasks are 29 from MuJoCo Playground, of which 25 are from its port of the DeepMind Control Suite and four are humanoid joystick-locomotion tasks, 12 from IsaacLab, 11 from HumanoidBench, and four manipulation tasks from ManiSkill.
Every method runs 4096 parallel environments, or 128 on HumanoidBench, a CPU simulator, where compute and memory limit the count.
DMC returns are divided by their bound of \num{1000}, joystick and IsaacLab returns by the near-asymptotic reference returns reported by FlashSAC~\citep{kim2026flashsac}, and HumanoidBench returns by the benchmark's success thresholds~\citep{sferrazza2024humanoidbench}.
ManiSkill reports the success rate, which is already in $[0, 1]$.
IsaacLab environments define no action bounds; every method uses FastTD3's per-task values, an action bound of $3.0$ on the two Franka tasks and $1.0$ on the other ten, which FlashSAC also uses.
The HumanoidBench tasks use the \texttt{h1hand} embodiment; their budgets are per-task caps in iterations of 128 environments, based on FastTD3's per-task budgets~\citep{seo2025fasttd3}.

\begin{table}[htb]
  \caption{Task details. Normalizer: the reference score by which returns are divided.
  Budget: environment steps of training in millions. Critic support: symmetric
  categorical support $[-V, V]$ of FastSAC and of FastTD3; the other methods use a
  fixed support with normalized rewards.}
  \label{tab:envs}
  \centering
  \scriptsize
  \input{figures/table_envs}
\end{table}

Policies are evaluated with the mean action every 1000 iterations, every 5000 on HumanoidBench, on evaluation environments separate from the training environments.
For the methods with several groups, the evaluation environments are partitioned across the groups, so that one evaluation pass yields a learning curve per group.
On the eight IsaacLab tasks without terrain curriculum, every method is evaluated on its training environments instead.
The four rough-terrain IsaacLab tasks (Rough Anymal C, Rough Anymal D, Rough G1, and Rough H1) train with IsaacLab's terrain curriculum and without online evaluation.
Since the curriculum assigns terrain types to contiguous blocks of environments, the interleaved assignment of environments to groups (Section~\ref{sec:method}) gives every group of HE-FastSAC the same mix of terrain types.
Every method saves a checkpoint every 1000 iterations, and each checkpoint is evaluated afterwards on IsaacLab's play variant of the task, which spawns the robots uniformly over all terrain levels and turns off the curriculum, the observation noise, and the external pushes.
Every checkpoint of every method is thus scored on the same terrain distribution.

The ManiSkill tasks (PullCube, LiftPegUpright, PickSingleYCB, and PegInsertionSide) run on ManiSkill's GPU backend with state observations and its normalized dense reward.
Episodes last the task's registered length, 50 control steps and 100 on PegInsertionSide, and success does not end an episode.
The score of an evaluation is the fraction of its episodes in which the task's success condition holds at some step.

\clearpage
\section{Full results}
\label{app:per-task}
\begin{figure}[htb]
  \centering
  \input{figures/persuite_final}
  \caption{Per-suite scores. Top: mean AUC of the four methods of
  Figure~\ref{fig:comparison}, whose bottom row shows their final score; middle and bottom:
  mean final score and mean AUC of the six variants of Figure~\ref{fig:ladder}. HE-FastSAC has the highest AUC on every suite.
  In final score, the population's gain comes from the target-entropy groups on HumanoidBench and ManiSkill, and mainly from the discount groups on joystick and IsaacLab.}
  \label{fig:persuite-final}
\end{figure}
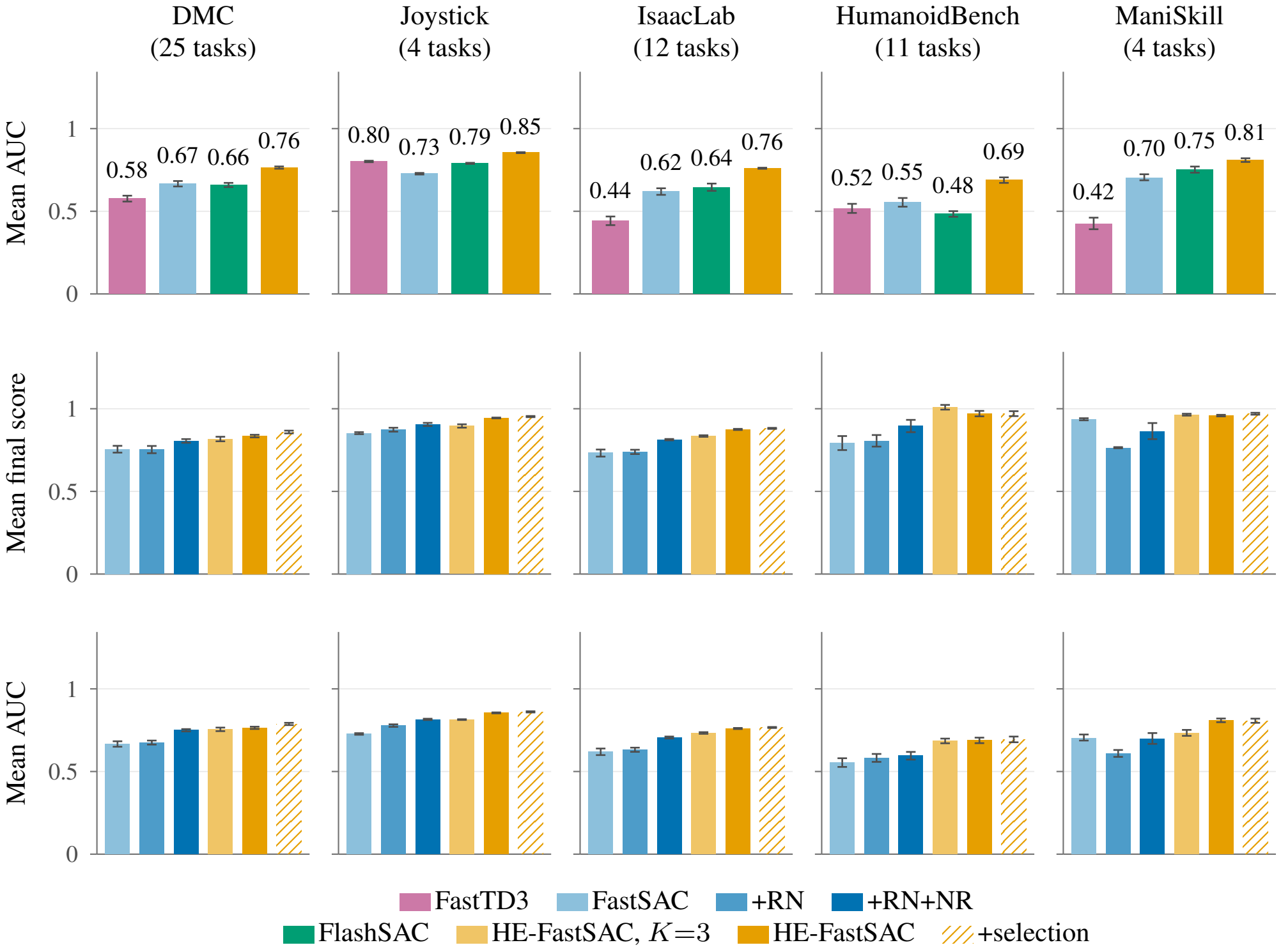

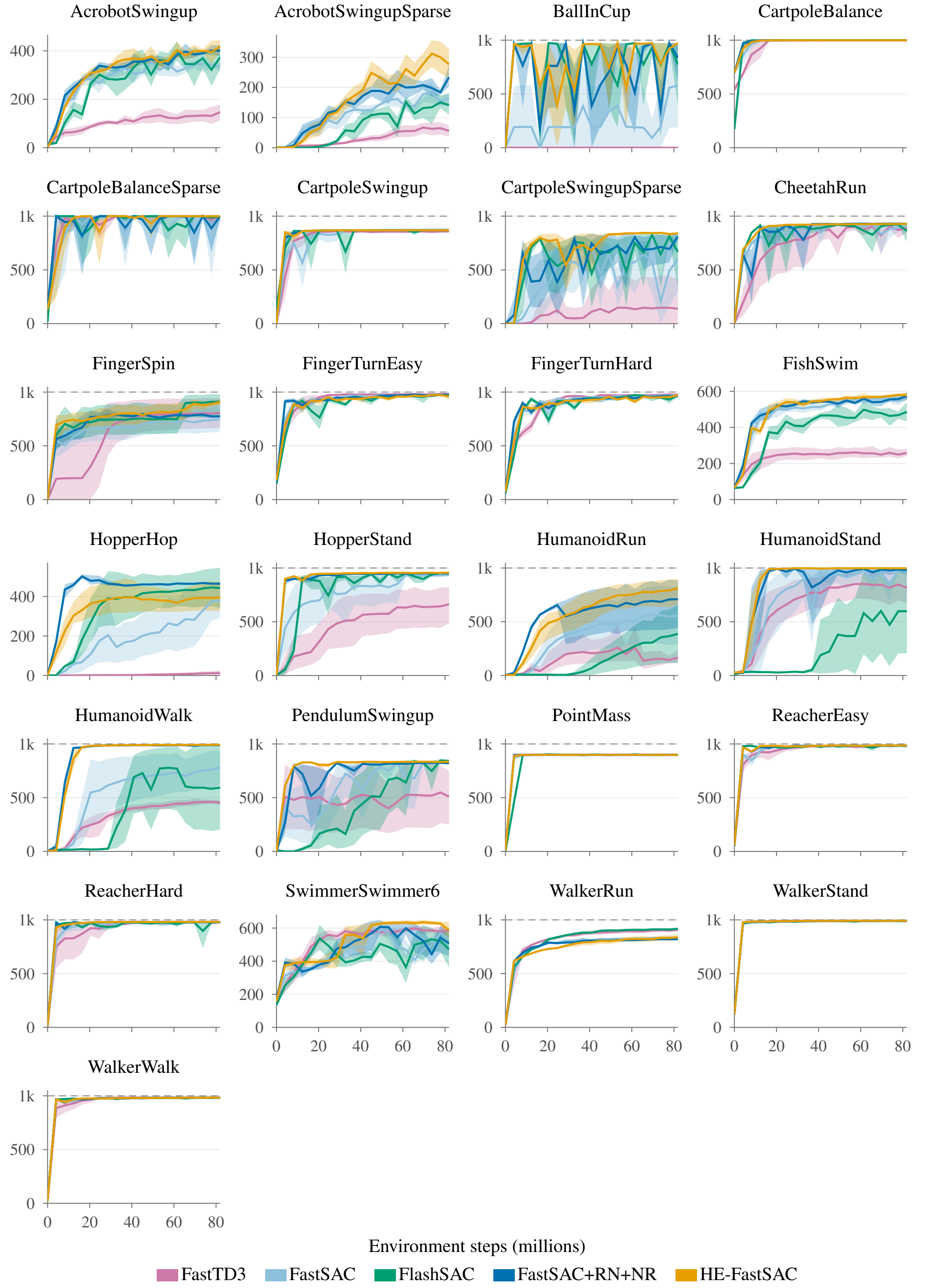
\begin{figure}[p]
  \centering
  \input{figures/curves_playground_dmc}
  \caption{Per-task learning curves, MuJoCo Playground DMC (25 tasks). Mean return over 5
  seeds with 95\% bootstrap confidence intervals over seeds; HE-FastSAC at its default
  group. The dashed gray line is the reference score of the normalization, omitted where it
  lies outside the axis range. Returns below zero are not shown.}
  \label{fig:curves-playground_dmc}
\end{figure}

Table~\ref{tab:pooled} gives the pooled values behind Figures~\ref{fig:comparison} and~\ref{fig:ladder}, and Table~\ref{tab:sensitivity} their sensitivity to the aggregation.
Figure~\ref{fig:persuite-final} breaks them down per suite, Tables~\ref{tab:pertask-final} and~\ref{tab:pertask-auc} per task, and Figures~\ref{fig:curves-playground_dmc} to~\ref{fig:curves-maniskill} show the learning curves of all 56 tasks.

\paragraph{Differences between components and tasks.}
Of the two components adopted from FlashSAC, reward normalization changes the pooled scores little on its own, since its role is to replace a per-task critic support with one fixed support for every task.
Noise repeat adds a clear gain on both metrics, in line with what FlashSAC reports.
Together, the target-entropy and discount groups add 0.05 over FastSAC+RN+NR in both mean final score and mean AUC.
In final score, the discount groups help on DMC, joystick, and IsaacLab, at some cost on HumanoidBench.
HE-FastSAC scores below FastSAC+RN+NR on HumanoidBench stair and on DMC HopperHop.
On ManiSkill, every method except FastTD3 is at or near the success ceiling on three of the four tasks, and only the fourth, PickSingleYCB, separates their final scores.

\paragraph{Statistics.}
Every interval is a 95\% stratified bootstrap confidence interval in the manner of \citet{agarwal2021rliable}.
The tasks are fixed strata and the five runs of each task are resampled with replacement, so the intervals describe the uncertainty over seeds on these tasks and not over unseen tasks.
The interval on a difference between two methods resamples the two methods independently, which is conservative for methods computed from the same runs, such as the selected group against the default group.
The IQM is the mean of the middle half of all runs of all tasks.
On the 12-task subset of Section~\ref{sec:analysis} this window holds 30 of 60 runs and covers different tasks for different methods, so the tables of Appendix~\ref{app:sweep} report the mean only.
The probability of improvement in Figures~\ref{fig:comparison} and~\ref{fig:ladder} is the probability that a run of the first method scores higher than a run of the second on the same task, averaged over the tasks, with ties counted as one half.
Normalized scores are floored at zero, which affects \heffloorpct\% of the evaluation points, two thirds of them on HumanoidBench push, where every method has negative returns in part of its evaluations.
The floor raises FlashSAC's pooled mean AUC by 0.104 and moves no other row by more than 0.002, so it favors FlashSAC rather than HE-FastSAC.

\begin{table}[htb]
  \caption{Pooled results on the 56 tasks. Mean and IQM of the normalized AUC and
  final score, with confidence intervals in brackets;
  bold marks the largest point estimate in a column. Each row of the lower block adds
  one component to FastSAC; the $K{=}9$ row is HE-FastSAC at the default group.}
  \label{tab:pooled}
  \centering
  \scriptsize
  \input{figures/table_pooled}
\end{table}

\begin{table}[htb]
  \caption{Sensitivity of the pooled means to the aggregation. Mean AUC and mean final
  score of the rows of Table~\ref{tab:pooled}, pooled over the 56 tasks, suite-balanced
  (the mean of the five per-suite means), and pooled without the floor at zero, with confidence intervals in brackets.}
  \label{tab:sensitivity}
  \centering
  \scriptsize
  \input{figures/table_sensitivity}
\end{table}

\begin{table}[p]
  \caption{Per-task final score on the 56 tasks. Mean over seeds of the eight methods of
  Table~\ref{tab:pooled} and of the group with the highest mean final score per task, which is
  selected on the evaluations it is scored on and is a bound. Bold marks
  the largest value among the eight methods in a row.}
  \label{tab:pertask-final}
  \centering
  \scriptsize
  \input{figures/table_pertask_final}
\end{table}

\begin{table}[p]
  \caption{Per-task AUC on the 56 tasks. Mean over seeds of the eight methods of
  Table~\ref{tab:pooled} and of the group with the highest mean final score per task, which is
  picked by final score and is not a bound on AUC; bold marks the largest value among the eight methods in a row.}
  \label{tab:pertask-auc}
  \centering
  \scriptsize
  \input{figures/table_pertask_auc}
\end{table}

\begin{figure}[p]
  \centering
  \input{figures/curves_playground_locomotion}
  \caption{Per-task learning curves, MuJoCo Playground joystick (4 tasks), as in Figure~\ref{fig:curves-playground_dmc}.}
  \label{fig:curves-playground_locomotion}
\end{figure}
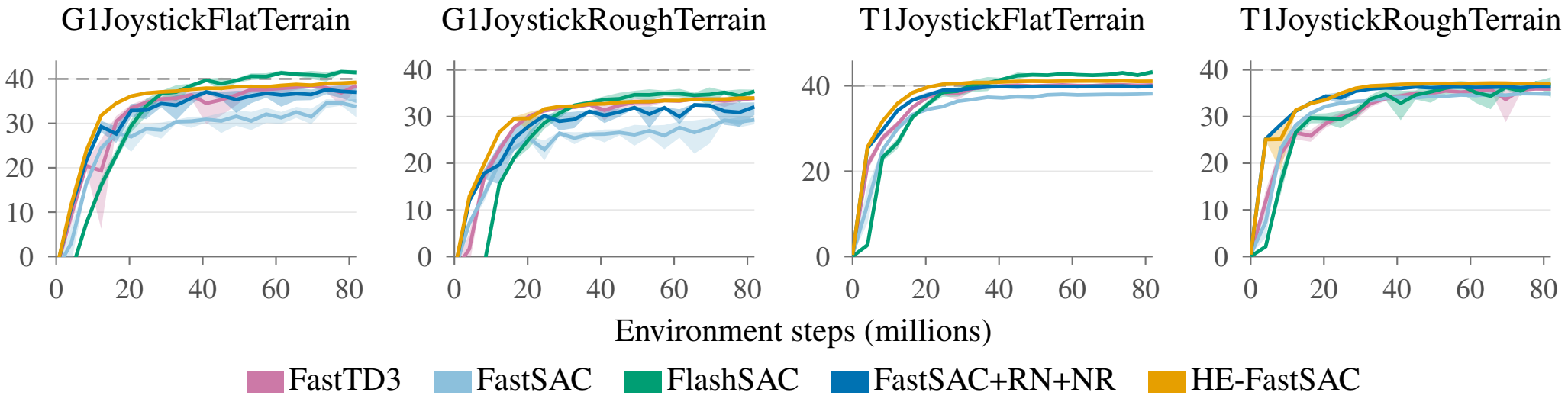
\begin{figure}[p]
  \centering
  \input{figures/curves_isaaclab}
  \caption{Per-task learning curves, IsaacLab (12 tasks), as in Figure~\ref{fig:curves-playground_dmc}.}
  \label{fig:curves-isaaclab}
\end{figure}
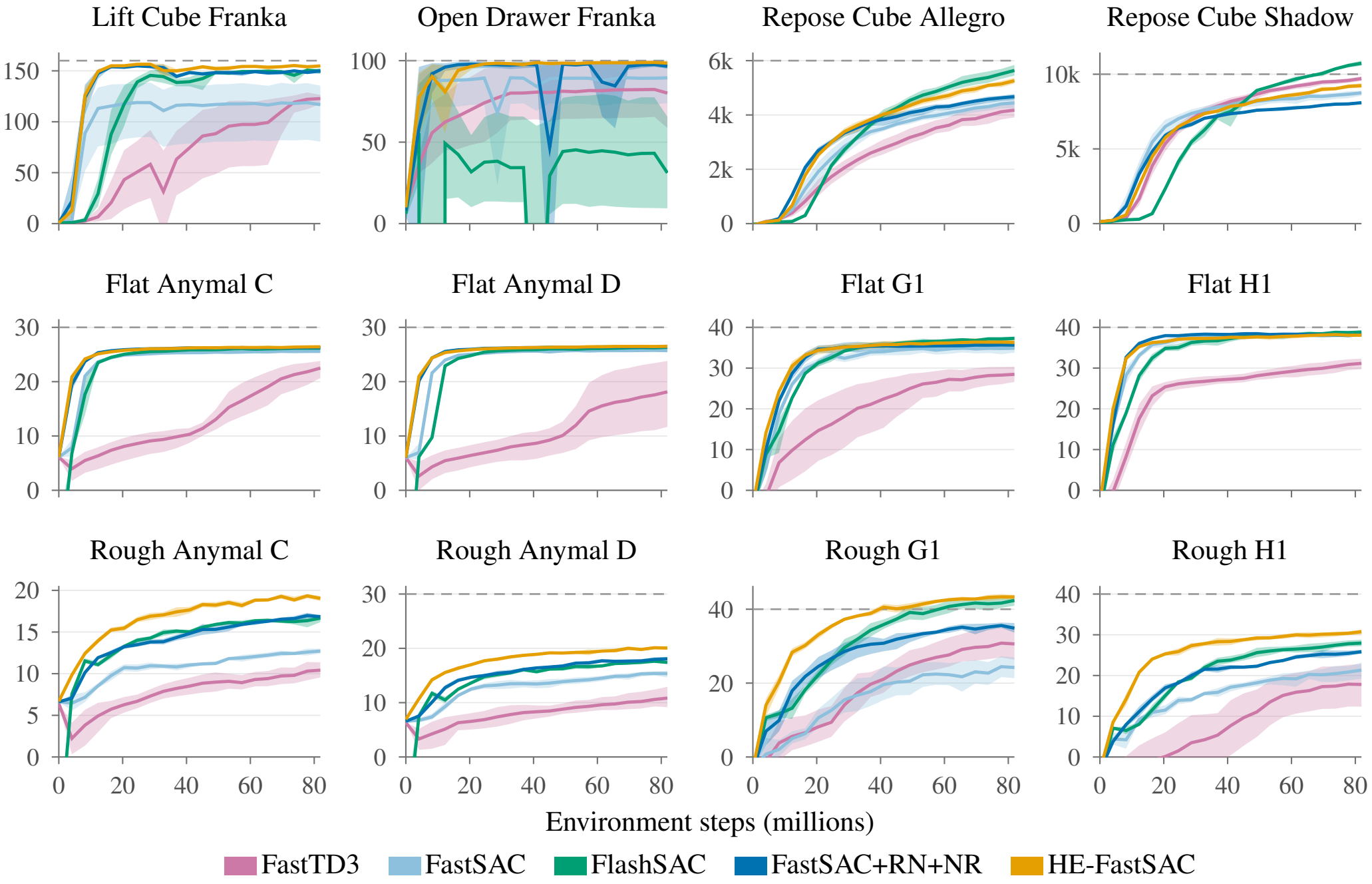
\begin{figure}[p]
  \centering
  \input{figures/curves_humanoid_bench}
  \caption{Per-task learning curves, HumanoidBench (11 tasks), as in Figure~\ref{fig:curves-playground_dmc}.}
  \label{fig:curves-humanoid_bench}
\end{figure}
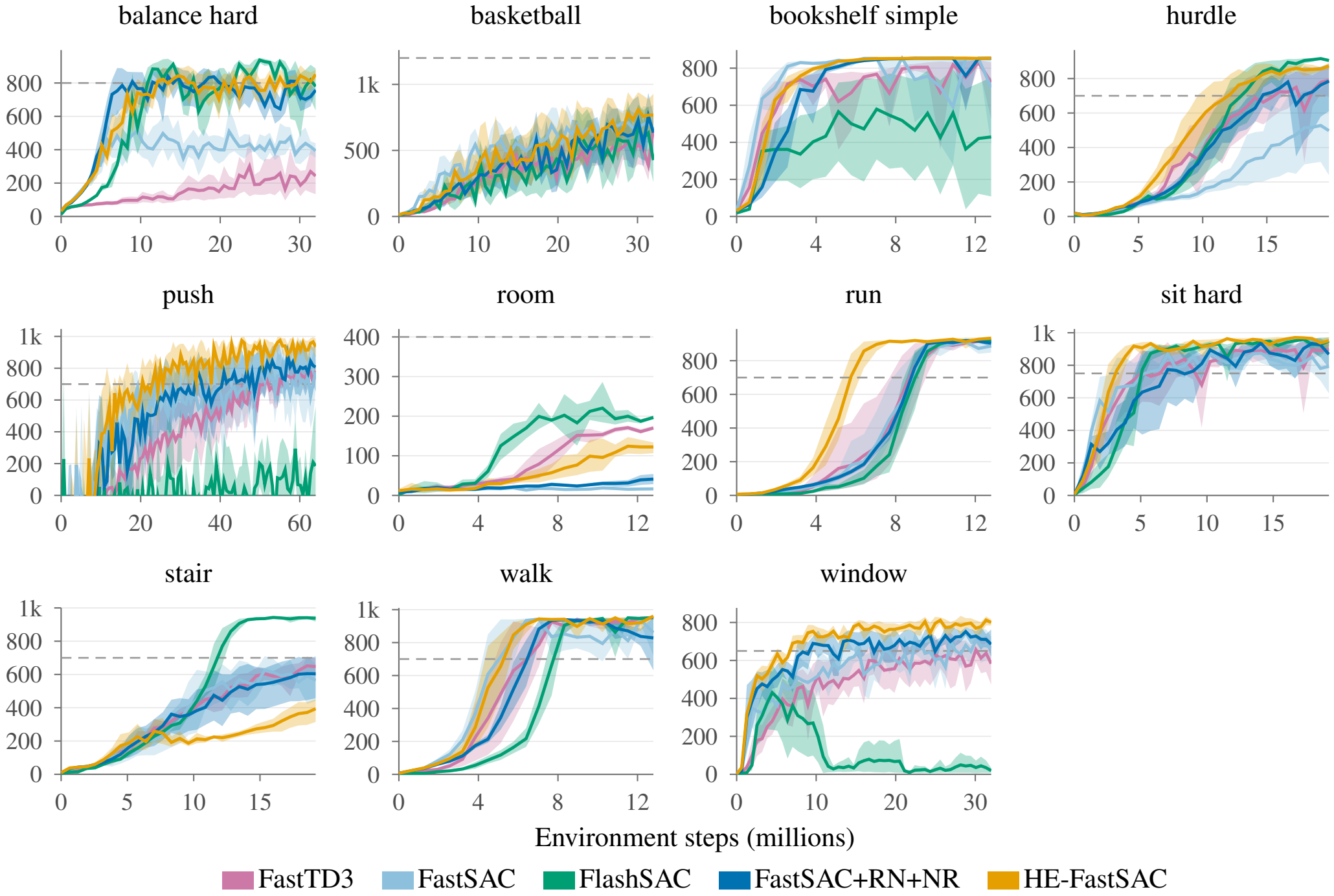
\begin{figure}[p]
  \centering
  \input{figures/curves_maniskill}
  \caption{Per-task learning curves, ManiSkill (4 tasks), as in Figure~\ref{fig:curves-playground_dmc}.}
  \label{fig:curves-maniskill}
\end{figure}
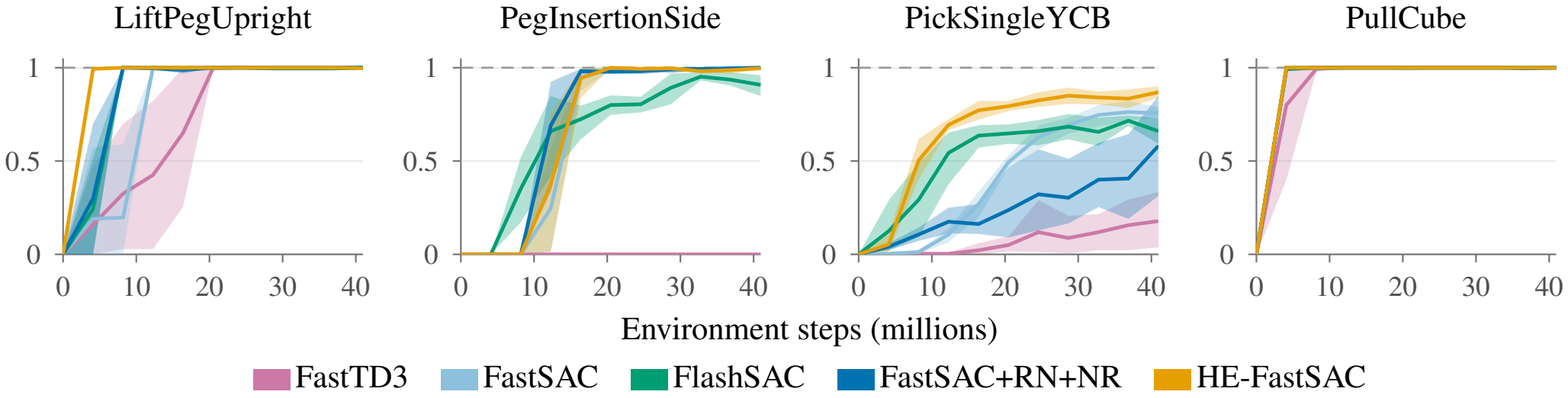

\clearpage
\section{Deploy-group selection}
\label{app:selection}
The rule of Section~\ref{sec:results-selection} deploys the default group at the first three evaluations and, at every later one, the group with the best mean return over the previous three, so that the selection never sees the evaluation it is scored on.
Pooled over the 56 tasks, it adds $0.014$ in mean final score over the default group (Table~\ref{tab:pooled}).
This gain is largest on DMC and absent on HumanoidBench (Figure~\ref{fig:persuite-final}).
Which group is best depends on the suite (Table~\ref{tab:selection}): most often the longest horizon on HumanoidBench, the least exploratory groups on DMC and joystick, and no single group on IsaacLab.

The in-sample bound (best group in Table~\ref{tab:pertask-final}) picks, per task, the group with the highest mean final score over the five seeds and reports it on those same evaluations.
It bounds any rule that deploys one group per task and is not a comparable method.
The rule may switch groups between evaluations and can thus exceed this bound.
Pooled over the 56 tasks, it stays $0.004$ below the bound in mean final score.
The rule's most frequent pick is the group with the highest mean final score on 37 of the 56 tasks (Table~\ref{tab:selection}).
\begin{table}[htb]
  \caption{Deploy-group selection per suite. For each group of the grid, the number of tasks on which it has the highest mean final score (best) and the share of run-evaluations at which the rule of Section~\ref{sec:results-selection} deploys it over the last three evaluations (rule). Groups are labeled by target entropy in units of $|\gA|$ and discount factor; task counts in parentheses. Ties go to the first group listed; on ManiSkill, several groups tie at a success rate of 1.}
  \label{tab:selection}
  \centering
  \scriptsize
  \input{figures/table_selection}
\end{table}

\section{Timing and implementation}
\label{app:timing}

We measure throughput as environment steps per second over all parallel environments (Table~\ref{tab:timing}), on one task per suite at the environment and update counts of the results runs: CartpoleSwingupSparse, G1JoystickFlatTerrain, Flat Anymal C, HumanoidBench run, and PegInsertionSide.
Every run uses one NVIDIA A100-SXM4-40GB GPU with nothing else on the machine, and evaluation, video recording, and checkpointing are off.
We take the median time per iteration over iterations 2500 to 3500 of a 3500-iteration run and report the mean over two or three passes.
Batch sizes are each method's own.
Collection and learning time are reported only for the methods in our implementation, whose timer synchronizes at the boundary between the two phases.
On ManiSkill the cost of a simulation step depends on the policy, so totals are not comparable across methods there, and the ranges in Section~\ref{sec:results-cost} and below leave the suite out.

\begin{table}[htb]
  \caption{Throughput in environment steps per second, and time per iteration in milliseconds spent in collection and learning for the methods in our implementation, on one task per suite and one NVIDIA A100-SXM4-40GB GPU. $^\dagger$On ManiSkill the simulation cost depends on the policy.}
  \label{tab:timing}
  \centering
  \scriptsize
  \input{figures/table_timing}
\end{table}

Most of the overhead of HE-FastSAC over FastSAC+RN+NR lies in the update.
Our implementation of FastSAC follows the reference implementation, Holosoma~\citep{far2025holosoma}, and changes how the computation is executed.
It reaches \heftimingimplratio{} times the throughput of the reference implementation at identical hyperparameters.
The critic heads are evaluated as one batched matrix multiplication over stacked weights instead of one network per head.
The update steps and the action step, which normalizes the observation and samples the action, are compiled with CUDA-graph capture.
Gradient clipping uses foreach operations over parameter lists collected once, so that it is captured together with the update.
The reference implementation's gradient scaler is removed: loss scaling is not needed under bf16, which has the exponent range of fp32, and the scaler's overflow check synchronizes with the host at every optimizer step.
We checked that our implementation reproduces the learning curves of the reference implementation at identical hyperparameters.

\section{Analysis details}
\label{app:sweep}
The analysis tasks are CartpoleSwingupSparse, SwimmerSwimmer6, CheetahRun, and WalkerWalk from DMC, G1JoystickRoughTerrain and T1JoystickFlatTerrain from the joystick suite, Rough G1, Repose Cube Shadow, Rough Anymal C, and Flat Anymal C from IsaacLab, and run and hurdle from HumanoidBench.
The sweep trains FastSAC+RN+NR at every configuration of the same $3 \times 3$ grid of target entropy and discount factor as the population, five seeds per configuration and task; the $(0, 0.99)$ configuration is the baseline of Section~\ref{sec:results}.
A configuration is written as (target entropy in units of $|\gA|$, discount factor).
We pick the best configuration per task in two ways.
The in-sample choice picks by the seed mean on the evaluations it is scored on.
As the best of nine, it is biased upward and is a bound.
The leave-one-seed-out choice picks on four seeds and is scored on the fifth.
The default group matches both in mean final score, and in AUC it matches the in-sample bound (Table~\ref{tab:analysis}).
The groups inside the population come from one HE-FastSAC run per task and seed.
Their gain depends more on the discount factor than on the target entropy (Table~\ref{tab:analysis-groups}).
All methods in Section~\ref{sec:analysis} use five seeds.

The independent networks of Section~\ref{sec:analysis-cmr} have no conditioning input, since each network serves one group.
Each group has its own actor, critic, and temperature and is trained like FastSAC+RN+NR, with the same batch size and number of updates, so this variant has nine times the parameters and update compute of HE-FastSAC.
On the ten tasks outside HumanoidBench, the independent networks tie HE-FastSAC in AUC and trail it slightly in final score, but on the two HumanoidBench tasks their final score falls back to that of FastSAC+RN+NR or below it.
There, the gain in AUC comes mainly from the joint training, since the homogeneous-behavior variant keeps most of it, as it does over all 12 tasks.
The variant with noise scales only (per-environment noise scales in Table~\ref{tab:analysis}) multiplies the policy's pre-tanh standard deviation in the training rollouts by $e^{0.25}$, $1$, or $e^{-1}$, cycling over the environments.
These are the ratios that the target entropies $+0.25|\gA|$, $0$, and $-|\gA|$ imply for a Gaussian policy; the update and the evaluation are unchanged.
This variant also scores below HE-FastSAC with only the three entropy groups (Table~\ref{tab:analysis}).
In the homogeneous-behavior variant, every sampled transition is still relabeled to a random group, the evaluation partitions its environments across the groups, and the default group is deployed.
The relabeling-off variant sets $g'$ to the group that collected each transition instead of drawing it at random, so each group is trained only on the transitions of its own environments, a ninth of the total.
Its default group falls below FastSAC+RN+NR by $0.06$ in mean final score.
This comes from the two HumanoidBench tasks; on the other ten, it stays slightly above FastSAC+RN+NR on average but clearly below HE-FastSAC.
The grids of Section~\ref{sec:analysis-grid} change only the target entropies and discount factors of the groups, and with them the number of groups.
Since the total number of environments is fixed, the number of environments per group changes as well.
The $2 \times 2$ grid is $\bar{\mathcal{H}}_g \in \{0, -1\} \cdot |\gA|$, $\gamma_g \in \{0.97, 0.99\}$, and the $5 \times 5$ grid is $\bar{\mathcal{H}}_g \in \{0.25, 0.125, 0, -0.5, -1\} \cdot |\gA|$, $\gamma_g \in \{0.97, 0.98, 0.99, 0.9925, 0.995\}$, the union of our grid and the grid with halved ranges.
The grids with halved and doubled ranges are $\bar{\mathcal{H}}_g \in \{0.125, 0, -0.5\} \cdot |\gA|$, $\gamma_g \in \{0.98, 0.99, 0.9925\}$ and $\bar{\mathcal{H}}_g \in \{0.5, 0, -2\} \cdot |\gA|$, $\gamma_g \in \{0.95, 0.99, 0.998\}$.
Doubling the distance of 0.995 from 0.99 would give a discount factor of 1, so the doubled range ends at 0.998.
The conditioning is standardized over each grid.
With $K = 25$, each group has five or six of HumanoidBench's 128 environments.
The groups of HE-FlashSAC (Section~\ref{sec:analysis-flashsac}) span FlashSAC's target noise scales of 0.2, 0.15, and 0.1, which correspond to target entropies of about $-0.19|\gA|$, $-0.48|\gA|$, and $-0.88|\gA|$, and the discount factors 0.97, 0.99, and 0.995.
Its deploy group is FlashSAC's default noise scale of 0.15 at discount 0.99, and FlashSAC's configuration is otherwise unchanged.
FlashSAC alone runs at its per-suite settings (Table~\ref{tab:flashsac-config}); on DMC both methods use $n$-step 3.
HE-FlashSAC is above FlashSAC by $0.02$ in mean final score and by about as much in AUC, with the gain coming from DMC, IsaacLab, and HumanoidBench.
On the two joystick tasks, FlashSAC's per-suite discount factor is the smallest of the grid, and there FlashSAC scores higher.

\begin{table}[htb]
  \caption{Pooled results on the 12-task analysis subset (Figures~\ref{fig:analysis}, \ref{fig:mechanism}, and~\ref{fig:grid} and Section~\ref{sec:analysis-flashsac}).
  Mean of the normalized AUC and final score, with confidence intervals in brackets. The in-sample best configuration is selected on the
  evaluations it is scored on and is a bound.}
  \label{tab:analysis}
  \centering
  \scriptsize
  \input{figures/table_analysis}
\end{table}

\begin{figure}[p]
  \centering
  \input{figures/curves_analysis}
  \caption{Per-task learning curves of the variants of Figure~\ref{fig:mechanism}, except noise scales only, on the 12
  analysis tasks, as in Figure~\ref{fig:curves-playground_dmc}.}
  \label{fig:curves-analysis}
\end{figure}
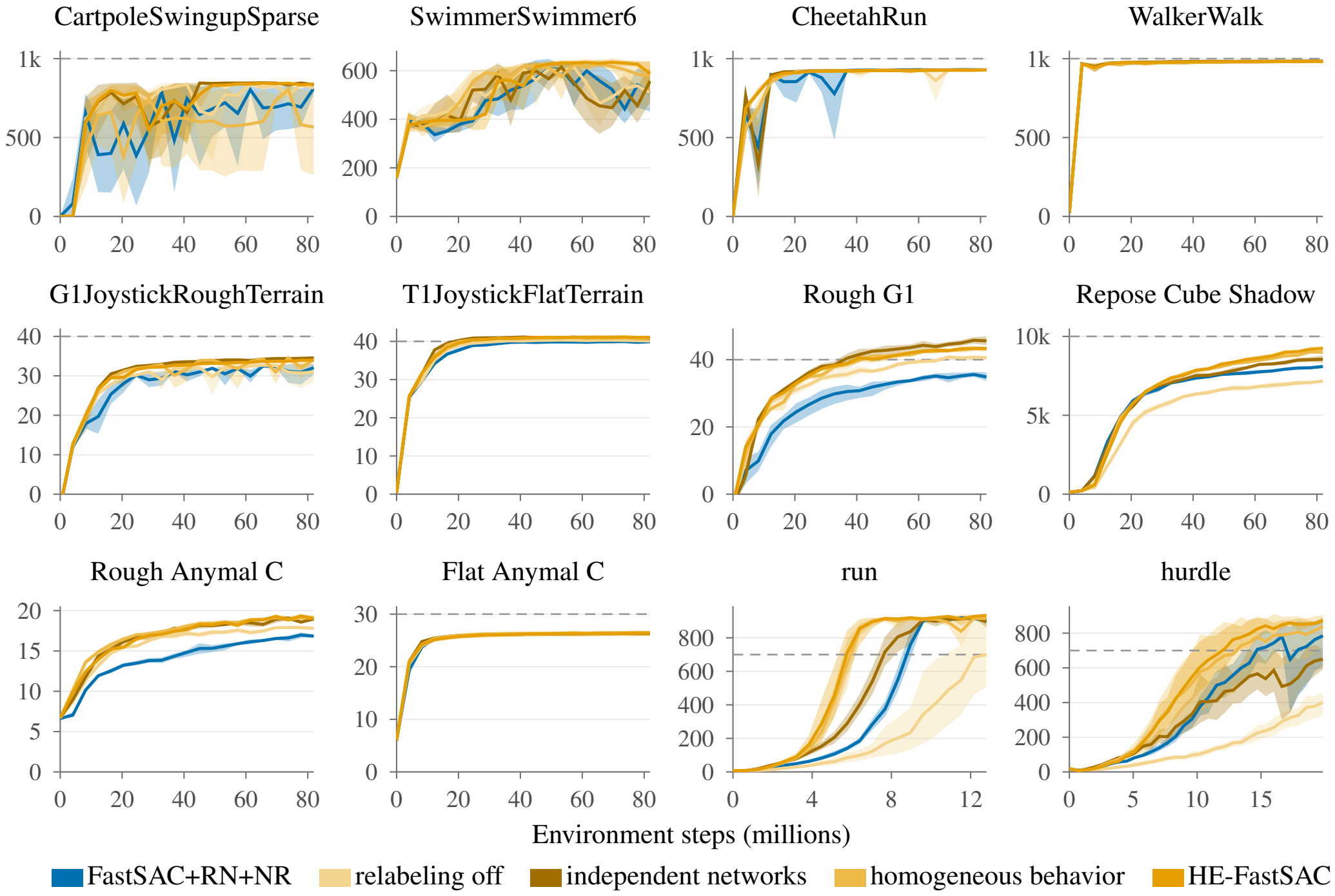

Table~\ref{tab:analysis-groups} lists every configuration alone and every group inside the population, the values behind Figure~\ref{fig:analysis}b to~d.
Table~\ref{tab:analysis-differences} gives the differences that Section~\ref{sec:analysis} rests on, with their intervals and probabilities of improvement.
Figure~\ref{fig:curves-analysis} shows the learning curves of the variants of Section~\ref{sec:analysis-cmr} per task.
\begin{table}[htb]
  \caption{Every configuration alone and every group inside the population on the analysis tasks. Mean final score
  and mean AUC of FastSAC+RN+NR trained alone at the group's target entropy and discount factor,
  of the group inside HE-FastSAC, and their difference, with confidence intervals in brackets; the values behind Figure~\ref{fig:analysis}b to~d. Groups are
  labeled by target entropy in units of $|\gA|$ and discount factor.}
  \label{tab:analysis-groups}
  \centering
  \scriptsize
  \input{figures/table_analysis_groups}
\end{table}
\begin{table}[htb]
  \caption{Differences behind Section~\ref{sec:analysis} on the analysis tasks. Mean difference
  of the first method minus the second with its confidence interval, and the
  probability $P$ that the first method improves on the second.}
  \label{tab:analysis-differences}
  \centering
  \scriptsize
  \input{figures/table_analysis_differences}
\end{table}

\clearpage
\section{Gradient alignment between groups}
\label{app:gradients}
In order to measure whether the training objectives of the groups conflict in the shared networks, we compare the gradients of their critic and actor losses, each computed over the transitions relabeled to that group.
Since a group holds only a ninth of the batch, its gradient is noisy, and a plain cosine between two groups is biased toward zero.
We therefore split the transitions of each group $g$ into two random halves and estimate the cosine between the expected gradients of two groups $g$ and $h$ as
\[
  \rho_{gh} = \frac{\langle \hat{\nabla}_g, \hat{\nabla}_h \rangle}{\sqrt{\langle \hat{\nabla}_g^A, \hat{\nabla}_g^B \rangle \, \langle \hat{\nabla}_h^A, \hat{\nabla}_h^B \rangle}},
\]
where $\hat{\nabla}_g^A$ and $\hat{\nabla}_g^B$ are the gradients over the two halves and $\hat{\nabla}_g$ is the gradient over all transitions of group $g$.
As the two gradients in each inner product come from disjoint transitions, their noise is independent and does not bias the product.
The estimate is 1 when the expected gradients point in the same direction, 0 when they are orthogonal, and negative when they point away from one another, which \citet{yu2020pcgrad} define as conflicting.
We report its mean over all pairs of groups.
Since the optimizer rescales the gradients, we also record for each group whether one optimizer step on the whole batch works against it, i.e., raises its actor loss or moves the critic's predictions away from its targets.
As a reference, we split the batch of FastSAC+RN+NR into nine random parts, whose cosine is 1 since they share one training objective.
We measure HE-FastSAC and the reference on the analysis tasks, and the grid with doubled ranges of Section~\ref{sec:analysis-grid}, as more diverse training objectives make conflicts more likely.

The gradients of the groups of HE-FastSAC point in partly different directions, in the critic more than in the actor (Table~\ref{tab:interference}).
In the critic, the alignment follows the discount factor, with a mean $\rho_{gh}$ of \hefgisamegammacritic{} for pairs with the same discount factor and \hefgifargammacritic{} for the pairs with the shortest and the longest horizon.
Nevertheless, no pair of groups conflicts, as $\rho_{gh}$ is positive on average for every pair.
An optimizer step works against a group slightly more often than in the reference, in which only mini-batch noise can cause it.
With doubled ranges, the gradients align less, while every pair remains aligned on average and a step works against a group about as often as on our grid.
We interpret these results as follows.
The training objectives of the groups differ enough to point their gradients in partly different directions, but not enough for an update to systematically work against any of them, even with doubled ranges.
This agrees with Section~\ref{sec:analysis-cmr}, where giving each group its own actor and critic does not improve on sharing them.
\begin{table}[htb]
  \caption{Gradient alignment between groups on the analysis tasks. The gradients of the groups
  of HE-FastSAC point in partly different directions, yet an optimizer step works against a group
  only slightly more often than in the reference. Mean cosine $\rho_{gh}$ over all pairs of groups,
  and the share of measurements in which one optimizer step works against a group, with
  confidence intervals in brackets.}
  \label{tab:interference}
  \centering
  \scriptsize
  \input{figures/table_interference}
\end{table}

\section{Uncorrected $n$-step returns}
\label{app:nstep}
We train HE-FastSAC and FastSAC+RN+NR with 1-step returns on the analysis tasks, in order to test whether the gain of HE-FastSAC depends on the uncorrected $n$-step return.
A 1-step target needs no correction, since its next action is drawn from the policy of the group that the transition is relabeled to, whichever policy collected the transition.
Both methods perform worse with 1-step returns, while the gain of HE-FastSAC over FastSAC+RN+NR is at least as large as with 3-step returns (Table~\ref{tab:nstep}).
The gain does not rely on the uncorrected return.

We measure the bias of the uncorrected return directly by comparing it with the Retrace target~\citep{munos2016retrace}, which corrects the return with truncated importance weights.
As our critic is categorical, we use the distributional Retrace target of Reactor~\citep{gruslys2018reactor}.
On the analysis tasks, both methods train on the uncorrected return as in all other experiments, and at every update also compute the Retrace target on the same batch without training on it.
We report the mean difference between the expected values of the two targets, relative to the standard deviation of the uncorrected one across transitions.
The uncorrected target is lower than the Retrace target by \hefnsbiasours\% of this standard deviation for HE-FastSAC and by \hefnsbiasrnnr\% for FastSAC+RN+NR.
For HE-FastSAC, the difference is about as large for transitions collected by another group as for those collected by the group they are relabeled to (\hefnsbiasourscross\% and \hefnsbiasoursown\%).
Relabeling thus adds no bias beyond the one the uncorrected return already has on a group's own transitions, which are also off-policy since an earlier version of its policy collected them.
\begin{table}[htb]
  \caption{Uncorrected 3-step against 1-step returns on the analysis tasks. Both methods
  perform worse with 1-step returns, while the gain of HE-FastSAC is at least as large.
  Mean AUC and mean final score, and the gain of HE-FastSAC over FastSAC+RN+NR, with
  confidence intervals in brackets.}
  \label{tab:nstep}
  \centering
  \scriptsize
  \input{figures/table_nstep}
\end{table}

%% file: figures/sensitivity_macros.tex
\newcommand{\heffloorpoints}{1323}
\newcommand{\hefevalpoints}{60165}
\newcommand{\heffloorpct}{2.2}

%% file: figures/interference_macros.tex
\newcommand{\hefgisamegammacritic}{0.70}
\newcommand{\hefgifargammacritic}{0.14}

%% file: figures/nstep_macros.tex
\newcommand{\hefnsbiasours}{1.2}
\newcommand{\hefnsbiasrnnr}{0.8}
\newcommand{\hefnsbiasoursown}{1.3}
\newcommand{\hefnsbiasourscross}{1.2}

%% file: figures/table_envs.tex
\begin{tabular}{@{}llrrcc@{}}
\toprule
Suite & Task & Normalizer & Budget (M steps) & \multicolumn{2}{c}{Critic support $\pm$} \\
\cmidrule(lr){5-6}
 & & & & FastSAC & FastTD3 \\
\midrule
DMC & all 25 tasks & 1000 & 81.92 & 150 & 150 \\
\addlinespace[3pt]
Joystick & G1JoystickFlatTerrain & 40 & 81.92 & 20 & 10 \\
 & G1JoystickRoughTerrain & 40 & 81.92 & 20 & 10 \\
 & T1JoystickFlatTerrain & 40 & 81.92 & 20 & 10 \\
 & T1JoystickRoughTerrain & 40 & 81.92 & 20 & 10 \\
\addlinespace[3pt]
IsaacLab & Lift Cube Franka & 160 & 81.92 & 50 & 50 \\
 & Open Drawer Franka & 100 & 81.92 & 50 & 50 \\
 & Repose Cube Allegro & 6000 & 81.92 & 500 & 500 \\
 & Repose Cube Shadow & 10000 & 81.92 & 500 & 500 \\
 & Flat Anymal C & 30 & 81.92 & 10 & 10 \\
 & Flat Anymal D & 30 & 81.92 & 10 & 10 \\
 & Flat G1 & 40 & 81.92 & 10 & 10 \\
 & Flat H1 & 40 & 81.92 & 10 & 10 \\
 & Rough Anymal C & 30 & 81.92 & 10 & 10 \\
 & Rough Anymal D & 30 & 81.92 & 10 & 10 \\
 & Rough G1 & 40 & 81.92 & 10 & 10 \\
 & Rough H1 & 40 & 81.92 & 10 & 10 \\
\addlinespace[3pt]
HumanoidBench & balance hard & 800 & 32.00 & 250 & 250 \\
 & basketball & 1200 & 32.00 & 2000 & 2000 \\
 & bookshelf simple & 2000 & 12.80 & 250 & 250 \\
 & hurdle & 700 & 19.84 & 250 & 250 \\
 & push & 700 & 64.00 & 500 & 1000 \\
 & room & 400 & 12.80 & 250 & 250 \\
 & run & 700 & 12.80 & 250 & 250 \\
 & sit hard & 750 & 19.20 & 250 & 250 \\
 & stair & 700 & 19.20 & 250 & 250 \\
 & walk & 700 & 12.80 & 250 & 250 \\
 & window & 650 & 32.00 & 250 & 250 \\
\addlinespace[3pt]
ManiSkill & LiftPegUpright & 1 & 40.96 & 100 & 100 \\
 & PegInsertionSide & 1 & 40.96 & 100 & 100 \\
 & PickSingleYCB & 1 & 40.96 & 100 & 100 \\
 & PullCube & 1 & 40.96 & 100 & 100 \\
\bottomrule
\end{tabular}

%% file: figures/table_pooled.tex
\begin{tabular}{@{}lcccc@{}}
\toprule
 & \multicolumn{2}{c}{AUC} & \multicolumn{2}{c}{Final score} \\
\cmidrule(lr){2-3} \cmidrule(lr){4-5}
Method & Mean & IQM & Mean & IQM \\
\midrule
FastTD3 & 0.541 {\scriptsize[0.530, 0.553]} & 0.563 {\scriptsize[0.545, 0.581]} & 0.700 {\scriptsize[0.688, 0.711]} & 0.778 {\scriptsize[0.762, 0.793]} \\
FlashSAC & 0.638 {\scriptsize[0.629, 0.646]} & 0.685 {\scriptsize[0.678, 0.694]} & 0.811 {\scriptsize[0.797, 0.825]} & 0.892 {\scriptsize[0.879, 0.903]} \\
\addlinespace[2pt]
FastSAC & 0.642 {\scriptsize[0.632, 0.652]} & 0.675 {\scriptsize[0.661, 0.688]} & 0.778 {\scriptsize[0.764, 0.791]} & 0.839 {\scriptsize[0.824, 0.854]} \\
\quad +RN & 0.650 {\scriptsize[0.642, 0.658]} & 0.699 {\scriptsize[0.690, 0.709]} & 0.770 {\scriptsize[0.758, 0.783]} & 0.835 {\scriptsize[0.820, 0.849]} \\
\quad +RN+NR & 0.711 {\scriptsize[0.705, 0.717]} & 0.762 {\scriptsize[0.755, 0.769]} & 0.837 {\scriptsize[0.827, 0.846]} & 0.897 {\scriptsize[0.890, 0.903]} \\
\quad +entropy groups ($K{=}3$) & 0.740 {\scriptsize[0.734, 0.745]} & 0.786 {\scriptsize[0.779, 0.792]} & 0.875 {\scriptsize[0.868, 0.882]} & 0.920 {\scriptsize[0.915, 0.924]} \\
\quad +discount groups ($K{=}9$): HE-FastSAC & 0.758 {\scriptsize[0.754, 0.763]} & 0.816 {\scriptsize[0.810, 0.822]} & 0.887 {\scriptsize[0.882, 0.892]} & 0.928 {\scriptsize[0.926, 0.931]} \\
\quad +deploy-group selection & \textbf{0.772} {\scriptsize[0.767, 0.776]} & \textbf{0.825} {\scriptsize[0.820, 0.830]} & \textbf{0.901} {\scriptsize[0.896, 0.905]} & \textbf{0.937} {\scriptsize[0.934, 0.939]} \\
\bottomrule
\end{tabular}

%% file: figures/table_sensitivity.tex
\begin{tabular}{@{}lccc@{}}
\toprule
Method & Pooled (Table~\ref{tab:pooled}) & Suite-balanced & No floor at zero \\
\midrule
\multicolumn{4}{@{}l}{\textbf{Mean AUC}} \\
FastTD3 & 0.541 {\scriptsize[0.530, 0.553]} & 0.553 {\scriptsize[0.542, 0.564]} & 0.539 {\scriptsize[0.528, 0.551]} \\
FlashSAC & 0.638 {\scriptsize[0.629, 0.646]} & 0.666 {\scriptsize[0.659, 0.673]} & 0.534 {\scriptsize[0.336, 0.639]} \\
FastSAC & 0.642 {\scriptsize[0.632, 0.652]} & 0.654 {\scriptsize[0.646, 0.663]} & 0.640 {\scriptsize[0.630, 0.651]} \\
\quad +RN & 0.650 {\scriptsize[0.642, 0.658]} & 0.655 {\scriptsize[0.648, 0.663]} & 0.649 {\scriptsize[0.641, 0.657]} \\
\quad +RN+NR & 0.711 {\scriptsize[0.705, 0.717]} & 0.713 {\scriptsize[0.705, 0.721]} & 0.709 {\scriptsize[0.703, 0.716]} \\
\quad +entropy groups ($K{=}3$) & 0.740 {\scriptsize[0.734, 0.745]} & 0.745 {\scriptsize[0.739, 0.750]} & 0.738 {\scriptsize[0.732, 0.744]} \\
\quad +discount groups ($K{=}9$): HE-FastSAC & 0.758 {\scriptsize[0.754, 0.763]} & 0.775 {\scriptsize[0.771, 0.780]} & 0.757 {\scriptsize[0.752, 0.762]} \\
\quad +deploy-group selection & 0.772 {\scriptsize[0.767, 0.776]} & 0.783 {\scriptsize[0.779, 0.788]} & 0.770 {\scriptsize[0.765, 0.775]} \\
\addlinespace[4pt]
\multicolumn{4}{@{}l}{\textbf{Mean final score}} \\
FastTD3 & 0.700 {\scriptsize[0.688, 0.711]} & 0.723 {\scriptsize[0.713, 0.733]} & 0.700 {\scriptsize[0.688, 0.711]} \\
FlashSAC & 0.811 {\scriptsize[0.797, 0.825]} & 0.856 {\scriptsize[0.846, 0.865]} & 0.810 {\scriptsize[0.796, 0.824]} \\
FastSAC & 0.778 {\scriptsize[0.764, 0.791]} & 0.814 {\scriptsize[0.804, 0.825]} & 0.778 {\scriptsize[0.764, 0.791]} \\
\quad +RN & 0.770 {\scriptsize[0.758, 0.783]} & 0.788 {\scriptsize[0.778, 0.797]} & 0.770 {\scriptsize[0.758, 0.782]} \\
\quad +RN+NR & 0.837 {\scriptsize[0.827, 0.846]} & 0.857 {\scriptsize[0.844, 0.870]} & 0.837 {\scriptsize[0.827, 0.846]} \\
\quad +entropy groups ($K{=}3$) & 0.875 {\scriptsize[0.868, 0.882]} & 0.905 {\scriptsize[0.900, 0.909]} & 0.875 {\scriptsize[0.868, 0.882]} \\
\quad +discount groups ($K{=}9$): HE-FastSAC & 0.887 {\scriptsize[0.882, 0.892]} & 0.917 {\scriptsize[0.913, 0.921]} & 0.887 {\scriptsize[0.882, 0.892]} \\
\quad +deploy-group selection & 0.901 {\scriptsize[0.896, 0.905]} & 0.927 {\scriptsize[0.923, 0.930]} & 0.901 {\scriptsize[0.896, 0.905]} \\
\bottomrule
\end{tabular}

%% file: figures/persuite_final.tex
\newcommand{\hefpsmainbars}[1]{%
  \hefbar[fasttd3]{#1}{0}%
  \hefbar[fastsac]{#1}{1}%
  \hefbar[flashsac]{#1}{2}%
  \hefbar[ours]{#1}{3}%
  \hefbarlabels{#1}%
  \hefbarna{#1}}
\newcommand{\hefpsladderbars}[1]{%
  \hefbar[fastsac]{#1}{0}%
  \hefbar[fastsacrn]{#1}{1}%
  \hefbar[rnnr]{#1}{2}%
  \hefbar[oursk3]{#1}{3}%
  \hefbar[ours]{#1}{4}%
  \hefbar[selection]{#1}{5}%
  \hefbarna{#1}}
\pgfplotsset{
  hef ps main/.style={hef bars, title style={align=center}, width=2.2cm, height=2.3cm,
    xmin=0.4, xmax=4.6, ymax=1.2, ytick={0,0.5,1}, title style={yshift=-3pt}},
  hef ps ladder/.style={hef bars, width=2.2cm, height=2.3cm,
    xmin=0.4, xmax=6.6, ymax=1.2, ytick={0,0.5,1}},
}
\begin{tikzpicture}
  \begin{groupplot}[group style={group name=ps, group size=5 by 3, horizontal sep=0.3cm,
      vertical sep=0.6cm, yticklabels at=edge left}]
    \nextgroupplot[hef ps main, title={DMC\\(25 tasks)}, ylabel={Mean AUC}]
      \hefpsmainbars{figures/data/headline_playground_dmc_auc_mean.csv}
    \nextgroupplot[hef ps main, title={Joystick\\(4 tasks)}]
      \hefpsmainbars{figures/data/headline_playground_locomotion_auc_mean.csv}
    \nextgroupplot[hef ps main, title={IsaacLab\\(12 tasks)}]
      \hefpsmainbars{figures/data/headline_isaaclab_auc_mean.csv}
    \nextgroupplot[hef ps main, title={HumanoidBench\\(11 tasks)}]
      \hefpsmainbars{figures/data/headline_humanoid_bench_auc_mean.csv}
    \nextgroupplot[hef ps main, title={ManiSkill\\(4 tasks)}]
      \hefpsmainbars{figures/data/headline_maniskill_auc_mean.csv}
    \nextgroupplot[hef ps ladder, ylabel={Mean final score}]
      \hefpsladderbars{figures/data/ladder_playground_dmc_final_mean.csv}
    \nextgroupplot[hef ps ladder]
      \hefpsladderbars{figures/data/ladder_playground_locomotion_final_mean.csv}
    \nextgroupplot[hef ps ladder]
      \hefpsladderbars{figures/data/ladder_isaaclab_final_mean.csv}
    \nextgroupplot[hef ps ladder]
      \hefpsladderbars{figures/data/ladder_humanoid_bench_final_mean.csv}
    \nextgroupplot[hef ps ladder]
      \hefpsladderbars{figures/data/ladder_maniskill_final_mean.csv}
    \nextgroupplot[hef ps ladder, ylabel={Mean AUC}]
      \hefpsladderbars{figures/data/ladder_playground_dmc_auc_mean.csv}
    \nextgroupplot[hef ps ladder]
      \hefpsladderbars{figures/data/ladder_playground_locomotion_auc_mean.csv}
    \nextgroupplot[hef ps ladder]
      \hefpsladderbars{figures/data/ladder_isaaclab_auc_mean.csv}
    \nextgroupplot[hef ps ladder]
      \hefpsladderbars{figures/data/ladder_humanoid_bench_auc_mean.csv}
    \nextgroupplot[hef ps ladder]
      \hefpsladderbars{figures/data/ladder_maniskill_auc_mean.csv}
  \end{groupplot}
  \node[hef legend, align=center] at ($(ps c1r3.south west)!0.5!(ps c5r3.south east) + (0,-0.3cm)$) {%
    \heflegend{fasttd3}{FastTD3}\quad
    \heflegend{fastsac}{FastSAC}\quad
    \heflegend{fastsacrn}{+RN}\quad
    \heflegend{rnnr}{+RN+NR}\\
    \heflegend{flashsac}{FlashSAC}\quad
    \heflegend{oursk3}{HE-FastSAC, $K{=}3$}\quad
    \heflegend{ours}{HE-FastSAC}\quad
    \heflegend{selection}{+selection}};
\end{tikzpicture}%

%% file: figures/table_pertask_final.tex
\setlength{\tabcolsep}{3pt}
\begin{tabular}{@{}lccccccccc@{}}
\toprule
Task & FastTD3 & FlashSAC & \multicolumn{6}{c}{Ladder of Table~\ref{tab:pooled}} & Best group \\
\cmidrule(lr){4-9}
 & & & FastSAC & +RN & +RN+NR & +$K{=}3$ & HE-FastSAC & +selection & (bound) \\
\midrule
\multicolumn{10}{@{}l}{\textit{DMC}} \\
\quad AcrobotSwingup & 0.14 & 0.35 & 0.34 & 0.34 & 0.40 & 0.41 & 0.40 & \textbf{0.55} & 0.55 \\
\quad AcrobotSwingupSparse & 0.06 & 0.14 & 0.17 & 0.17 & 0.21 & 0.22 & 0.30 & \textbf{0.38} & 0.38 \\
\quad BallInCup & 0.00 & 0.84 & 0.44 & 0.40 & 0.72 & 0.77 & 0.89 & \textbf{0.90} & 0.91 \\
\quad CartpoleBalance & \textbf{1.00} & \textbf{1.00} & \textbf{1.00} & \textbf{1.00} & \textbf{1.00} & \textbf{1.00} & \textbf{1.00} & \textbf{1.00} & 1.00 \\
\quad CartpoleBalanceSparse & 0.99 & \textbf{1.00} & 0.91 & 0.87 & 0.96 & \textbf{1.00} & \textbf{1.00} & 0.97 & 1.00 \\
\quad CartpoleSwingup & 0.86 & \textbf{0.87} & \textbf{0.87} & \textbf{0.87} & \textbf{0.87} & \textbf{0.87} & \textbf{0.87} & \textbf{0.87} & 0.87 \\
\quad CartpoleSwingupSparse & 0.14 & 0.71 & 0.43 & 0.57 & 0.74 & 0.76 & \textbf{0.84} & 0.77 & 0.84 \\
\quad CheetahRun & 0.89 & 0.90 & 0.90 & 0.88 & \textbf{0.93} & \textbf{0.93} & \textbf{0.93} & \textbf{0.93} & 0.93 \\
\quad FingerSpin & 0.80 & 0.91 & 0.74 & 0.73 & 0.78 & 0.87 & 0.89 & \textbf{0.98} & 0.98 \\
\quad FingerTurnEasy & \textbf{0.98} & 0.97 & 0.97 & 0.97 & 0.97 & 0.97 & 0.97 & 0.97 & 0.97 \\
\quad FingerTurnHard & \textbf{0.98} & 0.95 & 0.97 & 0.96 & 0.96 & 0.97 & 0.96 & 0.96 & 0.96 \\
\quad FishSwim & 0.26 & 0.47 & 0.56 & 0.56 & 0.56 & 0.57 & 0.58 & \textbf{0.71} & 0.71 \\
\quad HopperHop & 0.01 & 0.44 & 0.36 & 0.35 & \textbf{0.47} & \textbf{0.47} & 0.39 & \textbf{0.47} & 0.47 \\
\quad HopperStand & 0.65 & 0.95 & 0.93 & 0.94 & 0.95 & 0.95 & \textbf{0.96} & \textbf{0.96} & 0.96 \\
\quad HumanoidRun & 0.16 & 0.37 & 0.56 & 0.63 & 0.70 & 0.75 & 0.80 & \textbf{0.83} & 0.83 \\
\quad HumanoidStand & 0.83 & 0.56 & 0.94 & 0.67 & 0.98 & \textbf{1.00} & \textbf{1.00} & \textbf{1.00} & 1.00 \\
\quad HumanoidWalk & 0.46 & 0.59 & 0.77 & 0.97 & \textbf{0.99} & 0.89 & \textbf{0.99} & \textbf{0.99} & 0.99 \\
\quad PendulumSwingup & 0.53 & 0.81 & 0.83 & 0.81 & 0.82 & 0.83 & 0.83 & \textbf{0.84} & 0.84 \\
\quad PointMass & \textbf{0.90} & \textbf{0.90} & \textbf{0.90} & \textbf{0.90} & \textbf{0.90} & \textbf{0.90} & \textbf{0.90} & \textbf{0.90} & 0.90 \\
\quad ReacherEasy & 0.98 & 0.98 & 0.98 & 0.98 & \textbf{0.99} & 0.98 & \textbf{0.99} & \textbf{0.99} & 0.99 \\
\quad ReacherHard & \textbf{0.98} & 0.95 & \textbf{0.98} & \textbf{0.98} & \textbf{0.98} & \textbf{0.98} & \textbf{0.98} & \textbf{0.98} & 0.98 \\
\quad SwimmerSwimmer6 & 0.58 & 0.51 & 0.53 & 0.48 & 0.50 & 0.52 & 0.62 & \textbf{0.67} & 0.66 \\
\quad WalkerRun & 0.90 & \textbf{0.91} & 0.83 & 0.83 & 0.82 & 0.86 & 0.83 & 0.89 & 0.89 \\
\quad WalkerStand & \textbf{0.99} & \textbf{0.99} & \textbf{0.99} & \textbf{0.99} & \textbf{0.99} & \textbf{0.99} & \textbf{0.99} & \textbf{0.99} & 0.99 \\
\quad WalkerWalk & \textbf{0.98} & \textbf{0.98} & \textbf{0.98} & \textbf{0.98} & \textbf{0.98} & \textbf{0.98} & \textbf{0.98} & \textbf{0.98} & 0.98 \\
\multicolumn{10}{@{}l}{\textit{Joystick}} \\
\quad G1JoystickFlatTerrain & 0.94 & \textbf{1.03} & 0.86 & 0.87 & 0.93 & 0.92 & 0.98 & 0.98 & 0.98 \\
\quad G1JoystickRoughTerrain & 0.84 & \textbf{0.87} & 0.73 & 0.74 & 0.78 & 0.80 & 0.85 & 0.85 & 0.85 \\
\quad T1JoystickFlatTerrain & 1.00 & \textbf{1.07} & 0.95 & 0.98 & 1.00 & 0.97 & 1.03 & 1.04 & 1.04 \\
\quad T1JoystickRoughTerrain & 0.90 & 0.91 & 0.87 & 0.90 & 0.91 & 0.90 & 0.93 & \textbf{0.94} & 0.94 \\
\multicolumn{10}{@{}l}{\textit{IsaacLab}} \\
\quad Lift Cube Franka & 0.76 & 0.93 & 0.74 & 0.90 & 0.93 & 0.94 & \textbf{0.97} & \textbf{0.97} & 0.98 \\
\quad Open Drawer Franka & 0.82 & 0.39 & 0.89 & 0.88 & 0.97 & 0.97 & \textbf{0.99} & \textbf{0.99} & 0.99 \\
\quad Repose Cube Allegro & 0.68 & \textbf{0.92} & 0.73 & 0.67 & 0.77 & 0.75 & 0.86 & 0.86 & 0.86 \\
\quad Repose Cube Shadow & 0.96 & \textbf{1.06} & 0.87 & 0.79 & 0.80 & 0.83 & 0.92 & 0.95 & 0.95 \\
\quad Flat Anymal C & 0.73 & 0.87 & 0.85 & 0.86 & \textbf{0.88} & 0.87 & \textbf{0.88} & \textbf{0.88} & 0.88 \\
\quad Flat Anymal D & 0.59 & \textbf{0.88} & 0.86 & 0.87 & \textbf{0.88} & \textbf{0.88} & \textbf{0.88} & \textbf{0.88} & 0.88 \\
\quad Flat G1 & 0.71 & \textbf{0.93} & 0.87 & 0.86 & 0.89 & 0.88 & 0.91 & 0.91 & 0.91 \\
\quad Flat H1 & 0.77 & \textbf{0.97} & 0.95 & 0.95 & 0.95 & 0.94 & 0.95 & 0.96 & 0.96 \\
\quad Rough Anymal C & 0.34 & 0.55 & 0.42 & 0.44 & 0.56 & 0.60 & \textbf{0.64} & \textbf{0.64} & 0.64 \\
\quad Rough Anymal D & 0.35 & 0.58 & 0.51 & 0.48 & 0.60 & 0.63 & 0.67 & \textbf{0.68} & 0.68 \\
\quad Rough G1 & 0.76 & 1.05 & 0.59 & 0.66 & 0.88 & 1.01 & 1.08 & \textbf{1.09} & 1.09 \\
\quad Rough H1 & 0.44 & 0.69 & 0.52 & 0.51 & 0.64 & 0.71 & \textbf{0.76} & \textbf{0.76} & 0.76 \\
\multicolumn{10}{@{}l}{\textit{HumanoidBench}} \\
\quad balance hard & 0.30 & 0.99 & 0.52 & 0.57 & 0.91 & \textbf{1.05} & 1.04 & 1.01 & 1.04 \\
\quad basketball & 0.43 & 0.46 & 0.57 & 0.38 & 0.54 & \textbf{0.75} & 0.64 & 0.65 & 0.65 \\
\quad bookshelf simple & 0.38 & 0.20 & 0.40 & \textbf{0.43} & 0.41 & \textbf{0.43} & \textbf{0.43} & \textbf{0.43} & 0.43 \\
\quad hurdle & 1.09 & \textbf{1.30} & 0.73 & 0.89 & 1.08 & 1.14 & 1.23 & 1.26 & 1.26 \\
\quad push & 1.08 & 0.32 & 1.00 & 1.16 & 1.18 & 1.34 & \textbf{1.36} & 1.32 & 1.37 \\
\quad room & 0.42 & \textbf{0.49} & 0.04 & 0.06 & 0.09 & 0.27 & 0.31 & 0.31 & 0.31 \\
\quad run & 1.30 & 1.31 & 1.27 & 1.22 & 1.30 & 1.31 & 1.32 & \textbf{1.33} & 1.33 \\
\quad sit hard & 1.19 & 1.25 & 1.08 & 1.07 & 1.21 & \textbf{1.27} & \textbf{1.27} & 1.26 & 1.28 \\
\quad stair & 0.92 & \textbf{1.34} & 0.81 & 0.75 & 0.86 & 1.05 & 0.54 & 0.55 & 0.55 \\
\quad walk & 1.34 & \textbf{1.36} & 1.24 & 1.28 & 1.21 & 1.31 & 1.33 & \textbf{1.36} & 1.36 \\
\quad window & 0.94 & 0.05 & 1.04 & 1.08 & 1.08 & 1.18 & \textbf{1.23} & 1.21 & 1.23 \\
\multicolumn{10}{@{}l}{\textit{ManiSkill}} \\
\quad LiftPegUpright & \textbf{1.00} & \textbf{1.00} & \textbf{1.00} & \textbf{1.00} & \textbf{1.00} & \textbf{1.00} & \textbf{1.00} & \textbf{1.00} & 1.00 \\
\quad PegInsertionSide & 0.00 & 0.93 & 0.99 & 0.99 & \textbf{1.00} & 0.99 & 0.99 & 0.99 & 1.00 \\
\quad PickSingleYCB & 0.15 & 0.68 & 0.76 & 0.07 & 0.46 & 0.87 & 0.85 & \textbf{0.89} & 0.89 \\
\quad PullCube & \textbf{1.00} & \textbf{1.00} & \textbf{1.00} & \textbf{1.00} & \textbf{1.00} & \textbf{1.00} & \textbf{1.00} & \textbf{1.00} & 1.00 \\
\bottomrule
\end{tabular}

%% file: figures/table_pertask_auc.tex
\setlength{\tabcolsep}{3pt}
\begin{tabular}{@{}lccccccccc@{}}
\toprule
Task & FastTD3 & FlashSAC & \multicolumn{6}{c}{Ladder of Table~\ref{tab:pooled}} & Best group \\
\cmidrule(lr){4-9}
 & & & FastSAC & +RN & +RN+NR & +$K{=}3$ & HE-FastSAC & +selection & (by final score) \\
\midrule
\multicolumn{10}{@{}l}{\textit{DMC}} \\
\quad AcrobotSwingup & 0.10 & 0.28 & 0.29 & 0.29 & 0.32 & 0.33 & 0.32 & \textbf{0.43} & 0.43 \\
\quad AcrobotSwingupSparse & 0.03 & 0.07 & 0.11 & 0.08 & 0.14 & 0.14 & 0.17 & \textbf{0.22} & 0.22 \\
\quad BallInCup & 0.00 & 0.80 & 0.23 & 0.26 & 0.71 & 0.73 & 0.81 & \textbf{0.85} & 0.69 \\
\quad CartpoleBalance & 0.96 & 0.98 & 0.98 & 0.98 & \textbf{0.99} & \textbf{0.99} & \textbf{0.99} & \textbf{0.99} & 0.99 \\
\quad CartpoleBalanceSparse & \textbf{0.95} & 0.94 & 0.91 & 0.88 & 0.93 & 0.91 & 0.94 & 0.91 & 0.94 \\
\quad CartpoleSwingup & 0.81 & 0.82 & 0.81 & 0.82 & \textbf{0.84} & \textbf{0.84} & \textbf{0.84} & \textbf{0.84} & 0.84 \\
\quad CartpoleSwingupSparse & 0.09 & 0.61 & 0.43 & 0.42 & 0.59 & 0.63 & \textbf{0.71} & 0.68 & 0.71 \\
\quad CheetahRun & 0.74 & 0.84 & 0.84 & 0.83 & 0.85 & 0.87 & \textbf{0.88} & \textbf{0.88} & 0.88 \\
\quad FingerSpin & 0.60 & 0.75 & 0.66 & 0.66 & 0.73 & 0.76 & 0.78 & \textbf{0.88} & 0.90 \\
\quad FingerTurnEasy & \textbf{0.93} & 0.89 & 0.92 & 0.91 & \textbf{0.93} & \textbf{0.93} & 0.91 & 0.91 & 0.91 \\
\quad FingerTurnHard & 0.88 & 0.87 & \textbf{0.90} & 0.89 & 0.89 & \textbf{0.90} & 0.88 & 0.88 & 0.89 \\
\quad FishSwim & 0.24 & 0.39 & 0.49 & 0.50 & 0.50 & 0.51 & 0.50 & \textbf{0.62} & 0.62 \\
\quad HopperHop & 0.00 & 0.33 & 0.19 & 0.24 & \textbf{0.44} & 0.40 & 0.35 & 0.41 & 0.41 \\
\quad HopperStand & 0.47 & 0.81 & 0.78 & 0.77 & 0.91 & \textbf{0.92} & \textbf{0.92} & \textbf{0.92} & 0.92 \\
\quad HumanoidRun & 0.15 & 0.13 & 0.37 & 0.43 & 0.56 & 0.58 & 0.57 & \textbf{0.61} & 0.60 \\
\quad HumanoidStand & 0.66 & 0.24 & 0.74 & 0.70 & 0.86 & \textbf{0.90} & 0.89 & 0.89 & 0.90 \\
\quad HumanoidWalk & 0.33 & 0.39 & 0.55 & 0.78 & \textbf{0.90} & 0.81 & 0.89 & 0.88 & 0.89 \\
\quad PendulumSwingup & 0.48 & 0.42 & 0.60 & 0.53 & 0.73 & 0.77 & 0.80 & \textbf{0.81} & 0.82 \\
\quad PointMass & \textbf{0.88} & 0.85 & 0.87 & 0.87 & \textbf{0.88} & \textbf{0.88} & \textbf{0.88} & \textbf{0.88} & 0.88 \\
\quad ReacherEasy & 0.93 & 0.95 & 0.94 & 0.95 & 0.95 & 0.95 & \textbf{0.96} & \textbf{0.96} & 0.96 \\
\quad ReacherHard & 0.91 & 0.94 & 0.93 & \textbf{0.95} & \textbf{0.95} & \textbf{0.95} & \textbf{0.95} & \textbf{0.95} & 0.95 \\
\quad SwimmerSwimmer6 & 0.52 & 0.43 & 0.45 & 0.46 & 0.48 & 0.48 & 0.52 & \textbf{0.57} & 0.57 \\
\quad WalkerRun & \textbf{0.82} & \textbf{0.82} & 0.77 & 0.78 & 0.77 & 0.79 & 0.75 & 0.81 & 0.81 \\
\quad WalkerStand & \textbf{0.97} & 0.96 & 0.96 & 0.96 & \textbf{0.97} & \textbf{0.97} & \textbf{0.97} & \textbf{0.97} & 0.97 \\
\quad WalkerWalk & \textbf{0.95} & \textbf{0.95} & \textbf{0.95} & \textbf{0.95} & \textbf{0.95} & \textbf{0.95} & \textbf{0.95} & \textbf{0.95} & 0.95 \\
\multicolumn{10}{@{}l}{\textit{Joystick}} \\
\quad G1JoystickFlatTerrain & 0.81 & 0.81 & 0.69 & 0.75 & 0.81 & 0.83 & 0.86 & \textbf{0.87} & 0.85 \\
\quad G1JoystickRoughTerrain & 0.72 & 0.69 & 0.60 & 0.64 & 0.69 & 0.71 & \textbf{0.75} & \textbf{0.75} & 0.74 \\
\quad T1JoystickFlatTerrain & 0.91 & 0.91 & 0.85 & 0.91 & 0.92 & 0.90 & 0.96 & \textbf{0.97} & 0.97 \\
\quad T1JoystickRoughTerrain & 0.76 & 0.76 & 0.77 & 0.82 & 0.84 & 0.82 & 0.85 & \textbf{0.86} & 0.86 \\
\multicolumn{10}{@{}l}{\textit{IsaacLab}} \\
\quad Lift Cube Franka & 0.42 & 0.74 & 0.67 & 0.86 & 0.86 & 0.87 & 0.88 & \textbf{0.89} & 0.89 \\
\quad Open Drawer Franka & 0.73 & 0.40 & 0.85 & 0.78 & 0.92 & 0.92 & \textbf{0.94} & \textbf{0.94} & 0.94 \\
\quad Repose Cube Allegro & 0.41 & 0.54 & 0.48 & 0.46 & 0.54 & 0.51 & \textbf{0.57} & \textbf{0.57} & 0.57 \\
\quad Repose Cube Shadow & \textbf{0.68} & 0.63 & 0.67 & 0.60 & 0.62 & 0.63 & 0.66 & \textbf{0.68} & 0.68 \\
\quad Flat Anymal C & 0.42 & 0.79 & 0.79 & 0.82 & \textbf{0.84} & 0.83 & \textbf{0.84} & \textbf{0.84} & 0.84 \\
\quad Flat Anymal D & 0.34 & 0.77 & 0.79 & 0.83 & 0.84 & 0.84 & \textbf{0.85} & \textbf{0.85} & 0.84 \\
\quad Flat G1 & 0.50 & 0.78 & 0.76 & 0.77 & 0.80 & 0.79 & \textbf{0.82} & \textbf{0.82} & 0.83 \\
\quad Flat H1 & 0.61 & 0.84 & 0.87 & 0.87 & \textbf{0.89} & 0.86 & 0.88 & 0.88 & 0.88 \\
\quad Rough Anymal C & 0.26 & 0.47 & 0.36 & 0.37 & 0.47 & 0.54 & 0.56 & \textbf{0.57} & 0.57 \\
\quad Rough Anymal D & 0.26 & 0.49 & 0.43 & 0.41 & 0.51 & 0.57 & 0.59 & \textbf{0.61} & 0.61 \\
\quad Rough G1 & 0.46 & 0.77 & 0.40 & 0.45 & 0.69 & 0.84 & \textbf{0.90} & \textbf{0.90} & 0.88 \\
\quad Rough H1 & 0.23 & 0.51 & 0.38 & 0.36 & 0.48 & 0.60 & \textbf{0.64} & \textbf{0.64} & 0.64 \\
\multicolumn{10}{@{}l}{\textit{HumanoidBench}} \\
\quad balance hard & 0.19 & 0.79 & 0.49 & 0.56 & 0.83 & \textbf{0.87} & 0.82 & 0.83 & 0.82 \\
\quad basketball & 0.28 & 0.27 & 0.41 & 0.24 & 0.32 & \textbf{0.50} & 0.37 & 0.37 & 0.38 \\
\quad bookshelf simple & 0.33 & 0.21 & \textbf{0.37} & 0.35 & 0.34 & 0.34 & \textbf{0.37} & 0.36 & 0.36 \\
\quad hurdle & 0.55 & 0.61 & 0.30 & 0.43 & 0.53 & 0.53 & 0.69 & \textbf{0.70} & 0.70 \\
\quad push & 0.57 & 0.16 & 0.77 & 0.87 & 0.78 & \textbf{1.01} & 0.99 & \textbf{1.01} & 1.04 \\
\quad room & 0.21 & \textbf{0.31} & 0.04 & 0.04 & 0.06 & 0.11 & 0.14 & 0.13 & 0.13 \\
\quad run & 0.56 & 0.49 & 0.55 & 0.71 & 0.55 & 0.64 & \textbf{0.81} & \textbf{0.81} & 0.82 \\
\quad sit hard & 0.97 & 0.99 & 0.98 & 1.01 & 0.93 & 1.01 & \textbf{1.11} & \textbf{1.11} & 1.12 \\
\quad stair & 0.50 & \textbf{0.68} & 0.50 & 0.44 & 0.49 & 0.66 & 0.30 & 0.34 & 0.33 \\
\quad walk & 0.80 & 0.63 & 0.86 & 0.87 & 0.77 & 0.79 & \textbf{0.89} & \textbf{0.89} & 0.89 \\
\quad window & 0.73 & 0.17 & 0.83 & 0.88 & 0.96 & 1.06 & \textbf{1.07} & \textbf{1.07} & 1.07 \\
\multicolumn{10}{@{}l}{\textit{ManiSkill}} \\
\quad LiftPegUpright & 0.71 & 0.87 & 0.79 & 0.79 & 0.88 & 0.89 & \textbf{0.95} & \textbf{0.95} & 0.95 \\
\quad PegInsertionSide & 0.00 & 0.66 & 0.67 & 0.65 & \textbf{0.71} & 0.56 & 0.68 & 0.67 & 0.68 \\
\quad PickSingleYCB & 0.06 & 0.53 & 0.41 & 0.04 & 0.24 & 0.54 & \textbf{0.66} & \textbf{0.66} & 0.67 \\
\quad PullCube & 0.93 & \textbf{0.95} & \textbf{0.95} & \textbf{0.95} & \textbf{0.95} & \textbf{0.95} & \textbf{0.95} & \textbf{0.95} & 0.95 \\
\bottomrule
\end{tabular}

%% file: figures/curves_playground_dmc.tex
\begin{tikzpicture}
  \begin{groupplot}[group style={group name=curves, group size=4 by 7, horizontal sep=0.85cm, vertical sep=0.95cm},
      hef curve appendix]
    \nextgroupplot[title={AcrobotSwingup}, xmax=81.92, xtick={0,20,40,60,80}, ymin=0, xticklabels={}]
      \hefcurve[fasttd3]{figures/data/curve_playground_dmc_acrobotswingup.csv}{fasttd3}
      \hefcurve[fastsac]{figures/data/curve_playground_dmc_acrobotswingup.csv}{fastsac}
      \hefcurve[flashsac]{figures/data/curve_playground_dmc_acrobotswingup.csv}{flashsac}
      \hefcurve[rnnr]{figures/data/curve_playground_dmc_acrobotswingup.csv}{rnnr}
      \hefcurve[ours]{figures/data/curve_playground_dmc_acrobotswingup.csv}{ours}
    \nextgroupplot[title={AcrobotSwingupSparse}, xmax=81.92, xtick={0,20,40,60,80}, ymin=0, xticklabels={}]
      \hefcurve[fasttd3]{figures/data/curve_playground_dmc_acrobotswingupsparse.csv}{fasttd3}
      \hefcurve[fastsac]{figures/data/curve_playground_dmc_acrobotswingupsparse.csv}{fastsac}
      \hefcurve[flashsac]{figures/data/curve_playground_dmc_acrobotswingupsparse.csv}{flashsac}
      \hefcurve[rnnr]{figures/data/curve_playground_dmc_acrobotswingupsparse.csv}{rnnr}
      \hefcurve[ours]{figures/data/curve_playground_dmc_acrobotswingupsparse.csv}{ours}
    \nextgroupplot[title={BallInCup}, xmax=81.92, xtick={0,20,40,60,80}, ymin=0, xticklabels={}]
      \addplot[hef reference, domain=0:81.92, samples=2] {1000};
      \hefcurve[fasttd3]{figures/data/curve_playground_dmc_ballincup.csv}{fasttd3}
      \hefcurve[fastsac]{figures/data/curve_playground_dmc_ballincup.csv}{fastsac}
      \hefcurve[flashsac]{figures/data/curve_playground_dmc_ballincup.csv}{flashsac}
      \hefcurve[rnnr]{figures/data/curve_playground_dmc_ballincup.csv}{rnnr}
      \hefcurve[ours]{figures/data/curve_playground_dmc_ballincup.csv}{ours}
    \nextgroupplot[title={CartpoleBalance}, xmax=81.92, xtick={0,20,40,60,80}, ymin=0, xticklabels={}]
      \addplot[hef reference, domain=0:81.92, samples=2] {1000};
      \hefcurve[fasttd3]{figures/data/curve_playground_dmc_cartpolebalance.csv}{fasttd3}
      \hefcurve[fastsac]{figures/data/curve_playground_dmc_cartpolebalance.csv}{fastsac}
      \hefcurve[flashsac]{figures/data/curve_playground_dmc_cartpolebalance.csv}{flashsac}
      \hefcurve[rnnr]{figures/data/curve_playground_dmc_cartpolebalance.csv}{rnnr}
      \hefcurve[ours]{figures/data/curve_playground_dmc_cartpolebalance.csv}{ours}
    \nextgroupplot[title={CartpoleBalanceSparse}, xmax=81.92, xtick={0,20,40,60,80}, ymin=0, xticklabels={}]
      \addplot[hef reference, domain=0:81.92, samples=2] {1000};
      \hefcurve[fasttd3]{figures/data/curve_playground_dmc_cartpolebalancesparse.csv}{fasttd3}
      \hefcurve[fastsac]{figures/data/curve_playground_dmc_cartpolebalancesparse.csv}{fastsac}
      \hefcurve[flashsac]{figures/data/curve_playground_dmc_cartpolebalancesparse.csv}{flashsac}
      \hefcurve[rnnr]{figures/data/curve_playground_dmc_cartpolebalancesparse.csv}{rnnr}
      \hefcurve[ours]{figures/data/curve_playground_dmc_cartpolebalancesparse.csv}{ours}
    \nextgroupplot[title={CartpoleSwingup}, xmax=81.92, xtick={0,20,40,60,80}, ymin=0, xticklabels={}]
      \addplot[hef reference, domain=0:81.92, samples=2] {1000};
      \hefcurve[fasttd3]{figures/data/curve_playground_dmc_cartpoleswingup.csv}{fasttd3}
      \hefcurve[fastsac]{figures/data/curve_playground_dmc_cartpoleswingup.csv}{fastsac}
      \hefcurve[flashsac]{figures/data/curve_playground_dmc_cartpoleswingup.csv}{flashsac}
      \hefcurve[rnnr]{figures/data/curve_playground_dmc_cartpoleswingup.csv}{rnnr}
      \hefcurve[ours]{figures/data/curve_playground_dmc_cartpoleswingup.csv}{ours}
    \nextgroupplot[title={CartpoleSwingupSparse}, xmax=81.92, xtick={0,20,40,60,80}, ymin=0, xticklabels={}]
      \addplot[hef reference, domain=0:81.92, samples=2] {1000};
      \hefcurve[fasttd3]{figures/data/curve_playground_dmc_cartpoleswingupsparse.csv}{fasttd3}
      \hefcurve[fastsac]{figures/data/curve_playground_dmc_cartpoleswingupsparse.csv}{fastsac}
      \hefcurve[flashsac]{figures/data/curve_playground_dmc_cartpoleswingupsparse.csv}{flashsac}
      \hefcurve[rnnr]{figures/data/curve_playground_dmc_cartpoleswingupsparse.csv}{rnnr}
      \hefcurve[ours]{figures/data/curve_playground_dmc_cartpoleswingupsparse.csv}{ours}
    \nextgroupplot[title={CheetahRun}, xmax=81.92, xtick={0,20,40,60,80}, ymin=0, xticklabels={}]
      \addplot[hef reference, domain=0:81.92, samples=2] {1000};
      \hefcurve[fasttd3]{figures/data/curve_playground_dmc_cheetahrun.csv}{fasttd3}
      \hefcurve[fastsac]{figures/data/curve_playground_dmc_cheetahrun.csv}{fastsac}
      \hefcurve[flashsac]{figures/data/curve_playground_dmc_cheetahrun.csv}{flashsac}
      \hefcurve[rnnr]{figures/data/curve_playground_dmc_cheetahrun.csv}{rnnr}
      \hefcurve[ours]{figures/data/curve_playground_dmc_cheetahrun.csv}{ours}
    \nextgroupplot[title={FingerSpin}, xmax=81.92, xtick={0,20,40,60,80}, ymin=0, xticklabels={}]
      \addplot[hef reference, domain=0:81.92, samples=2] {1000};
      \hefcurve[fasttd3]{figures/data/curve_playground_dmc_fingerspin.csv}{fasttd3}
      \hefcurve[fastsac]{figures/data/curve_playground_dmc_fingerspin.csv}{fastsac}
      \hefcurve[flashsac]{figures/data/curve_playground_dmc_fingerspin.csv}{flashsac}
      \hefcurve[rnnr]{figures/data/curve_playground_dmc_fingerspin.csv}{rnnr}
      \hefcurve[ours]{figures/data/curve_playground_dmc_fingerspin.csv}{ours}
    \nextgroupplot[title={FingerTurnEasy}, xmax=81.92, xtick={0,20,40,60,80}, ymin=0, xticklabels={}]
      \addplot[hef reference, domain=0:81.92, samples=2] {1000};
      \hefcurve[fasttd3]{figures/data/curve_playground_dmc_fingerturneasy.csv}{fasttd3}
      \hefcurve[fastsac]{figures/data/curve_playground_dmc_fingerturneasy.csv}{fastsac}
      \hefcurve[flashsac]{figures/data/curve_playground_dmc_fingerturneasy.csv}{flashsac}
      \hefcurve[rnnr]{figures/data/curve_playground_dmc_fingerturneasy.csv}{rnnr}
      \hefcurve[ours]{figures/data/curve_playground_dmc_fingerturneasy.csv}{ours}
    \nextgroupplot[title={FingerTurnHard}, xmax=81.92, xtick={0,20,40,60,80}, ymin=0, xticklabels={}]
      \addplot[hef reference, domain=0:81.92, samples=2] {1000};
      \hefcurve[fasttd3]{figures/data/curve_playground_dmc_fingerturnhard.csv}{fasttd3}
      \hefcurve[fastsac]{figures/data/curve_playground_dmc_fingerturnhard.csv}{fastsac}
      \hefcurve[flashsac]{figures/data/curve_playground_dmc_fingerturnhard.csv}{flashsac}
      \hefcurve[rnnr]{figures/data/curve_playground_dmc_fingerturnhard.csv}{rnnr}
      \hefcurve[ours]{figures/data/curve_playground_dmc_fingerturnhard.csv}{ours}
    \nextgroupplot[title={FishSwim}, xmax=81.92, xtick={0,20,40,60,80}, ymin=0, xticklabels={}]
      \hefcurve[fasttd3]{figures/data/curve_playground_dmc_fishswim.csv}{fasttd3}
      \hefcurve[fastsac]{figures/data/curve_playground_dmc_fishswim.csv}{fastsac}
      \hefcurve[flashsac]{figures/data/curve_playground_dmc_fishswim.csv}{flashsac}
      \hefcurve[rnnr]{figures/data/curve_playground_dmc_fishswim.csv}{rnnr}
      \hefcurve[ours]{figures/data/curve_playground_dmc_fishswim.csv}{ours}
    \nextgroupplot[title={HopperHop}, xmax=81.92, xtick={0,20,40,60,80}, ymin=0, xticklabels={}]
      \hefcurve[fasttd3]{figures/data/curve_playground_dmc_hopperhop.csv}{fasttd3}
      \hefcurve[fastsac]{figures/data/curve_playground_dmc_hopperhop.csv}{fastsac}
      \hefcurve[flashsac]{figures/data/curve_playground_dmc_hopperhop.csv}{flashsac}
      \hefcurve[rnnr]{figures/data/curve_playground_dmc_hopperhop.csv}{rnnr}
      \hefcurve[ours]{figures/data/curve_playground_dmc_hopperhop.csv}{ours}
    \nextgroupplot[title={HopperStand}, xmax=81.92, xtick={0,20,40,60,80}, ymin=0, xticklabels={}]
      \addplot[hef reference, domain=0:81.92, samples=2] {1000};
      \hefcurve[fasttd3]{figures/data/curve_playground_dmc_hopperstand.csv}{fasttd3}
      \hefcurve[fastsac]{figures/data/curve_playground_dmc_hopperstand.csv}{fastsac}
      \hefcurve[flashsac]{figures/data/curve_playground_dmc_hopperstand.csv}{flashsac}
      \hefcurve[rnnr]{figures/data/curve_playground_dmc_hopperstand.csv}{rnnr}
      \hefcurve[ours]{figures/data/curve_playground_dmc_hopperstand.csv}{ours}
    \nextgroupplot[title={HumanoidRun}, xmax=81.92, xtick={0,20,40,60,80}, ymin=0, xticklabels={}]
      \addplot[hef reference, domain=0:81.92, samples=2] {1000};
      \hefcurve[fasttd3]{figures/data/curve_playground_dmc_humanoidrun.csv}{fasttd3}
      \hefcurve[fastsac]{figures/data/curve_playground_dmc_humanoidrun.csv}{fastsac}
      \hefcurve[flashsac]{figures/data/curve_playground_dmc_humanoidrun.csv}{flashsac}
      \hefcurve[rnnr]{figures/data/curve_playground_dmc_humanoidrun.csv}{rnnr}
      \hefcurve[ours]{figures/data/curve_playground_dmc_humanoidrun.csv}{ours}
    \nextgroupplot[title={HumanoidStand}, xmax=81.92, xtick={0,20,40,60,80}, ymin=0, xticklabels={}]
      \addplot[hef reference, domain=0:81.92, samples=2] {1000};
      \hefcurve[fasttd3]{figures/data/curve_playground_dmc_humanoidstand.csv}{fasttd3}
      \hefcurve[fastsac]{figures/data/curve_playground_dmc_humanoidstand.csv}{fastsac}
      \hefcurve[flashsac]{figures/data/curve_playground_dmc_humanoidstand.csv}{flashsac}
      \hefcurve[rnnr]{figures/data/curve_playground_dmc_humanoidstand.csv}{rnnr}
      \hefcurve[ours]{figures/data/curve_playground_dmc_humanoidstand.csv}{ours}
    \nextgroupplot[title={HumanoidWalk}, xmax=81.92, xtick={0,20,40,60,80}, ymin=0, xticklabels={}]
      \addplot[hef reference, domain=0:81.92, samples=2] {1000};
      \hefcurve[fasttd3]{figures/data/curve_playground_dmc_humanoidwalk.csv}{fasttd3}
      \hefcurve[fastsac]{figures/data/curve_playground_dmc_humanoidwalk.csv}{fastsac}
      \hefcurve[flashsac]{figures/data/curve_playground_dmc_humanoidwalk.csv}{flashsac}
      \hefcurve[rnnr]{figures/data/curve_playground_dmc_humanoidwalk.csv}{rnnr}
      \hefcurve[ours]{figures/data/curve_playground_dmc_humanoidwalk.csv}{ours}
    \nextgroupplot[title={PendulumSwingup}, xmax=81.92, xtick={0,20,40,60,80}, ymin=0, xticklabels={}]
      \addplot[hef reference, domain=0:81.92, samples=2] {1000};
      \hefcurve[fasttd3]{figures/data/curve_playground_dmc_pendulumswingup.csv}{fasttd3}
      \hefcurve[fastsac]{figures/data/curve_playground_dmc_pendulumswingup.csv}{fastsac}
      \hefcurve[flashsac]{figures/data/curve_playground_dmc_pendulumswingup.csv}{flashsac}
      \hefcurve[rnnr]{figures/data/curve_playground_dmc_pendulumswingup.csv}{rnnr}
      \hefcurve[ours]{figures/data/curve_playground_dmc_pendulumswingup.csv}{ours}
    \nextgroupplot[title={PointMass}, xmax=81.92, xtick={0,20,40,60,80}, ymin=0, xticklabels={}]
      \addplot[hef reference, domain=0:81.92, samples=2] {1000};
      \hefcurve[fasttd3]{figures/data/curve_playground_dmc_pointmass.csv}{fasttd3}
      \hefcurve[fastsac]{figures/data/curve_playground_dmc_pointmass.csv}{fastsac}
      \hefcurve[flashsac]{figures/data/curve_playground_dmc_pointmass.csv}{flashsac}
      \hefcurve[rnnr]{figures/data/curve_playground_dmc_pointmass.csv}{rnnr}
      \hefcurve[ours]{figures/data/curve_playground_dmc_pointmass.csv}{ours}
    \nextgroupplot[title={ReacherEasy}, xmax=81.92, xtick={0,20,40,60,80}, ymin=0, xticklabels={}]
      \addplot[hef reference, domain=0:81.92, samples=2] {1000};
      \hefcurve[fasttd3]{figures/data/curve_playground_dmc_reachereasy.csv}{fasttd3}
      \hefcurve[fastsac]{figures/data/curve_playground_dmc_reachereasy.csv}{fastsac}
      \hefcurve[flashsac]{figures/data/curve_playground_dmc_reachereasy.csv}{flashsac}
      \hefcurve[rnnr]{figures/data/curve_playground_dmc_reachereasy.csv}{rnnr}
      \hefcurve[ours]{figures/data/curve_playground_dmc_reachereasy.csv}{ours}
    \nextgroupplot[title={ReacherHard}, xmax=81.92, xtick={0,20,40,60,80}, ymin=0, xticklabels={}]
      \addplot[hef reference, domain=0:81.92, samples=2] {1000};
      \hefcurve[fasttd3]{figures/data/curve_playground_dmc_reacherhard.csv}{fasttd3}
      \hefcurve[fastsac]{figures/data/curve_playground_dmc_reacherhard.csv}{fastsac}
      \hefcurve[flashsac]{figures/data/curve_playground_dmc_reacherhard.csv}{flashsac}
      \hefcurve[rnnr]{figures/data/curve_playground_dmc_reacherhard.csv}{rnnr}
      \hefcurve[ours]{figures/data/curve_playground_dmc_reacherhard.csv}{ours}
    \nextgroupplot[title={SwimmerSwimmer6}, xmax=81.92, xtick={0,20,40,60,80}, ymin=0]
      \hefcurve[fasttd3]{figures/data/curve_playground_dmc_swimmerswimmer6.csv}{fasttd3}
      \hefcurve[fastsac]{figures/data/curve_playground_dmc_swimmerswimmer6.csv}{fastsac}
      \hefcurve[flashsac]{figures/data/curve_playground_dmc_swimmerswimmer6.csv}{flashsac}
      \hefcurve[rnnr]{figures/data/curve_playground_dmc_swimmerswimmer6.csv}{rnnr}
      \hefcurve[ours]{figures/data/curve_playground_dmc_swimmerswimmer6.csv}{ours}
    \nextgroupplot[title={WalkerRun}, xmax=81.92, xtick={0,20,40,60,80}, ymin=0]
      \addplot[hef reference, domain=0:81.92, samples=2] {1000};
      \hefcurve[fasttd3]{figures/data/curve_playground_dmc_walkerrun.csv}{fasttd3}
      \hefcurve[fastsac]{figures/data/curve_playground_dmc_walkerrun.csv}{fastsac}
      \hefcurve[flashsac]{figures/data/curve_playground_dmc_walkerrun.csv}{flashsac}
      \hefcurve[rnnr]{figures/data/curve_playground_dmc_walkerrun.csv}{rnnr}
      \hefcurve[ours]{figures/data/curve_playground_dmc_walkerrun.csv}{ours}
    \nextgroupplot[title={WalkerStand}, xmax=81.92, xtick={0,20,40,60,80}, ymin=0]
      \addplot[hef reference, domain=0:81.92, samples=2] {1000};
      \hefcurve[fasttd3]{figures/data/curve_playground_dmc_walkerstand.csv}{fasttd3}
      \hefcurve[fastsac]{figures/data/curve_playground_dmc_walkerstand.csv}{fastsac}
      \hefcurve[flashsac]{figures/data/curve_playground_dmc_walkerstand.csv}{flashsac}
      \hefcurve[rnnr]{figures/data/curve_playground_dmc_walkerstand.csv}{rnnr}
      \hefcurve[ours]{figures/data/curve_playground_dmc_walkerstand.csv}{ours}
    \nextgroupplot[title={WalkerWalk}, xmax=81.92, xtick={0,20,40,60,80}, ymin=0]
      \addplot[hef reference, domain=0:81.92, samples=2] {1000};
      \hefcurve[fasttd3]{figures/data/curve_playground_dmc_walkerwalk.csv}{fasttd3}
      \hefcurve[fastsac]{figures/data/curve_playground_dmc_walkerwalk.csv}{fastsac}
      \hefcurve[flashsac]{figures/data/curve_playground_dmc_walkerwalk.csv}{flashsac}
      \hefcurve[rnnr]{figures/data/curve_playground_dmc_walkerwalk.csv}{rnnr}
      \hefcurve[ours]{figures/data/curve_playground_dmc_walkerwalk.csv}{ours}
  \end{groupplot}
  \node[hef axis label, anchor=north] (xlab) at ($(curves c1r7.south west)!0.5!(curves c4r1.south east |- curves c1r7.south west) + (0,-0.5cm)$) {Environment steps (millions)};
  \node[hef legend] at ($(xlab.south) + (0,-0.05cm)$) {%
    \heflegend{fasttd3}{FastTD3}\quad
    \heflegend{fastsac}{FastSAC}\quad
    \heflegend{flashsac}{FlashSAC}\quad
    \heflegend{rnnr}{FastSAC+RN+NR}\quad
    \heflegend{ours}{HE-FastSAC}
  };
\end{tikzpicture}%

%% file: figures/curves_playground_locomotion.tex
\begin{tikzpicture}
  \begin{groupplot}[group style={group name=curves, group size=4 by 1, horizontal sep=0.85cm, vertical sep=0.95cm},
      hef curve appendix]
    \nextgroupplot[title={G1JoystickFlatTerrain}, xmax=81.92, xtick={0,20,40,60,80}, ymin=0]
      \addplot[hef reference, domain=0:81.92, samples=2] {40};
      \hefcurve[fasttd3]{figures/data/curve_playground_locomotion_g1joystickflatterrain.csv}{fasttd3}
      \hefcurve[fastsac]{figures/data/curve_playground_locomotion_g1joystickflatterrain.csv}{fastsac}
      \hefcurve[flashsac]{figures/data/curve_playground_locomotion_g1joystickflatterrain.csv}{flashsac}
      \hefcurve[rnnr]{figures/data/curve_playground_locomotion_g1joystickflatterrain.csv}{rnnr}
      \hefcurve[ours]{figures/data/curve_playground_locomotion_g1joystickflatterrain.csv}{ours}
    \nextgroupplot[title={G1JoystickRoughTerrain}, xmax=81.92, xtick={0,20,40,60,80}, ymin=0]
      \addplot[hef reference, domain=0:81.92, samples=2] {40};
      \hefcurve[fasttd3]{figures/data/curve_playground_locomotion_g1joystickroughterrain.csv}{fasttd3}
      \hefcurve[fastsac]{figures/data/curve_playground_locomotion_g1joystickroughterrain.csv}{fastsac}
      \hefcurve[flashsac]{figures/data/curve_playground_locomotion_g1joystickroughterrain.csv}{flashsac}
      \hefcurve[rnnr]{figures/data/curve_playground_locomotion_g1joystickroughterrain.csv}{rnnr}
      \hefcurve[ours]{figures/data/curve_playground_locomotion_g1joystickroughterrain.csv}{ours}
    \nextgroupplot[title={T1JoystickFlatTerrain}, xmax=81.92, xtick={0,20,40,60,80}, ymin=0]
      \addplot[hef reference, domain=0:81.92, samples=2] {40};
      \hefcurve[fasttd3]{figures/data/curve_playground_locomotion_t1joystickflatterrain.csv}{fasttd3}
      \hefcurve[fastsac]{figures/data/curve_playground_locomotion_t1joystickflatterrain.csv}{fastsac}
      \hefcurve[flashsac]{figures/data/curve_playground_locomotion_t1joystickflatterrain.csv}{flashsac}
      \hefcurve[rnnr]{figures/data/curve_playground_locomotion_t1joystickflatterrain.csv}{rnnr}
      \hefcurve[ours]{figures/data/curve_playground_locomotion_t1joystickflatterrain.csv}{ours}
    \nextgroupplot[title={T1JoystickRoughTerrain}, xmax=81.92, xtick={0,20,40,60,80}, ymin=0]
      \addplot[hef reference, domain=0:81.92, samples=2] {40};
      \hefcurve[fasttd3]{figures/data/curve_playground_locomotion_t1joystickroughterrain.csv}{fasttd3}
      \hefcurve[fastsac]{figures/data/curve_playground_locomotion_t1joystickroughterrain.csv}{fastsac}
      \hefcurve[flashsac]{figures/data/curve_playground_locomotion_t1joystickroughterrain.csv}{flashsac}
      \hefcurve[rnnr]{figures/data/curve_playground_locomotion_t1joystickroughterrain.csv}{rnnr}
      \hefcurve[ours]{figures/data/curve_playground_locomotion_t1joystickroughterrain.csv}{ours}
  \end{groupplot}
  \node[hef axis label, anchor=north] (xlab) at ($(curves c1r1.south west)!0.5!(curves c4r1.south east |- curves c1r1.south west) + (0,-0.5cm)$) {Environment steps (millions)};
  \node[hef legend] at ($(xlab.south) + (0,-0.05cm)$) {%
    \heflegend{fasttd3}{FastTD3}\quad
    \heflegend{fastsac}{FastSAC}\quad
    \heflegend{flashsac}{FlashSAC}\quad
    \heflegend{rnnr}{FastSAC+RN+NR}\quad
    \heflegend{ours}{HE-FastSAC}
  };
\end{tikzpicture}%

%% file: figures/curves_isaaclab.tex
\begin{tikzpicture}
  \begin{groupplot}[group style={group name=curves, group size=4 by 3, horizontal sep=0.85cm, vertical sep=0.95cm},
      hef curve appendix]
    \nextgroupplot[title={Lift Cube Franka}, xmax=81.92, xtick={0,20,40,60,80}, ymin=0, xticklabels={}]
      \addplot[hef reference, domain=0:81.92, samples=2] {160};
      \hefcurve[fasttd3]{figures/data/curve_isaaclab_isaac_lift_cube_franka_v0.csv}{fasttd3}
      \hefcurve[fastsac]{figures/data/curve_isaaclab_isaac_lift_cube_franka_v0.csv}{fastsac}
      \hefcurve[flashsac]{figures/data/curve_isaaclab_isaac_lift_cube_franka_v0.csv}{flashsac}
      \hefcurve[rnnr]{figures/data/curve_isaaclab_isaac_lift_cube_franka_v0.csv}{rnnr}
      \hefcurve[ours]{figures/data/curve_isaaclab_isaac_lift_cube_franka_v0.csv}{ours}
    \nextgroupplot[title={Open Drawer Franka}, xmax=81.92, xtick={0,20,40,60,80}, ymin=0, xticklabels={}]
      \addplot[hef reference, domain=0:81.92, samples=2] {100};
      \hefcurve[fasttd3]{figures/data/curve_isaaclab_isaac_open_drawer_franka_v0.csv}{fasttd3}
      \hefcurve[fastsac]{figures/data/curve_isaaclab_isaac_open_drawer_franka_v0.csv}{fastsac}
      \hefcurve[flashsac]{figures/data/curve_isaaclab_isaac_open_drawer_franka_v0.csv}{flashsac}
      \hefcurve[rnnr]{figures/data/curve_isaaclab_isaac_open_drawer_franka_v0.csv}{rnnr}
      \hefcurve[ours]{figures/data/curve_isaaclab_isaac_open_drawer_franka_v0.csv}{ours}
    \nextgroupplot[title={Repose Cube Allegro}, xmax=81.92, xtick={0,20,40,60,80}, ymin=0, xticklabels={}]
      \addplot[hef reference, domain=0:81.92, samples=2] {6000};
      \hefcurve[fasttd3]{figures/data/curve_isaaclab_isaac_repose_cube_allegro_direct_v0.csv}{fasttd3}
      \hefcurve[fastsac]{figures/data/curve_isaaclab_isaac_repose_cube_allegro_direct_v0.csv}{fastsac}
      \hefcurve[flashsac]{figures/data/curve_isaaclab_isaac_repose_cube_allegro_direct_v0.csv}{flashsac}
      \hefcurve[rnnr]{figures/data/curve_isaaclab_isaac_repose_cube_allegro_direct_v0.csv}{rnnr}
      \hefcurve[ours]{figures/data/curve_isaaclab_isaac_repose_cube_allegro_direct_v0.csv}{ours}
    \nextgroupplot[title={Repose Cube Shadow}, xmax=81.92, xtick={0,20,40,60,80}, ymin=0, xticklabels={}]
      \addplot[hef reference, domain=0:81.92, samples=2] {10000};
      \hefcurve[fasttd3]{figures/data/curve_isaaclab_isaac_repose_cube_shadow_direct_v0.csv}{fasttd3}
      \hefcurve[fastsac]{figures/data/curve_isaaclab_isaac_repose_cube_shadow_direct_v0.csv}{fastsac}
      \hefcurve[flashsac]{figures/data/curve_isaaclab_isaac_repose_cube_shadow_direct_v0.csv}{flashsac}
      \hefcurve[rnnr]{figures/data/curve_isaaclab_isaac_repose_cube_shadow_direct_v0.csv}{rnnr}
      \hefcurve[ours]{figures/data/curve_isaaclab_isaac_repose_cube_shadow_direct_v0.csv}{ours}
    \nextgroupplot[title={Flat Anymal C}, xmax=81.92, xtick={0,20,40,60,80}, ymin=0, xticklabels={}]
      \addplot[hef reference, domain=0:81.92, samples=2] {30};
      \hefcurve[fasttd3]{figures/data/curve_isaaclab_isaac_velocity_flat_anymal_c_v0.csv}{fasttd3}
      \hefcurve[fastsac]{figures/data/curve_isaaclab_isaac_velocity_flat_anymal_c_v0.csv}{fastsac}
      \hefcurve[flashsac]{figures/data/curve_isaaclab_isaac_velocity_flat_anymal_c_v0.csv}{flashsac}
      \hefcurve[rnnr]{figures/data/curve_isaaclab_isaac_velocity_flat_anymal_c_v0.csv}{rnnr}
      \hefcurve[ours]{figures/data/curve_isaaclab_isaac_velocity_flat_anymal_c_v0.csv}{ours}
    \nextgroupplot[title={Flat Anymal D}, xmax=81.92, xtick={0,20,40,60,80}, ymin=0, xticklabels={}]
      \addplot[hef reference, domain=0:81.92, samples=2] {30};
      \hefcurve[fasttd3]{figures/data/curve_isaaclab_isaac_velocity_flat_anymal_d_v0.csv}{fasttd3}
      \hefcurve[fastsac]{figures/data/curve_isaaclab_isaac_velocity_flat_anymal_d_v0.csv}{fastsac}
      \hefcurve[flashsac]{figures/data/curve_isaaclab_isaac_velocity_flat_anymal_d_v0.csv}{flashsac}
      \hefcurve[rnnr]{figures/data/curve_isaaclab_isaac_velocity_flat_anymal_d_v0.csv}{rnnr}
      \hefcurve[ours]{figures/data/curve_isaaclab_isaac_velocity_flat_anymal_d_v0.csv}{ours}
    \nextgroupplot[title={Flat G1}, xmax=81.92, xtick={0,20,40,60,80}, ymin=0, xticklabels={}]
      \addplot[hef reference, domain=0:81.92, samples=2] {40};
      \hefcurve[fasttd3]{figures/data/curve_isaaclab_isaac_velocity_flat_g1_v0.csv}{fasttd3}
      \hefcurve[fastsac]{figures/data/curve_isaaclab_isaac_velocity_flat_g1_v0.csv}{fastsac}
      \hefcurve[flashsac]{figures/data/curve_isaaclab_isaac_velocity_flat_g1_v0.csv}{flashsac}
      \hefcurve[rnnr]{figures/data/curve_isaaclab_isaac_velocity_flat_g1_v0.csv}{rnnr}
      \hefcurve[ours]{figures/data/curve_isaaclab_isaac_velocity_flat_g1_v0.csv}{ours}
    \nextgroupplot[title={Flat H1}, xmax=81.92, xtick={0,20,40,60,80}, ymin=0, xticklabels={}]
      \addplot[hef reference, domain=0:81.92, samples=2] {40};
      \hefcurve[fasttd3]{figures/data/curve_isaaclab_isaac_velocity_flat_h1_v0.csv}{fasttd3}
      \hefcurve[fastsac]{figures/data/curve_isaaclab_isaac_velocity_flat_h1_v0.csv}{fastsac}
      \hefcurve[flashsac]{figures/data/curve_isaaclab_isaac_velocity_flat_h1_v0.csv}{flashsac}
      \hefcurve[rnnr]{figures/data/curve_isaaclab_isaac_velocity_flat_h1_v0.csv}{rnnr}
      \hefcurve[ours]{figures/data/curve_isaaclab_isaac_velocity_flat_h1_v0.csv}{ours}
    \nextgroupplot[title={Rough Anymal C}, xmax=81.92, xtick={0,20,40,60,80}, ymin=0]
      \hefcurve[fasttd3]{figures/data/curve_isaaclab_isaac_velocity_rough_anymal_c_v0.csv}{fasttd3}
      \hefcurve[fastsac]{figures/data/curve_isaaclab_isaac_velocity_rough_anymal_c_v0.csv}{fastsac}
      \hefcurve[flashsac]{figures/data/curve_isaaclab_isaac_velocity_rough_anymal_c_v0.csv}{flashsac}
      \hefcurve[rnnr]{figures/data/curve_isaaclab_isaac_velocity_rough_anymal_c_v0.csv}{rnnr}
      \hefcurve[ours]{figures/data/curve_isaaclab_isaac_velocity_rough_anymal_c_v0.csv}{ours}
    \nextgroupplot[title={Rough Anymal D}, xmax=81.92, xtick={0,20,40,60,80}, ymin=0]
      \addplot[hef reference, domain=0:81.92, samples=2] {30};
      \hefcurve[fasttd3]{figures/data/curve_isaaclab_isaac_velocity_rough_anymal_d_v0.csv}{fasttd3}
      \hefcurve[fastsac]{figures/data/curve_isaaclab_isaac_velocity_rough_anymal_d_v0.csv}{fastsac}
      \hefcurve[flashsac]{figures/data/curve_isaaclab_isaac_velocity_rough_anymal_d_v0.csv}{flashsac}
      \hefcurve[rnnr]{figures/data/curve_isaaclab_isaac_velocity_rough_anymal_d_v0.csv}{rnnr}
      \hefcurve[ours]{figures/data/curve_isaaclab_isaac_velocity_rough_anymal_d_v0.csv}{ours}
    \nextgroupplot[title={Rough G1}, xmax=81.92, xtick={0,20,40,60,80}, ymin=0]
      \addplot[hef reference, domain=0:81.92, samples=2] {40};
      \hefcurve[fasttd3]{figures/data/curve_isaaclab_isaac_velocity_rough_g1_v0.csv}{fasttd3}
      \hefcurve[fastsac]{figures/data/curve_isaaclab_isaac_velocity_rough_g1_v0.csv}{fastsac}
      \hefcurve[flashsac]{figures/data/curve_isaaclab_isaac_velocity_rough_g1_v0.csv}{flashsac}
      \hefcurve[rnnr]{figures/data/curve_isaaclab_isaac_velocity_rough_g1_v0.csv}{rnnr}
      \hefcurve[ours]{figures/data/curve_isaaclab_isaac_velocity_rough_g1_v0.csv}{ours}
    \nextgroupplot[title={Rough H1}, xmax=81.92, xtick={0,20,40,60,80}, ymin=0]
      \addplot[hef reference, domain=0:81.92, samples=2] {40};
      \hefcurve[fasttd3]{figures/data/curve_isaaclab_isaac_velocity_rough_h1_v0.csv}{fasttd3}
      \hefcurve[fastsac]{figures/data/curve_isaaclab_isaac_velocity_rough_h1_v0.csv}{fastsac}
      \hefcurve[flashsac]{figures/data/curve_isaaclab_isaac_velocity_rough_h1_v0.csv}{flashsac}
      \hefcurve[rnnr]{figures/data/curve_isaaclab_isaac_velocity_rough_h1_v0.csv}{rnnr}
      \hefcurve[ours]{figures/data/curve_isaaclab_isaac_velocity_rough_h1_v0.csv}{ours}
  \end{groupplot}
  \node[hef axis label, anchor=north] (xlab) at ($(curves c1r3.south west)!0.5!(curves c4r1.south east |- curves c1r3.south west) + (0,-0.5cm)$) {Environment steps (millions)};
  \node[hef legend] at ($(xlab.south) + (0,-0.05cm)$) {%
    \heflegend{fasttd3}{FastTD3}\quad
    \heflegend{fastsac}{FastSAC}\quad
    \heflegend{flashsac}{FlashSAC}\quad
    \heflegend{rnnr}{FastSAC+RN+NR}\quad
    \heflegend{ours}{HE-FastSAC}
  };
\end{tikzpicture}%

%% file: figures/curves_humanoid_bench.tex
\begin{tikzpicture}
  \begin{groupplot}[group style={group name=curves, group size=4 by 3, horizontal sep=0.85cm, vertical sep=1.15cm},
      hef curve appendix]
    \nextgroupplot[title={balance hard}, xmax=32, xtick={0,10,20,30}, ymin=0]
      \addplot[hef reference, domain=0:32, samples=2] {800};
      \hefcurve[fasttd3]{figures/data/curve_humanoid_bench_h1hand_balance_hard_v0.csv}{fasttd3}
      \hefcurve[fastsac]{figures/data/curve_humanoid_bench_h1hand_balance_hard_v0.csv}{fastsac}
      \hefcurve[flashsac]{figures/data/curve_humanoid_bench_h1hand_balance_hard_v0.csv}{flashsac}
      \hefcurve[rnnr]{figures/data/curve_humanoid_bench_h1hand_balance_hard_v0.csv}{rnnr}
      \hefcurve[ours]{figures/data/curve_humanoid_bench_h1hand_balance_hard_v0.csv}{ours}
    \nextgroupplot[title={basketball}, xmax=32, xtick={0,10,20,30}, ymin=0]
      \addplot[hef reference, domain=0:32, samples=2] {1200};
      \hefcurve[fasttd3]{figures/data/curve_humanoid_bench_h1hand_basketball_v0.csv}{fasttd3}
      \hefcurve[fastsac]{figures/data/curve_humanoid_bench_h1hand_basketball_v0.csv}{fastsac}
      \hefcurve[flashsac]{figures/data/curve_humanoid_bench_h1hand_basketball_v0.csv}{flashsac}
      \hefcurve[rnnr]{figures/data/curve_humanoid_bench_h1hand_basketball_v0.csv}{rnnr}
      \hefcurve[ours]{figures/data/curve_humanoid_bench_h1hand_basketball_v0.csv}{ours}
    \nextgroupplot[title={bookshelf simple}, xmax=12.8, xtick={0,4,8,12}, ymin=0]
      \hefcurve[fasttd3]{figures/data/curve_humanoid_bench_h1hand_bookshelf_simple_v0.csv}{fasttd3}
      \hefcurve[fastsac]{figures/data/curve_humanoid_bench_h1hand_bookshelf_simple_v0.csv}{fastsac}
      \hefcurve[flashsac]{figures/data/curve_humanoid_bench_h1hand_bookshelf_simple_v0.csv}{flashsac}
      \hefcurve[rnnr]{figures/data/curve_humanoid_bench_h1hand_bookshelf_simple_v0.csv}{rnnr}
      \hefcurve[ours]{figures/data/curve_humanoid_bench_h1hand_bookshelf_simple_v0.csv}{ours}
    \nextgroupplot[title={hurdle}, xmax=19.84, xtick={0,5,10,15}, ymin=0]
      \addplot[hef reference, domain=0:19.84, samples=2] {700};
      \hefcurve[fasttd3]{figures/data/curve_humanoid_bench_h1hand_hurdle_v0.csv}{fasttd3}
      \hefcurve[fastsac]{figures/data/curve_humanoid_bench_h1hand_hurdle_v0.csv}{fastsac}
      \hefcurve[flashsac]{figures/data/curve_humanoid_bench_h1hand_hurdle_v0.csv}{flashsac}
      \hefcurve[rnnr]{figures/data/curve_humanoid_bench_h1hand_hurdle_v0.csv}{rnnr}
      \hefcurve[ours]{figures/data/curve_humanoid_bench_h1hand_hurdle_v0.csv}{ours}
    \nextgroupplot[title={push}, xmax=64, xtick={0,20,40,60}, ymin=0]
      \addplot[hef reference, domain=0:64, samples=2] {700};
      \hefcurve[fasttd3]{figures/data/curve_humanoid_bench_h1hand_push_v0.csv}{fasttd3}
      \hefcurve[fastsac]{figures/data/curve_humanoid_bench_h1hand_push_v0.csv}{fastsac}
      \hefcurve[flashsac]{figures/data/curve_humanoid_bench_h1hand_push_v0.csv}{flashsac}
      \hefcurve[rnnr]{figures/data/curve_humanoid_bench_h1hand_push_v0.csv}{rnnr}
      \hefcurve[ours]{figures/data/curve_humanoid_bench_h1hand_push_v0.csv}{ours}
    \nextgroupplot[title={room}, xmax=12.8, xtick={0,4,8,12}, ymin=0]
      \addplot[hef reference, domain=0:12.8, samples=2] {400};
      \hefcurve[fasttd3]{figures/data/curve_humanoid_bench_h1hand_room_v0.csv}{fasttd3}
      \hefcurve[fastsac]{figures/data/curve_humanoid_bench_h1hand_room_v0.csv}{fastsac}
      \hefcurve[flashsac]{figures/data/curve_humanoid_bench_h1hand_room_v0.csv}{flashsac}
      \hefcurve[rnnr]{figures/data/curve_humanoid_bench_h1hand_room_v0.csv}{rnnr}
      \hefcurve[ours]{figures/data/curve_humanoid_bench_h1hand_room_v0.csv}{ours}
    \nextgroupplot[title={run}, xmax=12.8, xtick={0,4,8,12}, ymin=0]
      \addplot[hef reference, domain=0:12.8, samples=2] {700};
      \hefcurve[fasttd3]{figures/data/curve_humanoid_bench_h1hand_run_v0.csv}{fasttd3}
      \hefcurve[fastsac]{figures/data/curve_humanoid_bench_h1hand_run_v0.csv}{fastsac}
      \hefcurve[flashsac]{figures/data/curve_humanoid_bench_h1hand_run_v0.csv}{flashsac}
      \hefcurve[rnnr]{figures/data/curve_humanoid_bench_h1hand_run_v0.csv}{rnnr}
      \hefcurve[ours]{figures/data/curve_humanoid_bench_h1hand_run_v0.csv}{ours}
    \nextgroupplot[title={sit hard}, xmax=19.2, xtick={0,5,10,15}, ymin=0]
      \addplot[hef reference, domain=0:19.2, samples=2] {750};
      \hefcurve[fasttd3]{figures/data/curve_humanoid_bench_h1hand_sit_hard_v0.csv}{fasttd3}
      \hefcurve[fastsac]{figures/data/curve_humanoid_bench_h1hand_sit_hard_v0.csv}{fastsac}
      \hefcurve[flashsac]{figures/data/curve_humanoid_bench_h1hand_sit_hard_v0.csv}{flashsac}
      \hefcurve[rnnr]{figures/data/curve_humanoid_bench_h1hand_sit_hard_v0.csv}{rnnr}
      \hefcurve[ours]{figures/data/curve_humanoid_bench_h1hand_sit_hard_v0.csv}{ours}
    \nextgroupplot[title={stair}, xmax=19.2, xtick={0,5,10,15}, ymin=0]
      \addplot[hef reference, domain=0:19.2, samples=2] {700};
      \hefcurve[fasttd3]{figures/data/curve_humanoid_bench_h1hand_stair_v0.csv}{fasttd3}
      \hefcurve[fastsac]{figures/data/curve_humanoid_bench_h1hand_stair_v0.csv}{fastsac}
      \hefcurve[flashsac]{figures/data/curve_humanoid_bench_h1hand_stair_v0.csv}{flashsac}
      \hefcurve[rnnr]{figures/data/curve_humanoid_bench_h1hand_stair_v0.csv}{rnnr}
      \hefcurve[ours]{figures/data/curve_humanoid_bench_h1hand_stair_v0.csv}{ours}
    \nextgroupplot[title={walk}, xmax=12.8, xtick={0,4,8,12}, ymin=0]
      \addplot[hef reference, domain=0:12.8, samples=2] {700};
      \hefcurve[fasttd3]{figures/data/curve_humanoid_bench_h1hand_walk_v0.csv}{fasttd3}
      \hefcurve[fastsac]{figures/data/curve_humanoid_bench_h1hand_walk_v0.csv}{fastsac}
      \hefcurve[flashsac]{figures/data/curve_humanoid_bench_h1hand_walk_v0.csv}{flashsac}
      \hefcurve[rnnr]{figures/data/curve_humanoid_bench_h1hand_walk_v0.csv}{rnnr}
      \hefcurve[ours]{figures/data/curve_humanoid_bench_h1hand_walk_v0.csv}{ours}
    \nextgroupplot[title={window}, xmax=32, xtick={0,10,20,30}, ymin=0]
      \addplot[hef reference, domain=0:32, samples=2] {650};
      \hefcurve[fasttd3]{figures/data/curve_humanoid_bench_h1hand_window_v0.csv}{fasttd3}
      \hefcurve[fastsac]{figures/data/curve_humanoid_bench_h1hand_window_v0.csv}{fastsac}
      \hefcurve[flashsac]{figures/data/curve_humanoid_bench_h1hand_window_v0.csv}{flashsac}
      \hefcurve[rnnr]{figures/data/curve_humanoid_bench_h1hand_window_v0.csv}{rnnr}
      \hefcurve[ours]{figures/data/curve_humanoid_bench_h1hand_window_v0.csv}{ours}
  \end{groupplot}
  \node[hef axis label, anchor=north] (xlab) at ($(curves c1r3.south west)!0.5!(curves c4r1.south east |- curves c1r3.south west) + (0,-0.5cm)$) {Environment steps (millions)};
  \node[hef legend] at ($(xlab.south) + (0,-0.05cm)$) {%
    \heflegend{fasttd3}{FastTD3}\quad
    \heflegend{fastsac}{FastSAC}\quad
    \heflegend{flashsac}{FlashSAC}\quad
    \heflegend{rnnr}{FastSAC+RN+NR}\quad
    \heflegend{ours}{HE-FastSAC}
  };
\end{tikzpicture}%

%% file: figures/curves_maniskill.tex
\begin{tikzpicture}
  \begin{groupplot}[group style={group name=curves, group size=4 by 1, horizontal sep=0.85cm, vertical sep=0.95cm},
      hef curve appendix]
    \nextgroupplot[title={LiftPegUpright}, xmax=40.96, xtick={0,10,20,30,40}, ymin=0]
      \addplot[hef reference, domain=0:40.96, samples=2] {1};
      \hefcurve[fasttd3]{figures/data/curve_maniskill_liftpegupright_v1.csv}{fasttd3}
      \hefcurve[fastsac]{figures/data/curve_maniskill_liftpegupright_v1.csv}{fastsac}
      \hefcurve[flashsac]{figures/data/curve_maniskill_liftpegupright_v1.csv}{flashsac}
      \hefcurve[rnnr]{figures/data/curve_maniskill_liftpegupright_v1.csv}{rnnr}
      \hefcurve[ours]{figures/data/curve_maniskill_liftpegupright_v1.csv}{ours}
    \nextgroupplot[title={PegInsertionSide}, xmax=40.96, xtick={0,10,20,30,40}, ymin=0]
      \addplot[hef reference, domain=0:40.96, samples=2] {1};
      \hefcurve[fasttd3]{figures/data/curve_maniskill_peginsertionside_v1.csv}{fasttd3}
      \hefcurve[fastsac]{figures/data/curve_maniskill_peginsertionside_v1.csv}{fastsac}
      \hefcurve[flashsac]{figures/data/curve_maniskill_peginsertionside_v1.csv}{flashsac}
      \hefcurve[rnnr]{figures/data/curve_maniskill_peginsertionside_v1.csv}{rnnr}
      \hefcurve[ours]{figures/data/curve_maniskill_peginsertionside_v1.csv}{ours}
    \nextgroupplot[title={PickSingleYCB}, xmax=40.96, xtick={0,10,20,30,40}, ymin=0]
      \addplot[hef reference, domain=0:40.96, samples=2] {1};
      \hefcurve[fasttd3]{figures/data/curve_maniskill_picksingleycb_v1.csv}{fasttd3}
      \hefcurve[fastsac]{figures/data/curve_maniskill_picksingleycb_v1.csv}{fastsac}
      \hefcurve[flashsac]{figures/data/curve_maniskill_picksingleycb_v1.csv}{flashsac}
      \hefcurve[rnnr]{figures/data/curve_maniskill_picksingleycb_v1.csv}{rnnr}
      \hefcurve[ours]{figures/data/curve_maniskill_picksingleycb_v1.csv}{ours}
    \nextgroupplot[title={PullCube}, xmax=40.96, xtick={0,10,20,30,40}, ymin=0]
      \addplot[hef reference, domain=0:40.96, samples=2] {1};
      \hefcurve[fasttd3]{figures/data/curve_maniskill_pullcube_v1.csv}{fasttd3}
      \hefcurve[fastsac]{figures/data/curve_maniskill_pullcube_v1.csv}{fastsac}
      \hefcurve[flashsac]{figures/data/curve_maniskill_pullcube_v1.csv}{flashsac}
      \hefcurve[rnnr]{figures/data/curve_maniskill_pullcube_v1.csv}{rnnr}
      \hefcurve[ours]{figures/data/curve_maniskill_pullcube_v1.csv}{ours}
  \end{groupplot}
  \node[hef axis label, anchor=north] (xlab) at ($(curves c1r1.south west)!0.5!(curves c4r1.south east |- curves c1r1.south west) + (0,-0.5cm)$) {Environment steps (millions)};
  \node[hef legend] at ($(xlab.south) + (0,-0.05cm)$) {%
    \heflegend{fasttd3}{FastTD3}\quad
    \heflegend{fastsac}{FastSAC}\quad
    \heflegend{flashsac}{FlashSAC}\quad
    \heflegend{rnnr}{FastSAC+RN+NR}\quad
    \heflegend{ours}{HE-FastSAC}
  };
\end{tikzpicture}%

%% file: figures/table_selection.tex
\setlength{\tabcolsep}{3pt}
\begin{tabular}{@{}lcccccccccc@{}}
\toprule
Group $(\bar{\mathcal{H}} / |\mathcal{A}|, \gamma)$ & \multicolumn{2}{c}{DMC (25)} & \multicolumn{2}{c}{Joystick (4)} & \multicolumn{2}{c}{IsaacLab (12)} & \multicolumn{2}{c}{HumanoidBench (11)} & \multicolumn{2}{c}{ManiSkill (4)} \\
\cmidrule(lr){2-3} \cmidrule(lr){4-5} \cmidrule(lr){6-7} \cmidrule(lr){8-9} \cmidrule(lr){10-11}
 & best & rule & best & rule & best & rule & best & rule & best & rule \\
\midrule
$(+0.25, 0.97)$ & 1 & 9\% & -- & -- & -- & 2\% & -- & 3\% & 2 & 57\% \\
$(+0.25, 0.99)$ & 3 & 9\% & -- & -- & 2 & 7\% & 2 & 20\% & -- & 7\% \\
$(+0.25, 0.995)$ & 2 & 5\% & -- & -- & -- & 2\% & 2 & 19\% & -- & 3\% \\
$(0, 0.97)$ & 1 & 4\% & -- & 22\% & 2 & 16\% & -- & 4\% & -- & -- \\
$(0, 0.99)$ & 3 & 7\% & -- & 15\% & 1 & 23\% & 2 & 25\% & -- & 5\% \\
$(0, 0.995)$ & -- & 5\% & -- & -- & 1 & 9\% & 5 & 22\% & 1 & 3\% \\
$(-1, 0.97)$ & 3 & 11\% & -- & 2\% & 2 & 16\% & -- & 2\% & -- & 8\% \\
$(-1, 0.99)$ & 4 & 26\% & 4 & 50\% & 1 & 5\% & -- & 1\% & 1 & 7\% \\
$(-1, 0.995)$ & 8 & 24\% & -- & 12\% & 3 & 20\% & -- & 4\% & -- & 10\% \\
\bottomrule
\end{tabular}

%% file: figures/table_timing.tex
\setlength{\tabcolsep}{3pt}
\begin{tabular}{@{}lccccc@{}}
\toprule
Method & DMC & Joystick & IsaacLab & HumanoidBench & ManiSkill$^\dagger$ \\
 & {\scriptsize 4096 envs, 8 updates} & {\scriptsize 4096 envs, 8 updates} & {\scriptsize 4096 envs, 8 updates} & {\scriptsize 128 envs, 2 updates} & {\scriptsize 4096 envs, 8 updates} \\
\midrule
FastSAC, reference impl. & 50.7k & 34.4k & 31.3k & 2.4k & 16.0k \\
FastSAC, our impl. & 123.8k & 60.2k & 53.6k & 4.6k & 18.5k \\
\quad collection (ms) & 4.0 & 36.2 & 38.0 & 12.0 & 189.2 \\
\quad learning (ms) & 29.1 & 31.8 & 38.5 & 16.1 & 32.0 \\
FastSAC+RN+NR & 117.5k & 60.5k & 54.2k & 4.6k & 19.6k \\
\quad collection (ms) & 4.6 & 36.6 & 37.5 & 12.5 & 176.0 \\
\quad learning (ms) & 30.3 & 31.1 & 38.0 & 15.4 & 32.8 \\
HE-FastSAC & 106.2k & 58.4k & 50.4k & 4.5k & 23.2k \\
\quad collection (ms) & 4.8 & 35.8 & 39.8 & 11.8 & 141.3 \\
\quad learning (ms) & 33.8 & 34.3 & 41.5 & 16.6 & 35.1 \\
FlashSAC & 66.6k & 39.2k & 37.7k & 3.1k & 17.1k \\
FastTD3 & 66.9k & 23.8k & 42.8k & 2.8k & 18.7k \\
\bottomrule
\end{tabular}

%% file: figures/table_analysis.tex
\setlength{\tabcolsep}{4pt}
\begin{tabular}{@{}lcc@{}}
\toprule
Method & Mean AUC & Mean final score \\
\midrule
FastSAC+RN+NR $(0, 0.99)$ & 0.681 {\scriptsize[0.674, 0.688]} & 0.870 {\scriptsize[0.845, 0.887]} \\
\quad best per task, in-sample (bound) & 0.767 {\scriptsize[0.758, 0.777]} & 0.930 {\scriptsize[0.924, 0.935]} \\
\quad best per task, leave-one-seed-out & 0.757 {\scriptsize[0.751, 0.764]} & 0.911 {\scriptsize[0.890, 0.929]} \\
\quad per-environment noise scales & 0.666 {\scriptsize[0.654, 0.680]} & 0.858 {\scriptsize[0.840, 0.876]} \\
\addlinespace[2pt]
HE-FastSAC, entropy groups only ($K{=}3$) & 0.714 {\scriptsize[0.706, 0.722]} & 0.895 {\scriptsize[0.884, 0.904]} \\
\addlinespace[2pt]
HE-FastSAC, default group & 0.769 {\scriptsize[0.762, 0.778]} & 0.942 {\scriptsize[0.938, 0.946]} \\
\quad +deploy-group selection & 0.776 {\scriptsize[0.768, 0.784]} & 0.948 {\scriptsize[0.940, 0.954]} \\
\addlinespace[2pt]
\quad relabeling off (shared network, own data) & 0.658 {\scriptsize[0.648, 0.669]} & 0.807 {\scriptsize[0.779, 0.832]} \\
\quad independent networks (shared data) & 0.734 {\scriptsize[0.727, 0.742]} & 0.904 {\scriptsize[0.893, 0.915]} \\
\quad homogeneous behavior (training objectives only) & 0.751 {\scriptsize[0.736, 0.764]} & 0.912 {\scriptsize[0.894, 0.927]} \\
\addlinespace[2pt]
HE-FastSAC, 2$\times$2 grid & 0.776 {\scriptsize[0.767, 0.786]} & 0.943 {\scriptsize[0.936, 0.949]} \\
\quad 5$\times$5 grid & 0.765 {\scriptsize[0.757, 0.775]} & 0.940 {\scriptsize[0.936, 0.944]} \\
\quad half range & 0.755 {\scriptsize[0.749, 0.759]} & 0.930 {\scriptsize[0.923, 0.936]} \\
\quad double range & 0.731 {\scriptsize[0.724, 0.740]} & 0.915 {\scriptsize[0.899, 0.927]} \\
\addlinespace[2pt]
FlashSAC (per-suite discount factor) & 0.683 {\scriptsize[0.675, 0.691]} & 0.932 {\scriptsize[0.920, 0.943]} \\
HE-FlashSAC, deploy group & 0.702 {\scriptsize[0.696, 0.709]} & 0.949 {\scriptsize[0.944, 0.953]} \\
\bottomrule
\end{tabular}

%% file: figures/table_analysis_groups.tex
\setlength{\tabcolsep}{4pt}
\begin{tabular}{@{}lcccccc@{}}
\toprule
Group $(\bar{\mathcal{H}} / |\mathcal{A}|, \gamma)$ & \multicolumn{3}{c}{Mean final score} & \multicolumn{3}{c}{Mean AUC} \\
\cmidrule(lr){2-4} \cmidrule(lr){5-7}
 & alone & inside & difference & alone & inside & difference \\
\midrule
$(+0.25, 0.97)$ & 0.813 & 0.893 & +0.080 {\scriptsize[+0.059, +0.102]} & 0.676 & 0.717 & +0.041 {\scriptsize[+0.027, +0.055]} \\
$(+0.25, 0.99)$ & 0.858 & 0.925 & +0.067 {\scriptsize[+0.051, +0.083]} & 0.671 & 0.751 & +0.080 {\scriptsize[+0.068, +0.092]} \\
$(+0.25, 0.995)$ & 0.745 & 0.924 & +0.179 {\scriptsize[+0.158, +0.196]} & 0.605 & 0.746 & +0.142 {\scriptsize[+0.132, +0.152]} \\
$(0, 0.97)$ & 0.879 & 0.910 & +0.031 {\scriptsize[+0.006, +0.061]} & 0.731 & 0.739 & +0.008 {\scriptsize[-0.005, +0.021]} \\
$(0, 0.99)$ & 0.870 & 0.942 & +0.072 {\scriptsize[+0.054, +0.097]} & 0.681 & 0.769 & +0.088 {\scriptsize[+0.078, +0.099]} \\
$(0, 0.995)$ & 0.716 & 0.943 & +0.228 {\scriptsize[+0.212, +0.245]} & 0.589 & 0.766 & +0.177 {\scriptsize[+0.164, +0.191]} \\
$(-1, 0.97)$ & 0.857 & 0.892 & +0.035 {\scriptsize[+0.022, +0.048]} & 0.699 & 0.724 & +0.026 {\scriptsize[+0.013, +0.039]} \\
$(-1, 0.99)$ & 0.798 & 0.922 & +0.125 {\scriptsize[+0.098, +0.157]} & 0.620 & 0.756 & +0.136 {\scriptsize[+0.122, +0.150]} \\
$(-1, 0.995)$ & 0.641 & 0.934 & +0.293 {\scriptsize[+0.265, +0.316]} & 0.538 & 0.758 & +0.220 {\scriptsize[+0.208, +0.233]} \\
\bottomrule
\end{tabular}

%% file: figures/table_analysis_differences.tex
\setlength{\tabcolsep}{4pt}
\begin{tabular}{@{}lcccc@{}}
\toprule
 & \multicolumn{2}{c}{Mean AUC} & \multicolumn{2}{c}{Mean final score} \\
\cmidrule(lr){2-3} \cmidrule(lr){4-5}
Difference & value & $P$ & value & $P$ \\
\midrule
HE-FastSAC $-$ FastSAC+RN+NR & +0.088 {\scriptsize[+0.078, +0.099]} & 0.93 & +0.072 {\scriptsize[+0.054, +0.097]} & 0.83 \\
HE-FastSAC $-$ best per task, in-sample (bound) & +0.002 {\scriptsize[-0.011, +0.014]} & 0.41 & +0.012 {\scriptsize[+0.005, +0.019]} & 0.45 \\
HE-FastSAC $-$ best per task, leave-one-seed-out & +0.012 {\scriptsize[+0.001, +0.023]} & 0.46 & +0.031 {\scriptsize[+0.012, +0.052]} & 0.46 \\
+deploy-group selection $-$ HE-FastSAC & +0.006 {\scriptsize[-0.005, +0.018]} & 0.70 & +0.006 {\scriptsize[-0.003, +0.014]} & 0.73 \\
entropy groups only ($K{=}3$) $-$ FastSAC+RN+NR & +0.033 {\scriptsize[+0.022, +0.044]} & 0.67 & +0.025 {\scriptsize[+0.004, +0.052]} & 0.57 \\
per-environment noise scales $-$ FastSAC+RN+NR & -0.014 {\scriptsize[-0.029, +0.000]} & 0.43 & -0.012 {\scriptsize[-0.038, +0.018]} & 0.48 \\
per-environment noise scales $-$ entropy groups only & -0.048 {\scriptsize[-0.062, -0.032]} & 0.39 & -0.037 {\scriptsize[-0.058, -0.016]} & 0.47 \\
relabeling off $-$ FastSAC+RN+NR & -0.023 {\scriptsize[-0.035, -0.010]} & 0.61 & -0.063 {\scriptsize[-0.097, -0.028]} & 0.43 \\
independent networks $-$ FastSAC+RN+NR & +0.053 {\scriptsize[+0.043, +0.064]} & 0.86 & +0.034 {\scriptsize[+0.013, +0.060]} & 0.76 \\
independent networks $-$ HE-FastSAC & -0.035 {\scriptsize[-0.046, -0.024]} & 0.45 & -0.038 {\scriptsize[-0.049, -0.027]} & 0.43 \\
homogeneous behavior $-$ FastSAC+RN+NR & +0.070 {\scriptsize[+0.053, +0.085]} & 0.84 & +0.042 {\scriptsize[+0.016, +0.071]} & 0.71 \\
homogeneous behavior $-$ HE-FastSAC & -0.018 {\scriptsize[-0.036, -0.003]} & 0.43 & -0.030 {\scriptsize[-0.048, -0.015]} & 0.40 \\
homogeneous behavior $-$ independent networks & +0.017 {\scriptsize[-0.001, +0.032]} & 0.53 & +0.008 {\scriptsize[-0.013, +0.027]} & 0.51 \\
2$\times$2 grid $-$ FastSAC+RN+NR & +0.095 {\scriptsize[+0.083, +0.107]} & 0.87 & +0.073 {\scriptsize[+0.054, +0.098]} & 0.80 \\
5$\times$5 grid $-$ FastSAC+RN+NR & +0.085 {\scriptsize[+0.073, +0.096]} & 0.93 & +0.070 {\scriptsize[+0.052, +0.096]} & 0.80 \\
half range $-$ FastSAC+RN+NR & +0.074 {\scriptsize[+0.065, +0.082]} & 0.92 & +0.060 {\scriptsize[+0.041, +0.086]} & 0.80 \\
double range $-$ FastSAC+RN+NR & +0.050 {\scriptsize[+0.040, +0.061]} & 0.65 & +0.046 {\scriptsize[+0.021, +0.073]} & 0.61 \\
2$\times$2 grid $-$ HE-FastSAC & +0.007 {\scriptsize[-0.006, +0.019]} & 0.68 & +0.001 {\scriptsize[-0.007, +0.008]} & 0.59 \\
5$\times$5 grid $-$ HE-FastSAC & -0.004 {\scriptsize[-0.016, +0.008]} & 0.50 & -0.002 {\scriptsize[-0.007, +0.004]} & 0.43 \\
half range $-$ HE-FastSAC & -0.015 {\scriptsize[-0.025, -0.006]} & 0.34 & -0.012 {\scriptsize[-0.019, -0.005]} & 0.38 \\
double range $-$ HE-FastSAC & -0.038 {\scriptsize[-0.049, -0.027]} & 0.24 & -0.027 {\scriptsize[-0.044, -0.014]} & 0.29 \\
HE-FlashSAC $-$ FlashSAC & +0.019 {\scriptsize[+0.009, +0.030]} & 0.54 & +0.017 {\scriptsize[+0.005, +0.029]} & 0.63 \\
\bottomrule
\end{tabular}

%% file: figures/curves_analysis.tex
\begin{tikzpicture}
  \begin{groupplot}[group style={group name=acurves, group size=4 by 3, horizontal sep=0.85cm, vertical sep=1.15cm},
      hef curve appendix]
    \nextgroupplot[title={CartpoleSwingupSparse}, xmax=81.92, xtick={0,20,40,60,80}, ymin=0]
      \addplot[hef reference, domain=0:81.92, samples=2] {1000};
      \hefcurve[rnnr]{figures/data/curve_analysis_cartpoleswingupsparse.csv}{rnnr}
      \hefcurve[cmroff]{figures/data/curve_analysis_cartpoleswingupsparse.csv}{cmroff}
      \hefcurve[indep]{figures/data/curve_analysis_cartpoleswingupsparse.csv}{indep}
      \hefcurve[homog]{figures/data/curve_analysis_cartpoleswingupsparse.csv}{homog}
      \hefcurve[ours]{figures/data/curve_analysis_cartpoleswingupsparse.csv}{ours}
    \nextgroupplot[title={SwimmerSwimmer6}, xmax=81.92, xtick={0,20,40,60,80}, ymin=0]
      \hefcurve[rnnr]{figures/data/curve_analysis_swimmerswimmer6.csv}{rnnr}
      \hefcurve[cmroff]{figures/data/curve_analysis_swimmerswimmer6.csv}{cmroff}
      \hefcurve[indep]{figures/data/curve_analysis_swimmerswimmer6.csv}{indep}
      \hefcurve[homog]{figures/data/curve_analysis_swimmerswimmer6.csv}{homog}
      \hefcurve[ours]{figures/data/curve_analysis_swimmerswimmer6.csv}{ours}
    \nextgroupplot[title={CheetahRun}, xmax=81.92, xtick={0,20,40,60,80}, ymin=0]
      \addplot[hef reference, domain=0:81.92, samples=2] {1000};
      \hefcurve[rnnr]{figures/data/curve_analysis_cheetahrun.csv}{rnnr}
      \hefcurve[cmroff]{figures/data/curve_analysis_cheetahrun.csv}{cmroff}
      \hefcurve[indep]{figures/data/curve_analysis_cheetahrun.csv}{indep}
      \hefcurve[homog]{figures/data/curve_analysis_cheetahrun.csv}{homog}
      \hefcurve[ours]{figures/data/curve_analysis_cheetahrun.csv}{ours}
    \nextgroupplot[title={WalkerWalk}, xmax=81.92, xtick={0,20,40,60,80}, ymin=0]
      \addplot[hef reference, domain=0:81.92, samples=2] {1000};
      \hefcurve[rnnr]{figures/data/curve_analysis_walkerwalk.csv}{rnnr}
      \hefcurve[cmroff]{figures/data/curve_analysis_walkerwalk.csv}{cmroff}
      \hefcurve[indep]{figures/data/curve_analysis_walkerwalk.csv}{indep}
      \hefcurve[homog]{figures/data/curve_analysis_walkerwalk.csv}{homog}
      \hefcurve[ours]{figures/data/curve_analysis_walkerwalk.csv}{ours}
    \nextgroupplot[title={G1JoystickRoughTerrain}, xmax=81.92, xtick={0,20,40,60,80}, ymin=0]
      \addplot[hef reference, domain=0:81.92, samples=2] {40};
      \hefcurve[rnnr]{figures/data/curve_analysis_g1joystickroughterrain.csv}{rnnr}
      \hefcurve[cmroff]{figures/data/curve_analysis_g1joystickroughterrain.csv}{cmroff}
      \hefcurve[indep]{figures/data/curve_analysis_g1joystickroughterrain.csv}{indep}
      \hefcurve[homog]{figures/data/curve_analysis_g1joystickroughterrain.csv}{homog}
      \hefcurve[ours]{figures/data/curve_analysis_g1joystickroughterrain.csv}{ours}
    \nextgroupplot[title={T1JoystickFlatTerrain}, xmax=81.92, xtick={0,20,40,60,80}, ymin=0]
      \addplot[hef reference, domain=0:81.92, samples=2] {40};
      \hefcurve[rnnr]{figures/data/curve_analysis_t1joystickflatterrain.csv}{rnnr}
      \hefcurve[cmroff]{figures/data/curve_analysis_t1joystickflatterrain.csv}{cmroff}
      \hefcurve[indep]{figures/data/curve_analysis_t1joystickflatterrain.csv}{indep}
      \hefcurve[homog]{figures/data/curve_analysis_t1joystickflatterrain.csv}{homog}
      \hefcurve[ours]{figures/data/curve_analysis_t1joystickflatterrain.csv}{ours}
    \nextgroupplot[title={Rough G1}, xmax=81.92, xtick={0,20,40,60,80}, ymin=0]
      \addplot[hef reference, domain=0:81.92, samples=2] {40};
      \hefcurve[rnnr]{figures/data/curve_analysis_isaac_velocity_rough_g1_v0.csv}{rnnr}
      \hefcurve[cmroff]{figures/data/curve_analysis_isaac_velocity_rough_g1_v0.csv}{cmroff}
      \hefcurve[indep]{figures/data/curve_analysis_isaac_velocity_rough_g1_v0.csv}{indep}
      \hefcurve[homog]{figures/data/curve_analysis_isaac_velocity_rough_g1_v0.csv}{homog}
      \hefcurve[ours]{figures/data/curve_analysis_isaac_velocity_rough_g1_v0.csv}{ours}
    \nextgroupplot[title={Repose Cube Shadow}, xmax=81.92, xtick={0,20,40,60,80}, ymin=0]
      \addplot[hef reference, domain=0:81.92, samples=2] {10000};
      \hefcurve[rnnr]{figures/data/curve_analysis_isaac_repose_cube_shadow_direct_v0.csv}{rnnr}
      \hefcurve[cmroff]{figures/data/curve_analysis_isaac_repose_cube_shadow_direct_v0.csv}{cmroff}
      \hefcurve[indep]{figures/data/curve_analysis_isaac_repose_cube_shadow_direct_v0.csv}{indep}
      \hefcurve[homog]{figures/data/curve_analysis_isaac_repose_cube_shadow_direct_v0.csv}{homog}
      \hefcurve[ours]{figures/data/curve_analysis_isaac_repose_cube_shadow_direct_v0.csv}{ours}
    \nextgroupplot[title={Rough Anymal C}, xmax=81.92, xtick={0,20,40,60,80}, ymin=0]
      \hefcurve[rnnr]{figures/data/curve_analysis_isaac_velocity_rough_anymal_c_v0.csv}{rnnr}
      \hefcurve[cmroff]{figures/data/curve_analysis_isaac_velocity_rough_anymal_c_v0.csv}{cmroff}
      \hefcurve[indep]{figures/data/curve_analysis_isaac_velocity_rough_anymal_c_v0.csv}{indep}
      \hefcurve[homog]{figures/data/curve_analysis_isaac_velocity_rough_anymal_c_v0.csv}{homog}
      \hefcurve[ours]{figures/data/curve_analysis_isaac_velocity_rough_anymal_c_v0.csv}{ours}
    \nextgroupplot[title={Flat Anymal C}, xmax=81.92, xtick={0,20,40,60,80}, ymin=0]
      \addplot[hef reference, domain=0:81.92, samples=2] {30};
      \hefcurve[rnnr]{figures/data/curve_analysis_isaac_velocity_flat_anymal_c_v0.csv}{rnnr}
      \hefcurve[cmroff]{figures/data/curve_analysis_isaac_velocity_flat_anymal_c_v0.csv}{cmroff}
      \hefcurve[indep]{figures/data/curve_analysis_isaac_velocity_flat_anymal_c_v0.csv}{indep}
      \hefcurve[homog]{figures/data/curve_analysis_isaac_velocity_flat_anymal_c_v0.csv}{homog}
      \hefcurve[ours]{figures/data/curve_analysis_isaac_velocity_flat_anymal_c_v0.csv}{ours}
    \nextgroupplot[title={run}, xmax=12.8, xtick={0,4,8,12}, ymin=0]
      \addplot[hef reference, domain=0:12.8, samples=2] {700};
      \hefcurve[rnnr]{figures/data/curve_analysis_h1hand_run_v0.csv}{rnnr}
      \hefcurve[cmroff]{figures/data/curve_analysis_h1hand_run_v0.csv}{cmroff}
      \hefcurve[indep]{figures/data/curve_analysis_h1hand_run_v0.csv}{indep}
      \hefcurve[homog]{figures/data/curve_analysis_h1hand_run_v0.csv}{homog}
      \hefcurve[ours]{figures/data/curve_analysis_h1hand_run_v0.csv}{ours}
    \nextgroupplot[title={hurdle}, xmax=19.84, xtick={0,5,10,15}, ymin=0]
      \addplot[hef reference, domain=0:19.84, samples=2] {700};
      \hefcurve[rnnr]{figures/data/curve_analysis_h1hand_hurdle_v0.csv}{rnnr}
      \hefcurve[cmroff]{figures/data/curve_analysis_h1hand_hurdle_v0.csv}{cmroff}
      \hefcurve[indep]{figures/data/curve_analysis_h1hand_hurdle_v0.csv}{indep}
      \hefcurve[homog]{figures/data/curve_analysis_h1hand_hurdle_v0.csv}{homog}
      \hefcurve[ours]{figures/data/curve_analysis_h1hand_hurdle_v0.csv}{ours}
  \end{groupplot}
  \node[hef axis label, anchor=north] (xlab) at ($(acurves c1r3.south west)!0.5!(acurves c4r1.south east |- acurves c1r3.south west) + (0,-0.5cm)$) {Environment steps (millions)};
  \node[hef legend] at ($(xlab.south) + (0,-0.05cm)$) {%
    \heflegend{rnnr}{FastSAC+RN+NR}\quad
    \heflegend{cmroff}{relabeling off}\quad
    \heflegend{indep}{independent networks}\quad
    \heflegend{homog}{homogeneous behavior}\quad
    \heflegend{ours}{HE-FastSAC}
  };
\end{tikzpicture}%

%% file: figures/table_interference.tex
\setlength{\tabcolsep}{4pt}
\begin{tabular}{@{}lcccc@{}}
\toprule
 & \multicolumn{2}{c}{Mean cosine $\rho_{gh}$} & \multicolumn{2}{c}{Step against a group (\%)} \\
\cmidrule(lr){2-3} \cmidrule(l){4-5}
Method & Critic & Actor & Critic & Actor \\
\midrule
FastSAC+RN+NR, nine random parts & 1.00 {\scriptsize[1.00, 1.01]} & 1.00 {\scriptsize[1.00, 1.00]} & 9.2 {\scriptsize[9.0, 9.4]} & 2.2 {\scriptsize[2.1, 2.2]} \\
\addlinespace[2pt]
HE-FastSAC & 0.38 {\scriptsize[0.37, 0.39]} & 0.50 {\scriptsize[0.49, 0.50]} & 11.7 {\scriptsize[11.6, 11.9]} & 2.6 {\scriptsize[2.6, 2.7]} \\
\quad double range & 0.21 {\scriptsize[0.21, 0.22]} & 0.32 {\scriptsize[0.31, 0.32]} & 11.2 {\scriptsize[11.0, 11.4]} & 2.6 {\scriptsize[2.5, 2.7]} \\
\bottomrule
\end{tabular}

%% file: figures/table_nstep.tex
\setlength{\tabcolsep}{4pt}
\begin{tabular}{@{}lcccc@{}}
\toprule
 & \multicolumn{2}{c}{3-step return (ours)} & \multicolumn{2}{c}{1-step return} \\
\cmidrule(lr){2-3} \cmidrule(l){4-5}
Method & Mean AUC & Mean final score & Mean AUC & Mean final score \\
\midrule
FastSAC+RN+NR & 0.681 {\scriptsize[0.674, 0.688]} & 0.870 {\scriptsize[0.845, 0.887]} & 0.563 {\scriptsize[0.553, 0.573]} & 0.773 {\scriptsize[0.756, 0.788]} \\
HE-FastSAC & 0.769 {\scriptsize[0.762, 0.778]} & 0.942 {\scriptsize[0.938, 0.946]} & 0.666 {\scriptsize[0.656, 0.676]} & 0.847 {\scriptsize[0.837, 0.858]} \\
\addlinespace[2pt]
Gain of HE-FastSAC & +0.088 {\scriptsize[+0.078, +0.099]} & +0.072 {\scriptsize[+0.054, +0.097]} & +0.103 {\scriptsize[+0.089, +0.117]} & +0.074 {\scriptsize[+0.056, +0.094]} \\
\bottomrule
\end{tabular}